\documentclass{article}
\PassOptionsToPackage{table}{xcolor}

\usepackage{iclr2027_conference,times}

\usepackage{amsmath,amsfonts,bm}

\def\plaineqref#1{\ref{#1}}

\def\1{\bm{1}}

\DeclareMathAlphabet{\mathsfit}{\encodingdefault}{\sfdefault}{m}{sl}
\SetMathAlphabet{\mathsfit}{bold}{\encodingdefault}{\sfdefault}{bx}{n}

\newcommand{\E}{\mathbb{E}}

\usepackage{amsmath}
\usepackage{amssymb}
\usepackage{amsthm}
\usepackage{bm}
\usepackage{dsfont}

\usepackage{xcolor}
\usepackage[normalem]{ulem}
\usepackage{algorithm}
\usepackage{algpseudocode}
\usepackage{graphicx}
\usepackage{subfigure}
\usepackage{wrapfig}
\usepackage{tikz}
\usepackage{textcomp}
\usepackage{url}
\usepackage{color}
\usepackage{multirow}
\usepackage{array}
\usepackage{tabularx}
\usepackage{colortbl}
\usepackage{longtable}
\usepackage{booktabs}
\usepackage{framed}
\usepackage{enumitem}
\usepackage{xspace}
\usepackage{pifont}
\usepackage{hyperref}
\theoremstyle{plain}
\newtheorem{theorem}{Theorem}[section]

\newtheorem{proposition}[theorem]{Proposition}
\theoremstyle{definition}

\usepackage{mathtools}

\newcommand{\iql}{\texttt{IQL}\xspace}
\newcommand{\cql}{\texttt{CQL}\xspace}
\newcommand{\bcq}{\texttt{BCQ}\xspace}
\newcommand{\atla}{\texttt{ATLA}\xspace}
\newcommand{\rfqi}{\texttt{RFQI}\xspace}
\newcommand{\rsc}{\texttt{RSC}\xspace}
\newcommand{\romb}{\texttt{ROMB}\xspace}
\newcommand{\fwm}{\texttt{FWM}\xspace}
\newcommand{\dwm}{\texttt{DWM}\xspace}
\newcommand{\plrpvl}{\texttt{PLR-PVL}\xspace}
\newcommand{\rambo}{\texttt{RAMBO}\xspace}
\newcommand{\adrrl}{\texttt{AD-RRL}\xspace}
\newcommand{\ouralg}{\texttt{GURO-RL}\xspace}
\newcommand{\ouralgseq}{\texttt{GURO-RL-Seq}\xspace}
\newcommand{\ouralgrec}{\texttt{GURO-RL-Seq-Rec}\xspace}

\newcommand{\problem}{Robust Offline RL\xspace}

\newcommand{\Ind}{\mathds{1}}

\newcommand{\Sset}{\mathcal{S}}
\newcommand{\Aset}{\mathcal{A}}
\newcommand{\D}{\mathcal{D}}
\newcommand{\traj}{\tau}

\newcommand{\pol}{\pi}

\newcommand{\gam}{\gamma}

\newcommand{\V}{V}

\newcommand{\Qf}{Q_\phi}
\newcommand{\Qt}{Q_{\bar{\phi}}}
\newcommand{\Vf}{V_\psi}

\newcommand{\Pw}{P_\theta}
\newcommand{\Pzero}{P_0}

\newcommand{\Xzero}{X_0}
\newcommand{\Xone}{X_1}
\newcommand{\kflow}{k}

\newcommand{\Kflow}{K}
\newcommand{\rltime}{t}

\newcommand{\Twin}{T_{\mathrm{win}}}

\newcommand{\cond}{y}
\newcommand{\utheta}{u_\theta}

\newcommand{\Jfm}{J_{\mathrm{FM}}}

\title{Leveraging Generative Uncertainty Modeling for Distributionally Robust Offline Reinforcement Learning}

\author{Jiaqi Wen\textsuperscript{1}\thanks{Jiaqi Wen and Xi Chen contributed equally and share first authorship.}\qquad
Xi Chen\textsuperscript{2}\footnotemark[1]\qquad
Laixi Shi\textsuperscript{2}\qquad
Jianyi Yang\textsuperscript{1}\\[3pt]
\textsuperscript{1}\,Department of Computer Science, University of Houston\\
\textsuperscript{2}\,Department of Electrical and Computer Engineering, Johns Hopkins University\\[2pt]
}

\iclrfinalcopy
\hypersetup{pdfauthor={Jiaqi Wen, Xi Chen, Laixi Shi, Jianyi Yang}}

\newcommand{\rev}[1]{{\color{black}#1}}

\newtheoremstyle{compactlemma}
  {0pt}{0pt}
  {\itshape}{}
  {\bfseries}{.}{.5em}{}
\theoremstyle{compactlemma}
\newtheorem{lemma}[theorem]{Lemma}

\newtheorem{compacttheorem}[theorem]{Theorem}

\newtheorem{compactproposition}[theorem]{Proposition}

\theoremstyle{compactlemma}
\newtheorem*{fmconsistencystatement}{Lemma~\ref{lem:fm-wasserstein-consistency}}

\newtheorem*{qweightingfullstatement}{Proposition~\ref{prop:policy-aware-q-prioritization}}

\theoremstyle{plain}

\definecolor{bestcell}{RGB}{214,234,248}
\definecolor{ourred}{RGB}{192,0,0}

\begin{document}

\maketitle
\begin{abstract}
Distributionally robust offline RL addresses the challenge of distribution shift of deployment environment by optimizing policies against an uncertainty set of environment dynamics. The uncertainty-set design is critical: it should capture diverse distribution shifts for robustness while excluding unrealistic shifts that lead to overly pessimistic policies. Existing methods often assume rectangular uncertainty, which can combine locally worst-case transitions that cannot coexist in a single environment. Many also rely on standard distribution discrepancy measures: $\phi$-divergences ignore support-space geometry, while Wasserstein sets can be computationally challenging in high-dimensional continuous settings. To capture non-rectangular, diverse yet plausible shifts, we construct a generative uncertainty set using flow models which can generate diverse and plausible trajectories. The proposed set captures temporally coupled dynamics shifts through shared model parameters while maintaining consistency with offline data via a tractable flow-matching constraint that implies a Wasserstein bound. Building on this uncertainty model, we develop Generative Uncertainty-Augmented Robust Offline RL (\ouralg), which addresses value evaluation and adversarial optimization under flow-based uncertainty and finite offline data. Experiments across multiple applications demonstrate that \ouralg improves policy robustness under diverse distribution shifts.

\end{abstract}

\begingroup
\setlength{\textfloatsep}{15pt plus 2pt minus 4pt}
\section{Introduction}

Offline reinforcement learning (RL) learns policies from a fixed dataset without further environment interaction \citep{levine2020offline,prudencio2023survey,kostrikov2021offline,kumar2020conservative,fujimoto2019off}, making it attractive when online exploration is costly or impractical, such as in robotics, industrial control, and infrastructure systems. Its key challenge is that the offline dataset provides only finite coverage of the training environment, while deployment dynamics may shift, causing policy degradation under out-of-distribution (OOD) conditions.

Distributionally robust offline RL methods \citep{double_pssimism_blanchet2023double,shi2024distributionally,zhang2025model,minimax_optima_linear_approximation_DRORL_liu2024minimax,offline_DR_linear_MDP_wang2024sample,panaganti2022robust} address the distribution shift issues by optimizing policies against an uncertainty set (a.k.a. ambiguity set) of transition-reward distributions. The uncertainty-set design is critical: it should be broad enough to capture meaningful distribution shifts, yet sufficiently constrained to exclude unrealistic environments. An overly narrow set provides limited robustness, whereas an overly broad set yields overly pessimistic policies. Its structure also directly determines the tractability of robust policy training.

Many robust offline RL methods \cite{double_pssimism_blanchet2023double,DRORL_linear_ma2022distributionally,shi2024distributionally,tabular_DRORL_zhou2021finite,minimax_optima_linear_approximation_DRORL_liu2024minimax} impose $(s,a)$- or $s$-rectangular uncertainty, enabling tractable worst-case value evaluation through robust Bellman operators \cite{xu2010distributionally,smirnova2019distributionally}. However, practical distribution shifts are often coupled by shared latent factors, and rectangular sets may combine locally worst-case transitions that cannot coexist in one environment, leading to overly pessimistic policies. Recent studies \cite{nonrectangular_offline_RL_li2025towards,wang2026nonrectangular,policy_gradient_nonrectuangualr_li2026policy,policy_gradient_non_rectangularity_wang2025provable,efficient_non_rectangular_robust_MDP_satheesh2026provably} advance non-rectangular robust RL, but general frameworks are still needed to leverage generative models for capturing diverse yet plausible shifts.

The effectiveness of an uncertainty set also depends on its distribution discrepancy metric. Uncertainty sets based on KL and other $\phi$-divergences \cite{DRQL_liu2022distributionally,chen2025sample,KL-DRO_hu2013kullback} enable tractable worst-case search but typically restrict distribution shifts to the support of the training distribution. Total-variation (TV) based uncertainty sets \cite{offline_DR_linear_MDP_wang2024sample,DRRL_data_collection_lu2024distributionally} allow support mismatch but ignore support space geometry, potentially admitting highly unrealistic samples. Wasserstein sets \cite{DRRL_wasserstein_xu2023improved,abdullah2019wasserstein,esfahani2018data} capture both probability-mass and support shifts, but can be computationally challenging in high-dimensional continuous spaces and often require conservative approximations.

To capture non-rectangular, diverse yet plausible distribution shifts,
we exploit implicit generative models, such as diffusion and flow models \cite{lipman2022flow,diffusion_models_luo2022understanding}, to construct the uncertainty set. Due to their capability to generate realistic and high-dimensional samples, generative models have been increasingly used for RL world modeling \cite{diffusion_world_modeling_alonso2024diffusion,ding2024diffusion,diffusion_world_model_robotic_jiang2026world4rl,world_action_models_ye2026world}, but these approaches often do not explicitly account for deployment distribution shifts. Recent studies have begun incorporating generative models into robust RL. \cite{chen2025policy} consider an uncertainty set defined by an explicit probabilistic model, whose method does not apply to implicit generative models. \cite{berdica2024robust} model the transition-reward with conventional MLPs. \cite{foffano2026adversarial} focus on optimizing Conditional Value-at-Risk (CVaR) by adversarially diffusion model guidance. Table~\ref{tab:robust-method-comparison} summarizes the differences.
\begin{table*}[t]
  \centering
  \footnotesize
  \setlength{\tabcolsep}{2pt}
  \renewcommand{\arraystretch}{1.18}
  \resizebox{\textwidth}{!}{\begin{tabular}{@{}lccccc@{}}
    \toprule
   {\footnotesize\textbf{Method}}
    &{\footnotesize\textbf{Generative model}}
    & {\fontsize{8}{9}\selectfont\textbf{Representation}}
    & {\fontsize{8}{9}\selectfont\textbf{Discrepancy metric}}
    & {\fontsize{8}{9}\selectfont\textbf{Objective}}
    & {\fontsize{8}{9}\selectfont\textbf{Adversarial search}}
    \\
    \midrule
    {\scriptsize \romb{}~\citep{chen2025policy}}
    & {\scriptsize Explicit probability}
   & \scriptsize Transition kernel
       & {\fontsize{6.2}{7.2}\selectfont KL divergence}
    & \scriptsize Worst-case value
    & \scriptsize Re-training\\
    \midrule
    {\scriptsize \plrpvl{}~\citep{berdica2024robust}}
    & {\scriptsize Fully-connected MLP}
        & \scriptsize Next observation/reward
    & {\fontsize{6.2}{7.2}\selectfont $L_2$ loss}
    & \scriptsize Worst-case value
    & \scriptsize Finite search\\
    \midrule
    {\scriptsize \adrrl~\citep{foffano2026adversarial}}
    & {\scriptsize Implicit (Diffusion)}
    & \scriptsize State-action-reward trajectory
    & {\fontsize{6.2}{7.2}\selectfont N/A}
    & \scriptsize CVaR
    & \scriptsize Guidance\\
    \midrule
    \rowcolor{blue!6}
    \textbf{\ouralg{}} (This work)
    & {\scriptsize Implicit (Flow)}
     & \scriptsize State-reward trajectory
     & {\fontsize{5.8}{6.8}\selectfont Flow-matching loss}
    & \scriptsize Worst-case value
    & \scriptsize Re-training
     \\
    \bottomrule
  \end{tabular}}
  \caption{Comparison of generative-model-based robust offline RL studies.}
  \label{tab:robust-method-comparison}
\end{table*}

By contrast, we leverage expressive and efficient flow models to construct a generative uncertainty set using flow-matching loss as the discrepancy measure. This formulation is well suited to robust RL because it captures distributions of diverse, realistic and high-dimensional samples while implying a Wasserstein distributional constraint. We further develop Generative Uncertainty-Augmented Robust Offline RL (\ouralg), which addresses the challenges of value evaluation under flow-modeled uncertainty based on a finite offline dataset.
 Our contributions are summarized as follows:
\begin{itemize}
    \item We build a generative uncertainty set for MDP reward-transition dynamics based on conditional guided flow models, which expresses non-rectangular reward-transition uncertainty and implies a Wasserstein uncertainty set by proof.

    \item We develop \ouralg, a distributionally robust offline RL framework
    that adversarially fine-tunes the flow world model within the generative uncertainty set and incorporates the generated adverse trajectories into
    conservative value-based offline RL, thus addressing both
    distribution shifts and limited offline coverage.

    \item We evaluate \ouralg under multiple applications with diverse OOD conditions on MuJoCo environments and an EPANET water-distribution-network
    case study, demonstrating improved robustness across nominal and shifted environments.
\end{itemize}

\section{Related Work}

\paragraph{Robust Reinforcement Learning.}

Robust RL optimizes policies against worst-case environment models \citep{iyengar2005robust,wiesemann2013robust,gu2025robust,nilim2004robustness}, often using state- or state--action-rectangular uncertainty for tractable Bellman updates. However, rectangular sets may combine incompatible local perturbations and become overly conservative. In robust offline RL, methods are developed to update robust value under total-variation, norm-bounded, or other transition uncertainty models \citep{panaganti2022robust,zhang2025model,offline_DR_linear_MDP_wang2024sample,levine2020offline,DRORL_linear_ma2022distributionally}. Recent work further studies non-rectangular uncertainty through data-driven ambiguity sets, robust policy gradients, and structured transition models \citep{nonrectangular_offline_RL_li2025towards,policy_gradient_non_rectangularity_wang2025provable,efficient_non_rectangular_robust_MDP_satheesh2026provably,rigter2022rambo}. \rev{Among them, RAMBO-RL~\citep{rigter2022rambo} defines its uncertainty set through a Total-Variation (TV) constraint around a maximum-likelihood transition estimation and implements adversarial model learning to decrease the expected value. In contrast, \ouralg constructs a flow-matching-loss-based uncertainty set over multi-step state--reward distributions, enabling tractable exploitation of flow models' generative capacity to capture diverse and plausible high-dimensional distributions for robust offline RL.}  \rev{Furthermore, adversarial robust RL studies~\citep{wu2021adversarial,guo2023patrol} explicitly consider strategic adversarial policies that exploit vulnerabilities in the learned policy to induce failures. In contrast, our adversary searches over flow-model-based state-reward distributions to improve OOD generalization, without explicitly modeling strategic adversarial behavior.}

\paragraph{Generative Models For RL.}
Generative models play two main roles in RL: policy/planner representation and environment modeling. For the former, diffusion planners generate trajectories conditioned on returns or constraints \citep{janner2022planning,ajay2022conditional}, while flow-based policies support guided generation and policy optimization \citep{lipman2022flow,zheng2023guided,mcallister2025flow,world_action_models_ye2026world}. For environment modeling, generative models predict multi-step states and/or rewards for offline value estimation and policy improvement \citep{diffusion_world_modeling_alonso2024diffusion,ding2024diffusion,diffusion_world_model_robotic_jiang2026world4rl,world_action_models_ye2026world}. Recent studies further incorporate generative environment modeling into robust RL as in Table~\ref{tab:robust-method-comparison}. \cite{chen2025policy} consider an uncertainty set defined by an explicit probabilistic model and derive KL-constrained Stackelberg optimization, which does not apply to the considered implicit generative models. \cite{berdica2024robust} model transition-reward dynamics with conventional MLPs and search for worst-case kernels over a finite set of well-trained models based on squared error, while \cite{foffano2026adversarial} optimize CVaR using adversarially guided diffusion. In contrast, we construct a generative uncertainty set over multi-step state--reward distributions using flow models, enabling the representation of diverse yet plausible environment shifts.

\section{Preliminary}

\subsection{Offline Reinforcement Learning}
\label{subsec:offline-model-based-rl-preliminary}

Consider a Markov Decision Process (MDP) \citep{puterman2014markov,sutton2018reinforcement}
\(\mathcal{M}=(\Sset,\Aset,\nu,d_0, \gam)\) with the state space \(\Sset\) and the action space
\(\Aset\),  \(\nu: \Sset\times \Aset \rightarrow \Delta (\mathcal{R}\times \Sset) \) denotes the MDP kernel of transition and reward with $\nu_{s,a}$ or $\nu(\cdot\mid s,a)$ denoteing the conditional transition probability,
\(d_0\in \Delta (\Sset) \) is the initial state distribution, and \(\gam\in(0,1)\) is the discount factor.

Given a policy \(\pi(a\mid s)\), the value function under an MDP with transition-reward kernel \(\nu\) is defined as
$
V_{\nu}^{\pi}(s) = \mathbb{E}_{\pi,\nu}\left[ \sum_{t=0}^{\infty}\gamma^t r_t\,\middle|\,s_0=s\right],
$
where \(a_t\sim\pi(\cdot\mid s_t)\) and \((r_t,s_{t+1})\sim\nu(\cdot\mid s_t,a_t)\). The corresponding \(Q\)-function, which maps a state-action pair to its expected long-term return, is
$Q_{\nu}^{\pi}(s,a)=\mathbb{E}_{(r,s')\sim\nu(\cdot\mid s,a)}
\left[r+\gamma V_{\nu}^{\pi}(s')\right].$
Accordingly, the value function can also be written as
$
V_{\nu}^{\pi}(s)=
\mathbb{E}_{a\sim\pi(\cdot\mid s)}\left[
Q_{\nu}^{\pi}(s,a)\right].
$
Offline RL learns a policy from a fixed dataset of trajectories
$
\mathcal D
=
\left\{(s_{0,i}, a_{0,i}, r_{0,i}, \cdots, s_{|\tau_i|,i}, a_{|\tau_i|,i}, r_{|\tau_i|})
\right\}_{i=1}^{N},
$
collected by a behavior policy \(\pi_b\), without further interaction with the environment \citep{levine2020offline}. Its objective is
\(
\max_{\pi}\;\mathbb{E}_{s_0\sim d_0}
\left[V_{\nu}^{\pi}(s_0)\right].
\)

\subsection{Distributionally Robust Offline Reinforcement Learning}
\label{subsec:gdro-preliminary}
Deployment shifts in transitions or rewards can cause severe performance degradation for offline RL \citep{fujimoto2019off,kumar2020conservative}. Such shifts arise naturally in practice, e.g., from mismatched robot dynamics \cite{robut_learning_simulation_muratore2022robot} or changes in demand, grid conditions, and device parameters in power systems \cite{RL_power_chen2022reinforcement}.
To improve robustness under plausible deployment shifts, distributionally robust offline RL (\problem) optimizes the policy for worst-case performance over an uncertainty set of transition-reward distributions consistent with the offline data \citep{panaganti2022robust,xu2010distributionally,shi2024distributionally}:
\begin{equation}
    \max_{\pol}
    \;
    \min_{\nu\in \mathcal U} \;
    \E_{s_0\sim d_0}
    \left[
        \V_{\nu}^\pol(s_0)
    \right],
    \label{eq:robust-rl}
\end{equation}
where $\mathcal U$ is an uncertainty set of the transition-reward kernels.
\rev{Following existing offline RL studies~\citep{double_pssimism_blanchet2023double,shi2024distributionally,zhang2025model,minimax_optima_linear_approximation_DRORL_liu2024minimax,offline_DR_linear_MDP_wang2024sample,panaganti2022robust},
we assume that the initial-state distribution \(d_0\) remains fixed during evaluation.
The formulation in~\eqref{eq:robust-rl} can be extended to accommodate uncertainty in initial conditions through distributionally robust optimization. Specifically, introducing an ambiguity set $\mathcal U_0(d_0)$ around the nominal initial-state distribution $d_0$ yields
\(
    \max_{\pi}
    \inf_{\widetilde d_0\in\mathcal U_0(d_0)}
    \inf_{\nu\in\mathcal U}
    \mathbb E_{s_0\sim\widetilde d_0}
    \left[ V^\pi_\nu(s_0)\right].
\)
The additional minimization over $\widetilde d_0$ explicitly accounts for uncertainty in the initial distribution. }

\paragraph{Rectangularity}
Many existing studies adopt different rectangularity structures for the uncertainty set $\mathcal U$. Many consider $(s,a)$-rectangular sets,
$
\mathcal U=\prod_{(s,a)\in\mathcal S\times\mathcal A}\mathcal U_{s,a},
$ where
$\mathcal U_{s,a}\subseteq\Delta(\mathcal S\times\mathcal R),$
which assume that transition-reward distributions are independent across state-action pairs \citep{shi2024distributionally,clavier2024nearoptimal,li2025rectangularity}. This yields the robust Bellman operator
$
(\mathcal T_{\mathrm{rect}}^{\pi}V)(s)
=
\E_{a\sim\pi(\cdot\mid s)}
\left[
\inf_{\nu_{s,a}\in\mathcal U_{s,a}}
\E_{(r,s')\sim\nu_{s,a}}
[r+\gamma V(s')]
\right],
$
allowing worst-case evaluation to decompose across state-action pairs  by locally searching adversarial distributions independently. More generally, $s$-rectangular sets \citep{xu2010distributionally,wiesemann2013robust} allow coupling across actions at the same state while remaining independent across states:
$
\mathcal U=\prod_{s\in\mathcal S}\mathcal U_s,
$ where $
\mathcal U_s\subseteq\{\mathcal A\rightarrow\Delta(\mathcal S\times\mathcal R)\}.
$

The independence assumptions of $(s,a)$- and $s$-rectangularity can be inappropriate in practice. For example, shared physical parameters such as robot mass, contact friction, or controller gain can jointly affect transitions across many states and actions in robot control \citep{peng2018sim}. Rectangular uncertainty sets may therefore combine transition kernels that cannot coexist in a single environment, leading to overly conservative policies. We instead consider non-rectangular uncertainty sets,
\(
\mathcal U \subseteq \left\{\mathcal S\times\mathcal A\rightarrow \Delta(\mathcal S\times\mathcal R)\right\},
\)
without $(s,a)$- or $s$-rectangular factorization constraints.

\paragraph{Distributional discrepancy measure}
An uncertainty set is commonly defined around a nominal distribution \(P_\circ\) as
$
\mathcal U=\{P:D(P,P_\circ)\le \epsilon\},
$
where the distribution discrepancy measure \(D\) determines which distribution shifts are considered plausible. Many robust RL methods use \(\phi\)-divergences, such as KL divergence \citep{DRQL_liu2022distributionally,shi2024distributionally,chen2025sample},
$
D_\phi(P,Q)=\int \phi\!\left(\frac{\mathrm dP}{\mathrm dQ}\right)\mathrm dQ,
$
which often yield computationally convenient formulations but ignore the support space. They either restrict candidate distributions to the support of the training distribution, as with KL divergence, or ignore support-space geometry and may admit unrealistic shifts, as with TV distance. Wasserstein metrics \citep{dam2025online,xu2026efficient,coache2026robust},
$
D_{\mathrm W}(P,Q)=
\inf_{\gamma\in\Gamma(P,Q)}
\left(\mathbb E_{(x,y)\sim\gamma}\|x-y\|^p\right)^{1/p},
$
capture both probability-mass and support in distribution shifts, but they bring computational tractability issues for continuous support space and often require conservative approximations.
Recent work~\citep{wen2026distributionally,wen2025distributionally} construct uncertainty sets with diffusion models to address the limitations of conventional discrepancy measures. However, sampling from diffusion models is computationally expensive, which limits their use for modeling transition distributions in RL, where next states must be sampled repeatedly during training. In this work, we introduce a discrepancy measure between conditional transition distributions based on guided flow models, which generate samples efficiently by transporting noise to data along a learned velocity field.
In Section~\ref{subsec:method-fm-probability-modeling}, we show that the flow-based uncertainty set keeps the modeled transitions consistent with the offline data distribution and yields a tractable offline RL algorithm.

\subsection{Flow Model and Guided Flow Matching}
\label{subsec:fm-preliminary}

\paragraph{Flow matching.}
A flow model transports a simple source distribution \(p_0\), such as a standard Gaussian, to a data distribution \(p_1\) through the ODE
$
\frac{\mathrm dX_k}{\mathrm dk}=u_k(X_k), k\in[0,1],
$
where the vector field \(u_k\) induces a flow \(X_k=\Phi_k(X_0)\) for \(X_0\sim p_0\), with intermediate distributions \(p_k=(\Phi_k)_\#p_0\) \citep{lipman2022flow,lipman2024flow}. Flow matching approximates \(u_k\) with a parameterized field \(u_\theta(x,k)\) using tractable conditional probability paths indexed by endpoint pairs \(Z=(X_0,X_1)\). Each path \(p_k(x\mid Z)\) is associated with a conditional vector field \(u_k(x\mid Z)\), whose marginal satisfies
$
u_k(x)=\mathbb E\!\left[u_k(X_k\mid Z)\mid X_k=x\right].
$
For the linear interpolation \(X_k=(1-k)X_0+kX_1\), the target velocity is \(X_1-X_0\), yielding the conditional flow-matching loss
$
J_{\mathrm{CFM}}(\theta)=\mathbb E_{k\sim\mathrm{Unif}[0,1],\,(X_0,X_1)\sim q}\left[\left\|u_\theta(X_k,k)-(X_1-X_0)\right\|_2^2\right].
$
The conditional and marginal flow-matching objectives differ only by a parameter-independent constant and therefore share the same population minimizers.

\paragraph{Guided flow models.}
In RL, generative models are needed to learn the conditional dynamic distribution \(P(\cdot\mid s_t,a_t)\). Let \(y=(s_t,a_t)\) denote the state-action condition. We model this distribution using guided flow matching \citep{zheng2023guided}, which combines conditional flow matching with classifier-free guidance. To learn both conditional and unconditional vector fields with a single model, we sample \(\zeta\sim\operatorname{Bernoulli}(p_{\mathrm{drop}})\) with \(p_{\mathrm{drop}}\in(0,1)\) and define \(\widetilde Y=\varnothing\) if \(\zeta=1\) and \(\widetilde Y=y\) otherwise. The parameterized vector field \(u_\theta(x,k,y)\), with \(y\in(\mathcal S\times\mathcal A)\cup\{\varnothing\}\), is trained using
\begin{equation}
J_{\mathrm{GFM}}(\theta)=\mathbb E\left[\left\|
u_\theta(X_k,k,\widetilde Y)-(X_1-X_0)\right\|_2^2\right],
\label{eq:guided-cfm-loss}
\end{equation}
where the expectation is over the data \((X_1,Y)\), source \(X_0\), interpolation time \(k\), and dropout variable \(\zeta\).
During sampling, the flow model generates samples through the guided ODE
\(
\frac{\mathrm dX_k}{\mathrm dk}=u_\theta^{\mathrm{gfm}}(X_k,k,y),
X_0\sim p_0, \label{eq:prelim-conditional-fm-ode}
\)
where the guided vector field is
\begin{equation}
u_\theta^{\mathrm{gfm}}(x,k,y) =\lambda_{\mathrm{gfm}}u_\theta(x,k,y)
+ (1-\lambda_{\mathrm{gfm}}) u_\theta(x,k,\varnothing), \lambda_{\mathrm{gfm}}\ge 0.
\label{eq:prelim-cfg-guided-field}
\end{equation}
Here, \(\lambda_{\mathrm{gfm}}=0\) gives the unconditional field, and increasing \(\lambda_{\mathrm{gfm}}\) strengthens conditioning by extrapolating away from the unconditional field. In the following, we denote by \(X_\theta:\mathcal S\times\mathcal A\rightarrow\mathcal X\) the sampling model and by \(P_\theta:\mathcal S\times\mathcal A\rightarrow\Delta(\mathcal X)\) the corresponding endpoint distribution of \(X_1\).

\section{Generative Uncertainty Modeling by Flow Models}
\label{subsec:method-fm-probability-modeling}

In \problem~\eqref{eq:robust-rl}, an ideal uncertainty set \(\mathcal U\) should flexibly accommodate temporal dependence across transition-reward kernels, capture diverse yet plausible transition-reward distributions, and lead to tractable robust RL solutions. To achieve these goals, we construct the uncertainty set using a flow model.

\paragraph{Non-rectangular uncertainty set based on flow models.}
To capture dependencies among transition-reward distributions across state-action pairs, we introduce a conditional flow model
$X_{\theta}:\mathcal S\times\mathcal A \rightarrow(\mathcal S\times\mathcal R)^H,
$
which generates an \(H\)-step reward-state trajectory
$
\tau=(r_0,s_1,r_1,s_2,\ldots,r_{H-1},s_H).
$
Let \(P_{\theta}(\tau\mid s,a)\) denote the implicit trajectory distribution induced by \(X_\theta\). When trained on the offline dataset \(\mathcal D\) using guided flow matching, \(P_{\theta}(\tau\mid s,a)\) approximates the offline trajectory distribution \(P_\circ(\tau\mid s,a)\) induced by the transition-reward kernel \(\nu(r,s'\mid s,a)\) and behavior policy \(\pi_b\). In particular, when \(H=1\), \(P_\theta(r_0,s_1\mid s,a)\) reduces to a one-step transition-reward kernel $\nu$.
We define the generative uncertainty set in the flow-model parameter space as
\begin{equation}\label{eqn:uncertianty_set_flow_general}
\mathcal U_{\mathrm G}=\left\{P_{\theta}:D(P_{\theta},P_\circ)\le \epsilon\right\},
\end{equation}
where \(D\) is a distributional discrepancy measure and \(\epsilon\) controls the uncertainty-set size. Varying the shared parameter \(\theta\) produces a family of trajectory distributions that remain close to the offline distribution. This shared parameterization naturally induces a non-rectangular uncertainty structure.

\paragraph{Distribution discrepancy measure based on flow matching.}
It remains to specify the discrepancy measure \(D\) in \eqref{eqn:uncertianty_set_flow_general}. Using a \(\phi\)-divergence  ignores the geometry of sample space and is limited in capturing meaningful support shifts. Moreover, because \(P_\theta\) is defined implicitly by a flow sampler, such divergences can not be directly expressed by $\theta$. Wasserstein metrics require solving the computationally difficult optimal transport problems on the parameterized space of the flow model.

Instead of relying on conventional discrepancy measures, we define the uncertainty set using the guided flow-matching loss as
\begin{equation}\label{eqn:uncertainty_set_flow}
\mathcal U_{\mathrm G}=\left\{P_\theta: J_{\mathrm{GFM}}(\theta)\le \epsilon \right\},
\end{equation}
where \(J_{\mathrm{GFM}}(\theta)\) is given in \eqref{eq:guided-cfm-loss}. The guided flow-matching loss is ODE-simulation-free and can be efficiently computed, enabling efficient optimization without additional density estimation or reformulation. Moreover, Proposition~\ref{lem:fm-wasserstein-consistency} shows that \(\mathcal U_{\mathrm G}\) is contained in the Wasserstein-2 uncertainty set
$
\mathcal U_W(P_\circ;\epsilon_W) = \left\{ P_\theta:\mathbb E_Y \left[ W_2^2\!\left(P_\theta(\cdot\mid Y),P_\circ(\cdot\mid Y)\right) \right] \le \epsilon_W \right\},
$
linking the tractable flow-matching constraint to an expressive measure of distributional shift.

\begin{proposition}
\label{lem:fm-wasserstein-consistency}
Let \(Y\) be the state-action pair under the offline distribution and let \(\Pw(\cdot\mid Y)\) denote the flow-model endpoint distribution. Under Assumptions~\textup{(A1)--(A4)} in Appendix~\ref{app:fm-consistency-proof}, it holds that
\begin{equation}
    \E_Y\!\left[
        W_2^2\!\left(P_{\theta}(\cdot\mid Y),P_\circ(\cdot\mid Y)\right)
    \right]
    \leq
e^{2L_{\mathrm{gfm}}}
    C_{\mathrm{gfm}}J_{\mathrm{GFM}}(\theta),
    \label{eq:fm-wasserstein-consistency}
\end{equation}
where \(W_2\) is the Wasserstein-2 metric, $L_{\mathrm{gfm}}$ is the Lipschitz constant of the vector field model $u_{\theta}$ with respect to $X$, and $C_{\mathrm{gfm}}=\lambda_{\mathrm{gfm}}^2/(1-p_{\mathrm{drop}})
+(1-\lambda_{\mathrm{gfm}})^2/p_{\mathrm{drop}}$.
\end{proposition}
The proof of Proposition~\ref{lem:fm-wasserstein-consistency} is provided in Appendix~\ref{app:fm-consistency-proof}. The Proposition connects the flow-based uncertainty set in \eqref{eqn:uncertainty_set_flow} to a Wasserstein uncertainty set \citep{abdullah2019wasserstein} by showing that any \(P_\theta\in\mathcal U_{\mathrm G}\) satisfies an averaged Wasserstein-2 distribution discrepancy bound with
$\epsilon_{\mathrm W}=e^{2L_{\mathrm{cfg}}}C_{\mathrm{cfg}}J_{\mathrm{GFM}}(\theta).$
Thus, under the conditions of the Proposition, \problem with the generative uncertainty set \eqref{eqn:uncertainty_set_flow} remains distributionally consistent with the training distribution \(P_\circ\). Meanwhile, the expressiveness of flow models enables \(\mathcal U_{\mathrm G}\) to represent diverse yet plausible state-reward trajectories with high fidelity, capturing realistic deployment shifts. In the following sections, we show that this uncertainty set also leads to tractable \problem algorithms.

\section{\ouralg Algorithm}

In this section, we develop \ouralg by incorporating the advantageous generative uncertainty set in \eqref{eqn:uncertainty_set_flow} into \problem.

\subsection{Challenges of Generative Uncertainty Incorporation}
Developing a \problem algorithm typically requires addressing two key challenges. First, limited coverage of offline data causes extrapolation error in value estimation, as value estimates become unreliable for unseen state-action pairs. Second, distribution shifts in transition or reward distributions in deployment environment cause generalization error.

Many existing studies \cite{double_pssimism_blanchet2023double,shi2024distributionally,offline_DR_linear_MDP_wang2024sample} address these challenges under rectangularity, enabling robust Bellman updates
$Q(s,a)=\inf_{\nu_{s,a}\in\mathcal U_{s,a}}
\E_{(r,s')\sim\nu_{s,a}}
\left[r+\gamma V(s')\right].
$
Some methods further assume linear MDPs \cite{offline_DR_linear_MDP_wang2024sample,DRORL_linear_ma2022distributionally} or tabular state-action spaces \cite{tabular_DRORL_zhou2021finite}, enabling closed-form confidence bounds for conservative value estimation. In contrast, our flow-based uncertainty set in \eqref{eqn:uncertainty_set_flow} requires neither rectangularity nor linear or tabular assumptions. Consequently, robust Bellman decomposition and closed-form confidence bounds are unavailable, calling for new methods for worst-case environment search and conservative value estimation from finite offline data.

\begin{algorithm}[t!]
    \caption{\ouralg: Generative Uncertainty-Augmented Robust Offline RL}\label{alg:meta}
\begin{algorithmic}[1]
\raggedright
\Require Offline dataset \(\D\)
\State Pretrain a policy $\pi=\pi_0$ with its value functions $V_{\psi}^{\pi}$, $Q_{\phi}^{\pi}$ and a flow model \(X_\theta\) on \(\D\)\label{line:pretrain}
\For{ each training step }
    \State Finetune flow model $X_{\theta}$ by \eqref{eq:method-ppo-objective}  to identify an adversarial model in the generative uncertainty set given policy $\pi$. \label{line:finetune}
    \State Sample a set $\mathcal{B}$ of $H-$step state-reward trajectories by $X_{\theta}$ based on $(s,a)\in\mathcal{D}$.\label{line:sample}
    \State Update value functions $Q_{\phi}^\pi, V_{\psi}^\pi$ and the policy $\pi$ on $\mathcal{B}$ by offline $Q$ learning.\label{line:policy}
\EndFor
\vfill
\end{algorithmic}
\end{algorithm}

\subsection{\ouralg Framework}
To address the challenges introduced by generative uncertainty, we develop \ouralg in Algorithm~\ref{alg:meta}, which separately handles distribution shift and finite offline coverage. \ouralg first trains an initial policy \(\pi\) on \(\mathcal D\) and estimates its value functions \(V_{\psi}^{\pi}\) and \(Q_{\phi}^{\pi}\) in Line~\ref{line:pretrain}. Meanwhile, it trains a flow model \(X_{\theta}\) on \(\mathcal D\), thereby preserving the transition-reward information from the offline data.

We solve the distributionally robust problem through nested max--min optimization, alternately updating the flow model \(X_{\theta}\) and policy \(\pi\) with competing value objectives.
At each iteration in Line~\ref{line:finetune}, given the current policy \(\pi\), we adversarially fine-tune \(X_{\theta}\) within the generative uncertainty set \eqref{eqn:uncertainty_set_flow} to identify a trajectory distribution \(P_{\theta}(\tau\mid s,a)\) that minimizes the \(H\)-step bootstrapped value:
\begin{equation}
\min_{\theta\in \mathcal U_{\mathrm G}}\hat V_{\theta}^{\pi}(s),\;\hat V_{\theta}^{\pi}(s)=\mathbb E_{\substack{a\sim\pi(\cdot\mid s),\
\tau\sim P_{\theta}(\cdot\mid s,a)}}\left[\sum_{h=0}^{H-1}\gamma^h r_h+\gamma^H V_{\psi}^{\pi}(s_H)\right],
\label{eqn:V-target}
\end{equation}
where \(V_{\psi}^{\pi}\) is the value fitted in the previous iteration.
When \(H=1\), the value expansion reduces to the standard Bellman update. Using \(H>1\) can benefit offline RL as it reduces reliance on the bootstrapped value \(V_{\psi}^{\pi}(s_H)\) evaluated for state $s_H$ possibly not covered by offline data. However, an overly large \(H\) can amplify distribution shift due to policy mismatch over long rollouts.
Line~\ref{line:sample} then samples adversarial trajectories using the resulting model \(P_{\theta}\) based on $(s,a)\in\mathcal D$, which are stored in $\mathcal B$ to train the policy \(\pi\) with optimized value functions \(Q_{\phi}^{\pi}\) and \(V_{\psi}^{\pi}\) in Line~\ref{line:policy}.

In the max--min iteration, both optimization steps suffer from limited offline coverage. Moreover, since the flow model is implicit, directly optimizing expectations under its induced distribution \(P_\theta\) is challenging. We therefore reformulate \eqref{eqn:V-target} into tractable objectives that can be conservatively evaluated using the offline dataset, with a concrete optimization objective derived below.

\subsubsection{Adversarial Flow-Model Finetuning}\label{sec:flow_model_finetuning}

\paragraph{Value evaluation based on an offline dataset}
We first reformulate \eqref{eqn:V-target} for adversarial fine-tuning of the flow model. Direct evaluation of \eqref{eqn:V-target} requires sampling actions from \(\pi\) and trajectories from \(P_\theta\). However, because the flow model \(X_\theta\) is trained on an offline dataset \(\mathcal D\) with limited state-action coverage, \(P_\theta(\cdot\mid s,a)\) can be unreliable for unseen pairs. Sampling actions directly from \(\pi\) may therefore query the flow model on $(s,a)\notin\mathcal D$, causing extrapolation error of value estimates.

We estimate the value \eqref{eqn:V-target} without evaluating new actions out of the offline data by Inverse Propensity Weighting (IPW).  Given dataset $\mathcal D$, we can reformulate the averaged objective \eqref{eqn:V-target} as
\begin{equation}\label{eqn:propensity}
\mathbb{E}_{\tau\sim P_{\theta}(\cdot\mid s,a),a\sim \pi(\cdot\mid s),s\in\mathcal D}\bigl[E(\tau)\bigr]\approx \mathbb{E}_{\tau\sim P_{\theta}(\cdot\mid s,a),(s,a)\in\mathcal D}\bigl[w_{\pi}E(\tau)\bigr],
\end{equation}
where $E(\tau)=\sum_{h=0}^{H-1}\gam^h r_h
    +\gam^H V_{\psi}^{\pi}(s_H)$ is the value expansion of reward-state trajectory $\tau$ and $w_{\pi}=\frac{\pi(a\mid s)}{\pi_0(a\mid s)}$. Here, we use the pretrained policy $\pi_0$ in Line~\ref{line:pretrain} as a surrogate of the behavior policy $\pi_{b}$.  If we learn a deterministic policy $\pi$ based on $Q^{\pi}_{\phi}$, we approximate the weight as $ w_{\pi}
    = \frac{1}{\pi_0(a\mid s)}\mathrm{softmax}\left({\beta\cdot Q^{\pi}_{\phi}(s,a)}\right)$ with constant $\beta>0$ using $Q^{\pi}_{\phi}$ fitted in the previous iteration.

    \rev{Eqn.~\eqref{eqn:propensity} provides a policy-dependent adversarial objective by reweighting the initial action toward the current policy.
For $H=1$, it reduces to a policy-aware one-step Bellman value expansion while a multi-step state-reward expansion with $H>1$ can improve the value evaluation accuracy by reducing reliance on the terminal bootstrap of value function $V_{\psi}$ as is also demonstrated by \cite{ding2024diffusion}. However, the actions at steps from $h=1$ to $H-1$ do not follow $\pi$, introducing policy-mismatch error.  Therefore, the horizon $H$ needs to be properly selected to to balance the benefits of multi-step expansion against the accumulated policy-mismatch error, as illustrated by the horizon ablation in Figure~\ref{fig:h_abl}.}
\rev{In addition, we compare \ouralg with a variant, \textbf{GURO-RL-Seq}, in Section~\ref{app:mujoco-variants}. This variant avoids policy mismatch by employing one-step flow predictions under the current policy. The comparison demonstrates that Eqn.~\eqref{eqn:propensity} provides an effective surrogate for policy-aware value evaluation.}

The objective in \eqref{eqn:propensity} enables approximate policy evaluation using the offline dataset.  However, a low value does not necessarily correspond to a plausible adversarial trajectory generator, since different state-action pairs may have different margins for value degradation: some rewards may already be near their plausible lowest, while others may still have substantial room to decrease. Directly minimizing \eqref{eqn:propensity} may therefore push some trajectory kernels to generate unrealistically low values. To generate plausible worst-case returns, we define a relative value objective by comparing against a reference as
\begin{equation}\label{eqn:relative_value}
\mathbb{E}_{\tau\sim P_{\theta}(\cdot\mid s,a),(s,a)\in\mathcal D}\bigl[w_{\pi}\Delta_E(\tau)\bigr]=\mathbb{E}_{\tau\sim P_{\theta}(\cdot\mid s,a),(s,a)\in\mathcal D}\bigl[w_{\pi}\cdot\left(E(\tau)-\mathbb{E}_{\mathcal D}\left[E(\tau_{\mathcal D}(s,a))\right]\right)\bigr],
\end{equation}
where the reference $\mathbb{E}_{\mathcal D}\left[E(\tau_{\mathcal D}(s,a))\right]$ is the average reward over the trajectory $\tau_{\mathcal D}(s,a)$ drawn from $\mathcal D$ with initial $(s,a)$.
The relative value objective facilitates adversarial fine-tuning of the flow model so that its value objective can be evaluated more accurately for each state-action pair.

\paragraph{Tractable Reformulation}
Given the relative value objective \eqref{eqn:relative_value} and the generative uncertainty set \eqref{eqn:uncertainty_set_flow}, Line~\ref{line:finetune} of \ouralg can search the worst-case trajectory kernel with the objective
\begin{equation}\label{eqn:DRO_objective_relative}
    \min_{\theta}  \mathbb{E}_{\tau\sim P_{\theta}(\cdot\mid s,a),(s,a)\in\mathcal D}\bigl[w_{\pi}\Delta_E(\tau)\bigr],\;\mathrm{s.t.}\; J_{\mathrm{GFM}}(\theta)\leq \epsilon.
\end{equation}
While the constraint is the tractable guided flow-matching loss $J_{\mathrm{GFM}}(\theta)$, the objective in \eqref{eqn:DRO_objective_relative} depends on the flow-model parameter \(\theta\) through its implicit distribution \(P_\theta\), so it can not be directly optimized. We therefore reformulate \eqref{eqn:DRO_objective_relative}  as an optimization objective over \(\theta\) using flow policy optimization \citep{mcallister2025flow}. \rev{} Let \(\theta_{\mathrm{old}}\) denote the flow-model parameters from the previous iteration. The parameters \(\theta\) are updated by transforming \eqref{eqn:DRO_objective_relative} into the PPO-style objective:
\begin{subequations}
\begin{align}
\max_{\theta}\;&\mathbb{E}_{\tau\in P_{\theta_{\mathrm{old}}}(\cdot\mid s,a),(s,a)\in\mathcal D}
        \left[\min\!\left(
            r_{\theta}(\tau)A(\tau),
            \mathrm{clip}\!\left(
                r_{\theta}(\tau),1-\epsilon_{\mathrm{ppo}},1+\epsilon_{\mathrm{ppo}}
            \right)A(\tau)
        \right)\right]\label{eqn:ppo_objective}\\
 & \mathrm{s.t.} \; J_{\mathrm{GFM}}(\theta)\leq \epsilon,
\end{align} \label{eq:method-ppo-objective}
\end{subequations}
where $A(\tau)= -w_{\pi}\Delta_E(\tau)$ is the relative objective in \eqref{eqn:relative_value}, $r_{\theta}(\tau)=\exp(\hat{J}_{\mathrm{GFM}}(\theta_{\mathrm{old}})-\hat{J}_{\mathrm{GFM}}(\theta))$ approximates a scaled likelihood ratio between $P_{\theta}$ and $P_{\theta_{\mathrm{old}}}$ when $\hat{J}_{\mathrm{GFM}}(\theta)=\frac{1}{N_{\epsilon}}\sum_{i=1}^{N_{\epsilon}}\left[
\left\|
u_\theta^{gfm}(\tau_{k_i},k_i, (s,a))-(\tau-\epsilon_i)
\right\|_2^2
\right]$ with  $\epsilon_i\sim\mathcal{N}(0,\mathbf{I}), k_i\sim \mathrm{Uniform}([0,1])$ and $\tau_{k_i}=(1-k_i)\epsilon_i+k_i \tau$. \rev{Intuitively, reducing the FM loss improves the model's fit to sampled trajectories. Under the optimal transport schedule, this loss
is connected to an expected ELBO over noise-perturbed samples, motivating
$r_{\theta}(\tau)$
as a proxy for relative trajectory likelihood \citep{mcallister2025flow}.}

The value objective \eqref{eqn:V-target} is reformulated as the constrained optimization problem \eqref{eq:method-ppo-objective} over the flow-model parameters \(\theta\), which can be solved using standard constrained optimizers. In this work, we adopt a Lagrangian method. We introduce a nonnegative multiplier \(\mu\ge 0\) and optimize
$\theta \leftarrow \arg\max_{\theta}
\left( L_{\mathrm{ppo}}(\theta,\mathcal D)
-\mu\bigl(\Jfm(\theta;\mathcal D)-\epsilon\bigr) \right),
\label{eq:method-inner-loss}
$
where \(L_{\mathrm{ppo}}(\theta,\mathcal D)\) is the objective in \eqref{eqn:ppo_objective}. Given the updated \(\theta\), the multiplier is updated by projected dual ascent:
$\mu\leftarrow\left[\mu+\eta_\mu
\bigl(\Jfm(\theta;\mathcal D)-\epsilon\bigr)\right]_+,
\label{eq:method-dual-update}
$
where \(\eta_\mu>0\) is the dual step size. This alternating update solves \eqref{eq:method-ppo-objective}.

\subsubsection{Conservative Policy Update}
Given the fine-tuned flow model, Line~\ref{line:sample} of \ouralg samples a set \(\mathcal B\) of plausible adversarial trajectories on which the previous policy performs poorly. Although the flow model can generate trajectories from arbitrary initial state-action pairs, the learned kernel $P_{\theta}(\cdot\mid s,a)$ may be unreliable for pairs not in the offline dataset, so we generate trajectories only from observed \((s,a)\in \mathcal D\), rather than querying \(P_\theta(\cdot\mid s,a)\) outside the offline data support. Thus, \(\mathcal B\) remains supported by the offline data while capturing plausible shifts in rewards and transitions. Line~\ref{line:policy} then applies conservative offline RL methods \cite{kostrikov2021offline,kumar2020conservative,fujimoto2019off} to update the policy based on the augmented trajectories in \(\mathcal B\). Instantiations of  Line~\ref{line:policy} with different offline RL backbones are provided in Section~\ref{app:additional_backbones}. In this way, \ouralg addresses distribution shift and limited offline coverage while exploiting generative uncertainty to improve policy robustness aware of diverse yet plausible environment shifts.

\section{Experimental Evaluation}
\label{evaluation_baseline}

We evaluate \ouralg along four dimensions:
(i)~\textbf{OOD robustness} (Appendix~\ref{sec:supp_main}): comparison with standard, robust, and generative-model baselines, including methods combining these paradigms, under OOD dynamics;
(ii)~\textbf{Design ablations} (Appendix~\ref{sec:abl_res}):  evaluation of \ouralg with different offline RL backbones for Line~\ref{line:policy}, assessment of IPW effectiveness, sensitivity to the budget $\epsilon$ and rollout horizon $H$;
\rev{(iii)~\textbf{Variant Comparisons} (Appendices~\ref{app:mujoco-variants}): evaluate joint generation against
two sequential variants that use different uncertainty-set structures;}
(iv)~\textbf{Domain application:} an EPANET-based Water-Distribution-Network (WDN) control case study assessing robustness to realistic dynamics shifts (Appendix~\ref{app:water_case_study}).

\paragraph{Datasets.}
For the default application, we use \textbf{Minari} MuJoCo datasets for \textit{Hopper} (\textbf{H}), \textit{HalfCheetah} (\textbf{HC}), and\textit{ Walker2d} (\textbf{W})~\cite{minari}.
\textit{Simple-Medium} (\textbf{SM}) and \textit{Medium-Expert} (\textbf{ME}) mix the corresponding datasets equally at the trajectory level, preserving temporal consistency for multi-step targets.
Task--dataset settings are abbreviated as, e.g., \textbf{H-SM}.

\paragraph{Baselines.}
We compare \ouralg with the following baselines.
\textbf{\iql}~\cite{kostrikov2021offline} is a standard offline RL method and the default backbone for \ouralg.
The backbone experiments additionally use \textbf{\bcq}~\cite{fujimoto2019off} and \textbf{\cql}~\cite{kumar2020conservative}; all other experiments use \iql for \ouralg.
\textbf{\atla}~\cite{zhang2021robust} alternates policy training with a learned adversary that perturbs state observations.
\textbf{\rfqi}~\cite{panaganti2022robust} learns from offline data using robust Bellman backups under total-variation transition uncertainty.
\textbf{\rsc}~\cite{ding2023seeing} combines state interventions with a learned structural causal model to improve robustness against spurious correlations.
\textbf{\romb}~\cite{chen2025policy} jointly learns a robust policy and an adversarial world model through KL-constrained Stackelberg optimization.
\textbf{\fwm} is our flow-matching adaptation of \dwm~\cite{ding2024diffusion}, using non-adversarial multi-step rollouts for value learning.
\textbf{\plrpvl}~\cite{berdica2024robust} prioritizes replay across pretrained world models using positive value loss as a regret proxy, adapted here to a fixed flow ensemble.
\rev{\textbf{\rambo}~\citep{rigter2022rambo} trains a policy on rollouts from adversarial one-step dynamics models with TV-based uncertainty set.}
Implementation and adaptation details are provided in Appendix~\ref{app:baseline_detail}.

\paragraph{Setup.}
For the default application, training consists of two stages: Stage-1 pretrains a shared backbone (Default \iql), and Stage~2 continues from its pretrained parameters for $25\%$ of the Stage~1 update count, inserting one method-specific update after every $10$ standard backbone updates to improve training efficiency. For each task, all applicable methods use the same number of training epochs with three random seeds. \rfqi follows its native training procedure with robust Bellman updates rather than the two-stage protocol, while using the same dataset and evaluation protocol.
For evaluation, we use \textbf{Robust Gymnasium}~\citep{gu2025robust} to construct one nominal and $12$ OOD environments per task by independently scaling morphology, friction, or gravity parameters by factors in $\{0.8,0.9,1.1,1.2\}$. We report the mean and standard deviation of normalized scores across seeds. Detailed  experimental settings are provided in Appendix~\ref{app:train_detail}.

\subsection{Main Results}
\definecolor{bestcell}{RGB}{214,234,248}
\definecolor{ourred}{RGB}{192,0,0}
\definecolor{stdgray}{gray}{0.45}
\providecommand{\best}[1]{{\setlength{\fboxsep}{1.6pt}\colorbox{bestcell}{$#1$}}}
\providecommand{\std}[1]{{\color{stdgray}\scriptsize$\pm#1$}}
\providecommand{\iql}{IQL}\providecommand{\atla}{ATLA}\providecommand{\rfqi}{RFQI}\providecommand{\rsc}{RSC}\providecommand{\romb}{ROMB}\providecommand{\fwm}{FWM}\providecommand{\plrpvl}{PLR-PVL}

\begin{table*}[t]
\centering
\setlength{\tabcolsep}{4pt}
\renewcommand{\arraystretch}{1.06}
\newcommand{\oodscenario}[1]{\cellcolor{black!6}#1}
\resizebox{\textwidth}{!}{
\begin{tabular}{@{}c@{\hspace{6pt}}l@{\hspace{6pt}}c c ccc ccc c@{}}
\toprule
\multirow{2}{*}[-2.5pt]{\textbf{Task}} & \multirow{2}{*}[-2.5pt]{\textbf{Scenario}} & \multicolumn{1}{c}{\textbf{Offline RL}} & \multicolumn{1}{c}{\textbf{World Model}} & \multicolumn{3}{c}{\textbf{Robust RL}} & \multicolumn{4}{c}{\textbf{Robust RL with Generative Model}} \\
\cmidrule(lr){3-3}\cmidrule(lr){4-4}\cmidrule(lr){5-7}\cmidrule(lr){8-11}
 & & \textbf{\iql{}} & \textbf{\fwm{}} & \textbf{\atla{}} & \textbf{\rfqi{}} & \textbf{\rsc{}} & \textbf{\romb{}} & \textbf{\plrpvl{}} & \textbf{\rambo{}} & \textcolor{ourred}{\textbf{\ouralg}} \\
\midrule
\multirow{5}{*}[-2pt]{\textbf{H-SM}}
 & Nominal & $84.3$\,\std{4.8} & $87.7$\,\std{5.0} & $82.2$\,\std{7.7} & $83.6$\,\std{3.4} & $89.1$\,\std{2.4} & $87.6$\,\std{5.8} & $87.2$\,\std{4.4} & $76.0$\,\std{3.4} & \best{89.9}\,\std{2.4} \\
 & \oodscenario{Morphology} & $49.2$\,\std{0.8} & $48.4$\,\std{4.6} & $49.8$\,\std{4.5} & \best{52.5}\,\std{1.0} & $49.8$\,\std{2.7} & $51.6$\,\std{2.2} & $48.3$\,\std{8.3} & $26.6$\,\std{3.1} & $48.1$\,\std{7.9} \\
 & \oodscenario{Friction} & $42.7$\,\std{11.3} & $43.8$\,\std{5.3} & $52.8$\,\std{4.9} & $35.0$\,\std{3.7} & $49.2$\,\std{13.0} & $47.8$\,\std{7.0} & $46.3$\,\std{6.6} & $45.9$\,\std{2.9} & \best{53.1}\,\std{8.5} \\
 & \oodscenario{Gravity} & $60.0$\,\std{17.5} & $64.7$\,\std{7.7} & $68.2$\,\std{11.2} & $45.7$\,\std{3.2} & $67.2$\,\std{13.4} & $64.2$\,\std{14.4} & $65.9$\,\std{13.5} & $53.7$\,\std{1.5} & \best{72.0}\,\std{13.0} \\
\cmidrule(lr){2-11}
 & \textbf{Average} & $59.1$ & $61.2$ & $63.3$ & $54.2$ & $63.8$ & $62.8$ & $61.9$ & $50.6$ & \best{65.8} \\
\midrule
\multirow{5}{*}[-2pt]{\textbf{W-SM}}
 & Nominal & $55.4$\,\std{6.2} & $68.7$\,\std{9.2} & $61.6$\,\std{13.6} & $56.0$\,\std{1.4} & $71.8$\,\std{2.9} & $57.8$\,\std{5.5} & $60.6$\,\std{9.7} & $39.6$\,\std{26.2} & \best{75.4}\,\std{5.2} \\
 & \oodscenario{Morphology} & $55.7$\,\std{5.1} & $58.5$\,\std{6.6} & $56.8$\,\std{1.2} & $51.6$\,\std{0.4} & $56.6$\,\std{2.6} & $59.1$\,\std{4.8} & $55.5$\,\std{7.6} & $32.4$\,\std{22.2} & \best{61.4}\,\std{9.5} \\
 & \oodscenario{Friction} & $57.5$\,\std{5.7} & $64.0$\,\std{6.6} & $61.6$\,\std{9.8} & $56.8$\,\std{0.9} & \best{67.0}\,\std{4.6} & $60.9$\,\std{5.7} & $60.9$\,\std{9.5} & $37.5$\,\std{25.3} & $65.0$\,\std{8.9} \\
 & \oodscenario{Gravity} & $45.0$\,\std{1.2} & $45.5$\,\std{3.9} & $44.4$\,\std{0.8} & \best{53.1}\,\std{0.8} & $45.3$\,\std{2.1} & $44.7$\,\std{2.3} & $43.6$\,\std{1.8} & $35.8$\,\std{24.3} & $50.1$\,\std{1.8} \\
\cmidrule(lr){2-11}
 & \textbf{Average} & $53.4$ & $59.2$ & $56.1$ & $54.4$ & $60.2$ & $55.6$ & $55.1$ & $36.3$ & \best{63.0} \\
\midrule
\multirow{5}{*}[-2pt]{\textbf{HC-SM}}
 & Nominal & $62.7$\,\std{4.2} & $61.8$\,\std{0.7} & $64.9$\,\std{1.6} & $47.6$\,\std{3.4} & $65.3$\,\std{6.0} & $65.0$\,\std{1.3} & $64.3$\,\std{2.6} & \best{92.4}\,\std{0.4} & $74.4$\,\std{3.8} \\
 & \oodscenario{Morphology} & $54.5$\,\std{1.0} & $54.8$\,\std{1.9} & $53.8$\,\std{2.6} & $44.4$\,\std{1.4} & $55.0$\,\std{3.5} & $54.3$\,\std{1.3} & $55.8$\,\std{2.8} & \best{75.1}\,\std{1.0} & $54.2$\,\std{0.3} \\
 & \oodscenario{Friction} & $63.7$\,\std{2.4} & $65.1$\,\std{2.4} & $61.0$\,\std{0.3} & $46.0$\,\std{2.1} & $64.0$\,\std{4.1} & $64.3$\,\std{2.4} & $63.7$\,\std{5.3} & \best{92.3}\,\std{0.3} & $70.2$\,\std{4.3} \\
 & \oodscenario{Gravity} & $43.9$\,\std{2.6} & $44.6$\,\std{2.8} & $43.4$\,\std{2.0} & $43.0$\,\std{0.7} & $46.7$\,\std{3.4} & $44.8$\,\std{3.6} & $45.7$\,\std{1.7} & \best{79.4}\,\std{1.2} & $47.7$\,\std{1.3} \\
\cmidrule(lr){2-11}
 & \textbf{Average} & $56.2$ & $56.6$ & $55.8$ & $45.2$ & $57.8$ & $57.1$ & $57.4$ & \best{84.8} & $61.6$ \\
\midrule[\heavyrulewidth]
\multirow{2}{*}{\textbf{Average}} & \oodscenario{OOD} & $52.5$ & $54.4$ & $54.6$ & $47.6$ & $55.6$ & $54.6$ & $54.0$ & $53.2$ & \best{58.0} \\
 & ALL & $56.2$ & $59.0$ & $58.4$ & $51.3$ & $60.6$ & $58.5$ & $58.1$ & $57.2$ & \best{63.5} \\
\bottomrule
\end{tabular}}
\caption{\rev{Partial MuJoCo performance comparison. Black shades denote OOD scenarios and blue shades denote the best performance. ALL denotes the average score of all scenarios. }}
\label{tab:main_results}
\end{table*}

\rev{In Table~\ref{tab:main_results}, \ouralg leads on task-level average performance in H-SM and W-SM, and \rambo leads in HC-SM ($84.8$ vs.\ $61.6$). Across the three SM settings, \ouralg scores $63.5$ on All and $58.0$ on OOD, compared with $57.2$ and $53.2$ for \rambo.}
\iql is the offline RL backbone in Line~\ref{line:policy} of \ouralg. The improvement of \ouralg relative to its \iql backbone demonstrates the effectiveness of generative trajectory augmentation and robust training.

Compared with \fwm, offline RL with a flow-based world model, \ouralg increases the mean OOD score from $54.4$ to $58.0$, with a particularly large gain under \textbf{H-SM} gravity shifts ($72.0$ versus $64.7$).
Since both methods use conditional flow models for multi-step generation, this comparison suggests the benefit from robust training with generative uncertainty set: \ouralg actively iteratively seeks adverse trajectory kernels to learn worst-case critic for robustness, while the flow-matching constraint limits discrepancy of the kernels from the training distribution for nominal performance.

\ouralg demonstrates superiority compared to robust RL baselines without using generative models.
Relative to \rsc and \atla, \ouralg improves the scores in both OOD and nominal scenarios.
These demonstrate the effectiveness of the generative uncertainty set in \eqref{eqn:uncertainty_set_flow}  for capturing diverse yet plausible distribution shifts by implicit generative  model, improving robustness without inducing overly pessimistic policies.
The advantage over \rfqi is larger ($12.2$ in all average). This may come from non-rectangularity of the generative uncertainty set~\eqref{eqn:uncertainty_set_flow} which restricts arbitrary combinations of local perturbations for plausible environment shift, while the independent local worst-case value evaluation in \rfqi may be overly pessimistic when physical changes couple transitions. \rev{Furthermore, \ouralg outperforms \rambo~\citep{rigter2022rambo} in both OOD and average performance, highlighting the advantages of the flow-model-based uncertainty set in capturing diverse, plausible high-dimensional distributions while anchoring adversarial adaptation to nominal data. In contrast, the TV-based uncertainty set employed by \rambo does not explicitly account for the geometry of the underlying support space and may therefore admit implausible distribution shifts. }

The complete main results and analysis are provided in Appendix~\ref{sec:supp_main}.

\section{Conclusion}
\label{sec:conclusion}
\ouralg anchors a non-rectangular uncertainty set over joint state--reward trajectories to offline data with a flow-matching budget. Its offline value objective guides adversarial generator fine-tuning and conservative policy learning. MuJoCo and EPANET experiments show improved robustness under nominal and OOD dynamics. \rev{\textit{\textbf{Future work:}} For future work, the uncertainty set can be extended to capture more physically plausible scenarios by conditioning the generator on structural knowledge such as evaluation range of friction, gravity, or morphology. }
\textit{\textbf{Broader impact:}} Generative uncertainty modeling could improve robustness in robotics, industrial control, and infrastructure systems.

\section*{Acknowledgement}
Jiaqi Wen and Jianyi Yang are supported in part by the University of Houston Energy Transition Institute Seed Grant Program and the University of Houston Presidential Frontier Faculty Program. Xi Chen and Laixi Shi are supported by NSF Grant No. 2552612.

\clearpage
\endgroup
\section*{AI Use Statement}

In this work, we used generative AI tools to assist with manuscript drafting and revision, including improving language, clarity, organization, and presentation. In addition, we use AI tools to check the correctness of proofs in Appendix~\ref{app:fm-consistency-proof}. We also used generative AI tools to generate synthetic water-demand datasets for the water-distribution-network case study. These synthetic datasets were used exclusively to construct demand-shift out-of-distribution (OOD) evaluation scenarios.

All AI-assisted manuscript content was reviewed and revised by the authors for technical accuracy, consistency, and appropriate attribution. The AI-generated synthetic data were also reviewed to ensure consistency with the intended experimental settings and were used only within the evaluation protocol described in the paper.
We take responsibility for the final content of this paper, including all text, claims, and experimental results.

\section*{Ethics statement}
This work focuses on algorithmic development and evaluation in simulated environments and does not involve human subjects, personally identifiable information, or sensitive real-world data. The proposed methods are intended for methodological research in robust offline reinforcement learning, and we are not aware of specific ethical concerns arising from the contents presented in this paper.

\section*{Reproducibility Statement}

We have made every effort to ensure reproducibility.
The complete procedure of \ouralg is provided in Algorithm~\ref{alg:meta} with concrete instantiations in Algorithms~\ref{alg:pubg-iql}, ~\ref{alg:pubg-cql}, ~\ref{alg:pubg-bcq} in Appendix~\ref{app:additional_backbones}. The assumptions and complete proof of the Wasserstein consistency bound of Proposition~\ref{lem:fm-wasserstein-consistency} are provided in Appendix~\ref{app:fm-consistency-proof}. Appendix~\ref{app:mujoco_details} reports the MuJoCo experimental setup, including dataset construction, environment-shift settings, model architectures, hyperparameters, baseline configurations, and evaluation protocols. Appendix~\ref{app:water_case_study} provides the corresponding formulation, dataset, environment configuration, training setup, and evaluation procedure for the water-system case study.

\appendix

\clearpage
\section{Proof of Proposition~\ref{lem:fm-wasserstein-consistency}}
\label{app:fm-consistency-proof}

\paragraph{Assumptions.}
\begin{enumerate}[label=\textup{(A\arabic*)},ref=A\arabic*,leftmargin=*,nosep]
    \item \(\E[\|\Xzero\|_2^2+\|\Xone\|_2^2]<\infty\).
    \item There is a measurable \(\mathsf Y_0\subseteq\mathsf Y\), with
    \(\nu(\mathsf Y_0)=1\), on which the ODEs
    \(\dot z_{\kflow}=u^\star(z_{\kflow},\kflow,y)\) and
    \(\dot z_{\kflow}=u_\theta^{\mathrm{gfm}}(z_{\kflow},\kflow,y)\) admit jointly Borel flow maps
    \(\Phi_{\kflow,y}^\star\) and \(\Phi_{\kflow,y}^{\theta,\mathrm{gfm}}\). For every
    \((y,x)\in\mathsf Y_0\times\mathsf X\), both trajectories are absolutely continuous, start at
    \(\Phi_{0,y}^\star(x)=\Phi_{0,y}^{\theta,\mathrm{gfm}}(x)=x\), satisfy their ODEs almost
    everywhere in \(\kflow\), and the ideal flow obeys
    \((\Phi_{\kflow,y}^\star)_{\#}\Pzero=P_{\kflow}(\cdot\mid y)\) for all
    \((\kflow,y)\in[0,1]\times\mathsf Y_0\).
    \item For some finite \(L_{\mathrm{gfm}}\geq0\), uniformly over
    \((\kflow,y)\in[0,1]\times\mathsf Y_0\),
    \(\|u_\theta^{\mathrm{gfm}}(x,\kflow,y)-u_\theta^{\mathrm{gfm}}(x',\kflow,y)\|_2
    \leq L_{\mathrm{gfm}}\|x-x'\|_2\) for all \(x,x'\in\mathsf X\).
    \item \(J_{\mathrm{GFM}}(\theta)<\infty\).
\end{enumerate}

\begingroup
\setlength{\abovedisplayskip}{4pt plus 1pt minus 1pt}
\setlength{\belowdisplayskip}{4pt plus 1pt minus 1pt}
\setlength{\abovedisplayshortskip}{2pt plus 1pt}
\setlength{\belowdisplayshortskip}{3pt plus 1pt minus 1pt}
\begin{proof}
Let $U=X_1-X_0$ be the difference between the source and target random variables $X_0$ and $X_1$. Since the condition $\widetilde Y$ is drawn from $\{\varnothing, Y\}$ with a Bernoulli probability of $p_{\mathrm{drop}}$, the training loss of guided flow matching can be expressed as
\begin{equation}
\begin{split}
J_{\mathrm{GFM}}(\theta)
=&
\mathbb E\!\left[
\left\|
u_\theta(X_k,k,\widetilde Y)-(X_1-X_0)
\right\|_2^2
\right]\\
=& (1-p_{\mathrm{drop}})\E\|u_\theta(X_k,k,Y)-U\|_2^2
    +p_{\mathrm{drop}}\E\|\utheta(X_{\Kflow},\Kflow,\varnothing)-U\|_2^2.
\end{split}
\end{equation}
Since the sampling guided vector field is expressed as $   u_\theta^{\mathrm{gfm}}(x,k,y)
=
\lambda_{\mathrm{gfm}}u_\theta(x,k,y)
+
(1-\lambda_{\mathrm{gfm}})
u_\theta(x,k,\varnothing),
\lambda_{\mathrm{gfm}}\in\mathbb (0,1),$ the sampling guided flow matching loss is bounded by weighted Cauchy--Schwarz as
\begin{equation}
    \E\!\left[
        \left\|u_\theta^{\mathrm{gfm}}(X_k,k,Y)-U\right\|_2^2
    \right]
    \leq C_{\mathrm{gfm}}J_{\mathrm{GFM}}(\theta),
\label{eq:app-guided-residual-bound}
\end{equation}
where $C_{\mathrm{gfm}}=\lambda_{\mathrm{gfm}}^2/(1-p_{\mathrm{drop}})
+(1-\lambda_{\mathrm{gfm}})^2/p_{\mathrm{drop}}$.

Denote \(u^*(x,k,y)=
\mathbb E[U\mid X_{\kflow}=x,\;Y=y]\) as the population-optimal vector field.
Let \(\mathcal G=\sigma(X_k,k,Y)\) be the sigma-algebra generated by the random variables \((X_k,k,Y)\). We have \(u^*(X_k,k,Y)=\mathbb E[U\mid \mathcal G]\).
Assumption~\textup{(A1)} gives \(U\in L^2\); together with
Eq.~(\plaineqref{eq:app-guided-residual-bound}), this also gives
\(u_\theta^{\mathrm{gfm}}(X_{k},k,Y)\in L^2\).
Thus, we have
\[\mathbb E\|U-u_\theta^{\mathrm{gfm}}(X_{k},k,Y)\|_2^2
=
\mathbb E\|U-u^*(X_k,k,Y)\|_2^2
+
\mathbb E\|u^*(X_k,k,Y)-u_\theta^{\mathrm{gfm}}(X_{k},k,Y)\|_2^2,
\]
which holds because $\mathbb E\left[
\langle U-u^*(X_k,k,Y),u^*(X_k,k,Y)-u_\theta^{\mathrm{gfm}}(X_{k},k,Y)\rangle
\right]
=
\mathbb E\left[
\left\langle
\mathbb E[U-u^*(X_k,k,Y)\mid \mathcal G],
u^*(X_k,k,Y)-u_\theta^{\mathrm{gfm}}(X_{k},k,Y)
\right\rangle
\right]
=0.$
Thus, it holds that
\begin{equation}
    \E[\|u^*(X_k,k,Y)-u_{\theta}^{\mathrm{gfm}}(X_k,k,Y)\|_2^2]
    \leq   \E[\|u_{\theta}^{\mathrm{gfm}}(X_k,k,Y)-U\|_2^2]\leq C_{\mathrm{gfm}}J_{\mathrm{GFM}}(\theta).
    \label{eq:app-marginal-velocity-bound}
\end{equation}

Let \(X_k^*=\Phi_{k,y}^\star(X_0)\) be the point reached at flow time $k$ following the optimal vector field $u^*$ and \(X_{\kflow}^\theta=\Phi_{\kflow,y}^{\theta,\mathrm{gfm}}(\Xzero)\) be the point reached at flow time $k$ following $u_{\theta}^\mathrm{gfm}$. Their difference is
\(e_{\kflow}=X_{\kflow}^*-X_{\kflow}^\theta\). Denote \(\delta_k=u^*(X_k^*,k,y)-u_\theta^{\mathrm{gfm}}(X_k^*,k,y).\) The derivative of $e_k$ with respect to $k$ is expressed as
\begin{equation}
\dot e_k =\dot X_k^\star-\dot X_k^\theta =
u^\star(X_k^\star,k,y) - u_\theta^{\mathrm{gfm}}(X_k^\theta,k,y)=\delta_k+u_\theta^{\mathrm{gfm}}(X_k^*,k,y)-u_\theta^{\mathrm{gfm}}(X_k^*,k,y).
\label{eq:app-error-dynamics}
\end{equation}
Since $e_0=0$, integrating  Eqn.~\eqref{eq:app-error-dynamics} from 0 to $k$, we have
\[
e_k =
\int_0^k \delta_{k'}\,dk' +
\int_0^k \left[ u_\theta^{\mathrm{gfm}}(X_{k'}^*,k',y) - u_\theta^{\mathrm{gfm}}(X_{k'}^\theta,k',y)
\right]dk'.\]
By triangle inequality, it holds that
\[
\begin{split}
\|e_k\|_2 &\le \int_0^k\|\delta_{k'}\|_2\,dk'+
\int_0^k \left\| u_\theta^{\mathrm{gfm}}(X_{k'}^*,k',y)
- u_\theta^{\mathrm{gfm}}(X_{k'}^\theta,k',y)\right\|_2dk'\\
&\le \int_0^k\|\delta_{k'}\|_2\,dk'+L_{\mathrm{gfm}}\int_0^k\|e_{k'}\|_2dk',
\end{split}
\]
where the last inequality holds by $L_{\mathrm{gfm}}-$Lipschitz of $u_\theta^{\mathrm{gfm}}$ in Assumption (A3). By the integral Gronwall inequality, we have
\[\|e_k\|_2\le
\int_0^ke^{L_{\mathrm{gfm}}(k-k')}\|\delta_{k'}\|_2dk'.\]
At the end point of the ODE, it holds that
\begin{equation}
\begin{split}
\|e_1\|_2^2 &\le \left(\int_0^1
e^{L_{\mathrm{gfm}}(1-k')}
\|\delta_{k'}\|_2 \,dk'\right)^2\\
&\leq
\left(\int_0^1
e^{2L_{\mathrm{gfm}}(1-k')}\,dk'\right)\left(\int_0^1\|\delta_{k'}\|_2^2\,dk'\right)\\
&\leq e^{2L_{\mathrm{gfm}}}\left(\int_0^1\|u^*(X_k^*,k,y)-u_\theta^{\mathrm{gfm}}(X_k^*,k,y)\|_2^2\,dk'\right),
\end{split}\label{eqn:bound_of_e_1_norm}
\end{equation}
where the second inequality holds by Cauchy-Schwarz inequality.

It holds that \(\mathbb E_{X_0\sim P_0}\|e_1\|_2^2 \le e^{2L_{\mathrm{cfg}}} \int_0^1 \mathbb E_{X_0\sim P_0}\|\delta_k\|_2^2\,dk<\infty,\) and \(\mathbb E_{X_0\sim P_0}\|X_1^\theta\|_2^2\le
2\mathbb E_{X_0\sim P_0}\|X_1^*\|_2^2+2\mathbb E_{X_0\sim P_0}\|e_1\|_2^2
<\infty.\) Thus, we can bound the squared Wasserstein distance between $P_{\theta}(\cdot\mid y)$ and $P_{1}(\cdot\mid y)$ for any condition $y$ as
\[W_2^2(P_1(\cdot\mid y),P_\theta(\cdot\mid y))
\le \mathbb E_{X_0\sim P_0}[\|X_1^*-X_1^\theta\|_2^2]=E_{X_0\sim P_0}[\|e_1\|_2^2].
\]
Taking expectation over condition $Y$, we have
\[
\begin{split}
\mathbb E_Y&[W_2^2(P_1(\cdot\mid Y),P_\theta(\cdot\mid Y))]
\le \mathbb E_Y[\mathbb E_{X_0\sim P_0}[\|e_1\|_2^2]]\\
&\le e^{2L_{\mathrm{gfm}}} E_Y[\int_0^1
\mathbb E_{X_0\sim P_0} \left[
\|u^*(X_k^*,k,y)-u_\theta^{\mathrm{gfm}}(X_k^*,k,y)\|_2^2 \right]dk]\\
&\le e^{2L_{\mathrm{gfm}}}C_{\mathrm{gfm}}J_{\mathrm{GFM}}(\theta),
\end{split}
\]
where the first inequality holds by the definition of Wasserstein distance, the second inequality holds by \eqref{eqn:bound_of_e_1_norm}, and the last inequality holds by \eqref{eq:app-marginal-velocity-bound}.
\end{proof}
\endgroup

\clearpage
\section{Policy Update Methods in \ouralg}
\label{app:additional_backbones}

We follow the main-text notation: \(\theta\) parameterizes the flow model,
\(\Qf^\pi\) and \(\Vf^\pi\) are the learned value functions, and
\(\Qt^\pi\) is the target critic. For IQL and CQL, \(\pi\) denotes
\(\pi_{\vartheta_\pi}\), with actor parameters \(\vartheta_\pi\).
We retain \(E(\tau)\) for the bootstrapped trajectory return, with each
backbone's terminal bootstrap written explicitly below.
In all three instantiations, \(\mathcal B\)
denotes the adversarial batch from
Line~\ref{line:sample} of Algorithm~\ref{alg:meta}.

\subsection{\iql Instantiations of \ouralg }

Algorithm~\ref{alg:pubg-iql} instantiates Line~\ref{line:policy} of
Algorithm~\ref{alg:meta} with the IQL update of
\citet{kostrikov2021offline}.  Lines 1--4 of Algorithm~\ref{alg:meta}
are unchanged.  In particular, Line~\ref{line:sample} produces the
adversarial batch \(\mathcal B\) from the fine-tuned flow model.
Because each generated trajectory is conditioned on a state--action pair
from the offline dataset, we write this batch as
\[
\mathcal B
=\left\{\bigl(\cond_{\D,i},\traj_{\theta,i}^{\mathrm{adv}}\bigr)
\right\}_{i=1}^{B},
\qquad
\cond_{\D,i}=(s_{0,i},a_{0,i}).
\]
Thus, the only backbone-specific operation in Line~\ref{line:policy} is
to apply IQL to this batch: the real initial context
\(\cond_{\D,i}\) is used by IQL's value and policy updates, while the
generated continuation \(\traj_{\theta,i}^{\mathrm{adv}}\) replaces the
standard one-step critic target by an adversarial \(H\)-step target.

For IQL, the terminal bootstrap is given directly by its value network
\(\Vf^\pi\).  For
\(\traj_{\theta}^{\mathrm{adv}}
=(r_0^{\mathrm{adv}},s_1^{\mathrm{adv}},\ldots,
  r_{H-1}^{\mathrm{adv}},s_H^{\mathrm{adv}})\), define the adversarial
\(H\)-step target as
\begin{equation}
E(\traj_{\theta}^{\mathrm{adv}})
=\sum_{h=0}^{H-1}\gamma^h r_h^{\mathrm{adv}}
+\gamma^H\Vf^\pi(s_H^{\mathrm{adv}}).
\label{eq:iql-robust-hstep-target}
\end{equation}
For trajectories that terminate before \(H\), rewards after termination
and the terminal bootstrap are zero.  With expectile level
\(\alpha_{\mathrm{IQL}}\in(0,1)\), define
\(\ell_{\alpha_{\mathrm{IQL}}}(u)=|\alpha_{\mathrm{IQL}}-\Ind\{u<0\}|u^2\).
Let \(\beta_{\mathrm{IQL}}>0\) be the advantage-weight inverse temperature,
distinct from the IPW inverse temperature \(\beta\) in the main text.
The IQL losses used in Line~\ref{line:policy} are
\begin{align}
\mathcal L_V(\psi;\mathcal B)
&=\mathbb E_{\mathcal B}\!\left[
\ell_{\alpha_{\mathrm{IQL}}}\!\left(\Qt^\pi(\cond_{\D})-\Vf^\pi(s_0)\right)\right],
\label{eq:iql-native-value}\\
\mathcal L_Q^{\mathrm{rob}}(\phi;\mathcal B)
&=\mathbb E_{\mathcal B}\!\left[
\left(\Qf^\pi(\cond_{\D})
-E(\traj_{\theta}^{\mathrm{adv}})\right)^2\right],
\label{eq:iql-robust-critic}\\
\mathcal L_\pi(\vartheta_\pi;\mathcal B)
&=-\mathbb E_{\mathcal B}\!\left[
e^{\beta_{\mathrm{IQL}}[\Qt^\pi(\cond_{\D})-\Vf^\pi(s_0)]}
\log\pi(a_0\mid s_0)\right].
\label{eq:iql-native-policy}
\end{align}
Here \(\mathbb E_{\mathcal B}\) denotes the empirical average over the
batch produced in Line~\ref{line:sample}.  The value loss retains IQL's
expectile regression, and the policy loss retains its advantage-weighted
behavior cloning on the real initial state--action pairs contained in
\(\mathcal B\).  \ouralg{} changes only the critic regression target:
instead of IQL's standard one-step data target, the critic is regressed
toward the adversarial \(H\)-step target in
Eq.~\eqref{eq:iql-robust-hstep-target}.  During the Line~\ref{line:policy}
update, the generated trajectories in \(\mathcal B\) and their
\(H\)-step targets are treated as fixed samples; each loss differentiates
only through its corresponding IQL network.

\begin{algorithm}[H]
\caption{\iql based \ouralg{}:Line~\ref{line:policy} Update}
\label{alg:pubg-iql}
\footnotesize
\begin{algorithmic}[1]
\raggedright
\Require Adversarial batch
\(\mathcal B=\{(\cond_{\D,i},\traj_{\theta,i}^{\mathrm{adv}})\}_{i=1}^{B}\)
from Line~\ref{line:sample} of Algorithm~\ref{alg:meta}; current IQL
parameters \(\psi,\phi,\bar\phi,\vartheta_\pi\); learning rates
\(\eta_V,\eta_Q,\eta_\pi\); target-update rate \(\rho\)
\State Form the fixed robust target
\(Q_H(\traj_{\theta,i}^{\mathrm{adv}};\Vf)\) for each sample using
Eq.~\eqref{eq:iql-robust-hstep-target}
\State \(\phi\gets\phi-\eta_Q\nabla_\phi
\mathcal L_Q^{\mathrm{rob}}(\phi;\mathcal B)\)
\State \(\psi\gets\psi-\eta_V\nabla_\psi
\mathcal L_V(\psi;\mathcal B)\)
\State \(\vartheta_\pi\gets\vartheta_\pi-\eta_\pi\nabla_{\vartheta_\pi}
\mathcal L_\pi(\vartheta_\pi;\mathcal B)\)
\State \(\bar\phi\gets(1-\rho)\bar\phi+\rho\phi\)
\State \Return updated \(\psi,\phi,\bar\phi,\vartheta_\pi\)
\end{algorithmic}
\end{algorithm}

\clearpage
\subsection{\cql Instantiations of \ouralg}
\label{app:backbone-cql}

Algorithm~\ref{alg:pubg-cql} instantiates Line~\ref{line:policy} of
Algorithm~\ref{alg:meta} with the actor--critic version of
CQL~\citep{kumar2020conservative}.
Lines 1--4 are unchanged and supply the same adversarial batch
\(\mathcal B=\{(\cond_{\D,i},\traj_{\theta,i}^{\mathrm{adv}})\}_{i=1}^{B}\),
where \(\cond_{\D,i}=(s_{0,i},a_{0,i})\).
The real initial contexts support CQL's conservative regularizer and
policy update; the generated continuations supply the critic targets.

CQL retains policy \(\pi=\pi_{\vartheta_\pi}\), critic \(\Qf^\pi\),
and target critic \(\Qt^\pi\). Its terminal bootstrap uses the
entropy-adjusted target critic under \(\pi\), without a separate value
network. For each supplied trajectory, the adversarial \(H\)-step target is
\begin{equation}
\begin{aligned}
E(\traj_\theta^{\mathrm{adv}})
&=\sum_{h=0}^{H-1}\gamma^h r_h^{\mathrm{adv}}\\
&\quad+\gamma^H\mathbb E_{a\sim\pi(\cdot\mid s_H^{\mathrm{adv}})}\!\left[
\Qt^\pi(s_H^{\mathrm{adv}},a)
-\alpha_{\mathrm{ent}}\log\pi(a\mid s_H^{\mathrm{adv}})\right].
\end{aligned}
\label{eq:cql-robust-hstep-target}
\end{equation}
Rewards after true termination and the terminal bootstrap are zero.
The losses used in Line~\ref{line:policy} are
\begin{align}
\mathcal L_Q^{\mathrm{rob}}(\phi;\mathcal B)
&=\alpha_{\mathrm{CQL}}\,
\mathbb E_{\mathcal B}\!\left[
\log\int_{\Aset}\exp\!\left(\Qf^\pi(s_0,a)\right)\,\mathrm da
-\Qf^\pi(\cond_{\D})\right]\nonumber\\
&\quad+\frac12\mathbb E_{\mathcal B}\!\left[
\left(\Qf^\pi(\cond_{\D})-
E(\traj_\theta^{\mathrm{adv}})\right)^2
\right],
\label{eq:cql-robust-critic}\\
\mathcal L_\pi(\vartheta_\pi;\mathcal B)
&=\mathbb E_{s_0\sim\mathcal B,\,a\sim\pi(\cdot\mid s_0)}
\left[\alpha_{\mathrm{ent}}\log\pi(a\mid s_0)-\Qf^\pi(s_0,a)\right].
\label{eq:cql-native-policy}
\end{align}
Here \(\mathbb E_{\mathcal B}\) is the empirical average over the supplied
batch, and \(s_0\sim\mathcal B\) uses its real initial states.
The first term retains CQL's conservative regularizer: its action
integral becomes a sum for discrete actions and is estimated by
importance sampling for continuous actions.
The positive coefficients \(\alpha_{\mathrm{CQL}}\) and
\(\alpha_{\mathrm{ent}}\) control conservatism and entropy, respectively;
they are held fixed in this presentation.

\ouralg{} replaces only the critic's one-step regression target by
Eq.~\eqref{eq:cql-robust-hstep-target}.
The policy and target critic at the start of the update form the
\(H\)-step targets. These targets, including any sampled terminal actions,
are held fixed during critic regression.
The subsequent SAC-style policy update fixes the updated critic's
parameters and differentiates through policy-sampled actions at real
initial states. Finally, the target critic is softly updated.

\begin{algorithm}[H]
\caption{\cql based \ouralg{}: Line~\ref{line:policy} update}
\label{alg:pubg-cql}
\footnotesize
\begin{algorithmic}[1]
\raggedright
\Require Adversarial batch
\(\mathcal B=\{(\cond_{\D,i},\traj_{\theta,i}^{\mathrm{adv}})\}_{i=1}^{B}\)
from Line~\ref{line:sample} of Algorithm~\ref{alg:meta}; current CQL
parameters \(\phi,\bar\phi,\vartheta_\pi\); coefficients
\(\alpha_{\mathrm{CQL}},\alpha_{\mathrm{ent}}>0\);
learning rates \(\eta_Q,\eta_\pi\); target-update rate \(\rho\)
\State Form and fix each target
\(E(\traj_{\theta,i}^{\mathrm{adv}})\)
using Eq.~\eqref{eq:cql-robust-hstep-target}
\State \(\phi\gets\phi-\eta_Q\nabla_\phi
\mathcal L_Q^{\mathrm{rob}}(\phi;\mathcal B)\)
\State \(\vartheta_\pi\gets\vartheta_\pi-\eta_\pi\nabla_{\vartheta_\pi}
\mathcal L_\pi(\vartheta_\pi;\mathcal B)\), with critic parameters fixed
\State \(\bar\phi\gets(1-\rho)\bar\phi+\rho\phi\)
\State \Return updated \(\phi,\bar\phi,\vartheta_\pi\)
\end{algorithmic}
\end{algorithm}

\subsection{\bcq Instantiations of \ouralg}
\label{app:backbone-bcq}

Algorithm~\ref{alg:pubg-bcq} instantiates Line~\ref{line:policy} of
Algorithm~\ref{alg:meta} with BCQ~\citep{fujimoto2019off}.
Lines 1--4 are unchanged and supply
\(\mathcal B=\{(\cond_{\D,i},\traj_{\theta,i}^{\mathrm{adv}})\}_{i=1}^{B}\),
with \(\cond_{\D,i}=(s_{0,i},a_{0,i})\).
BCQ trains its behavior model and perturbation policy using the real
initial contexts in this batch, while its critics use the generated
continuations to construct adversarial \(H\)-step targets.

The conditional VAE \(G_{\mathrm{VAE}}(\cdot\mid s)\) models dataset
actions given \(s\). Let \(\omega=(\omega_1,\omega_2)\) parameterize its
encoder \(\operatorname{Enc}_{\omega_1}(s,a)\) and decoder
\(\operatorname{Dec}_{\omega_2}(s,z)\).
For each real pair, the encoder outputs
\((\mu_z,\sigma_z)=\operatorname{Enc}_{\omega_1}(s_0,a_0)\).
Following BCQ's notation, \(\mathcal N(\mu_z,\sigma_z)\) denotes a
diagonal Gaussian with mean \(\mu_z\) and elementwise standard deviation
\(\sigma_z\); \(\mathcal N(0,I)\) is the latent prior.
The VAE loss is
\begin{equation}
\begin{aligned}
\mathcal L_{\mathrm{VAE}}(\omega;\mathcal B)
=\mathbb E_{\mathcal B}\!\Bigl[
&\mathbb E_{z^{\mathrm{rec}}\sim\mathcal N(\mu_z,\sigma_z)}
\|a_0-\operatorname{Dec}_{\omega_2}(s_0,z^{\mathrm{rec}})\|_2^2\\
&+\frac{1}{2d_z}D_{\mathrm{KL}}\!\left(
\mathcal N(\mu_z,\sigma_z)\|\mathcal N(0,I)\right)
\Bigr],
\end{aligned}
\label{eq:bcq-native-vae}
\end{equation}
where \(d_z=\dim(z)=2\dim(\Aset)\) is the latent dimension.
The decoder samples \(a=\operatorname{Dec}_{\omega_2}(s,z)\) for
\(z\sim\mathcal N(0,I)\).

BCQ adjusts each decoded action with a bounded residual:
\(g_{\mathrm{pert}}(s,a)
=a+\Delta_{\vartheta_{\mathrm{pert}}}(s,a,\Phi_{\mathrm{BCQ}})\),
whose residual components lie in
\([-\Phi_{\mathrm{BCQ}},\Phi_{\mathrm{BCQ}}]\).
The perturbation bound \(\Phi_{\mathrm{BCQ}}\) is distinct from the
flow map \(\Phi_k\) in the main text.
The perturbation parameters and their target copy are
\(\vartheta_{\mathrm{pert}}\) and \(\bar\vartheta_{\mathrm{pert}}\).
The two critics \(Q_{\phi_j}^\pi\), \(j=1,2\), have target copies
\(Q_{\bar\phi_j}^\pi\), with
\(\phi=(\phi_1,\phi_2)\) and \(\bar\phi=(\bar\phi_1,\bar\phi_2)\).

After the VAE update, sample and cache
\(\mathcal Z=\{z^{(m)}\sim\mathcal N(0,I)\}_{m=1}^{N_{\mathrm{cand}}}\)
for each supplied trajectory, suppressing its sample index.
The target perturbation model \(\bar g_{\mathrm{pert}}\) defines
the candidate set
\begin{equation}
\mathcal C_{\mathrm{BCQ}}(s)
=\left\{\bar g_{\mathrm{pert}}\!\left(
s,\operatorname{Dec}_{\omega_2}(s,z^{(m)})\right)
\right\}_{m=1}^{N_{\mathrm{cand}}}.
\label{eq:bcq-native-candidates}
\end{equation}
Using the two target critics, each generated continuation in
\(\mathcal B\) has the adversarial \(H\)-step target
\begin{equation}
\begin{aligned}
E(\traj_\theta^{\mathrm{adv}})
&=\sum_{h=0}^{H-1}\gamma^h r_h^{\mathrm{adv}}
+\gamma^H\max_{a\in\mathcal C_{\mathrm{BCQ}}(s_H^{\mathrm{adv}})}
\Bigl[\lambda_{\mathrm{BCQ}}\min_{j=1,2}Q_{\bar\phi_j}^\pi(s_H^{\mathrm{adv}},a)\\
&\hspace{10em}+(1-\lambda_{\mathrm{BCQ}})
\max_{j=1,2}Q_{\bar\phi_j}^\pi(s_H^{\mathrm{adv}},a)\Bigr].
\end{aligned}
\label{eq:bcq-robust-hstep-target}
\end{equation}
The terminal bootstrap retains BCQ's candidate-action selection and
weighted clipped-double-Q backup from its Eq.~(13) (Eq.~(27) in the
supplementary material), with mixture coefficient
\(\lambda_{\mathrm{BCQ}}\in[0,1]\).
Rewards after true termination and the terminal bootstrap are zero.
The critic and perturbation losses used in Line~\ref{line:policy} are
\begin{align}
\mathcal L_Q^{\mathrm{rob}}(\phi;\mathcal B)
&=\mathbb E_{\mathcal B,\mathcal Z}\!\left[\sum_{j=1}^{2}
\left(E(\traj_\theta^{\mathrm{adv}})
-Q_{\phi_j}^\pi(\cond_{\D})\right)^2\right],
\label{eq:bcq-robust-critic}\\
\mathcal L_{\mathrm{pert}}(\vartheta_{\mathrm{pert}};\mathcal B)
&=-\mathbb E_{s_0\sim\mathcal B,\,a\sim G_{\mathrm{VAE}}(\cdot\mid s_0)}
\left[Q_{\phi_1}^\pi(s_0,g_{\mathrm{pert}}(s_0,a))\right].
\label{eq:bcq-native-perturbation}
\end{align}
Here \(\mathbb E_{\mathcal B,\mathcal Z}\) averages over the supplied
batch and candidate latent draws, using one cached set per sample.
The VAE and perturbation losses use only the real initial contexts
in \(\mathcal B\). Generated continuations, cached candidates, and their
\(H\)-step targets are fixed during critic regression.
The perturbation update fixes the VAE and updated critic parameters,
while differentiating through the adjusted action.
The target critic and target perturbation parameters are then softly updated.

Policy extraction retains BCQ's candidate-based rule: sample
\(a^{(m)}\sim G_{\mathrm{VAE}}(\cdot\mid s)\) and select
\begin{equation}
\pi(s)=\underset{a\in\{g_{\mathrm{pert}}(s,a^{(m)})\}_{m=1}^{N_{\mathrm{cand}}}}
{\arg\max}\;Q_{\phi_1}^\pi(s,a).
\label{eq:bcq-native-policy}
\end{equation}
Thus, \ouralg{} changes the critic regression target while preserving
the VAE objective, bounded action perturbation, and policy-extraction rule.

\begin{algorithm}[H]
\caption{\bcq based \ouralg{}: Line~\ref{line:policy} update}
\label{alg:pubg-bcq}
\footnotesize
\begin{algorithmic}[1]
\raggedright
\Require Adversarial batch
\(\mathcal B=\{(\cond_{\D,i},\traj_{\theta,i}^{\mathrm{adv}})\}_{i=1}^{B}\)
from Line~\ref{line:sample} of Algorithm~\ref{alg:meta}; current BCQ parameters
\(\omega,\vartheta_{\mathrm{pert}},\bar\vartheta_{\mathrm{pert}},\phi,\bar\phi\);
bound \(\Phi_{\mathrm{BCQ}}\); candidate count \(N_{\mathrm{cand}}\);
mixture \(\lambda_{\mathrm{BCQ}}\); target-update rate \(\rho\);
learning rates \(\eta_{\mathrm{VAE}},\eta_Q,\eta_{\mathrm{pert}}\)
\State \(\omega\gets\omega-\eta_{\mathrm{VAE}}\nabla_\omega
\mathcal L_{\mathrm{VAE}}(\omega;\mathcal B)\), using real pairs \((s_{0,i},a_{0,i})\)
\State For each \(i\), sample and cache
\(\mathcal Z_i=\{z_i^{(m)}\sim\mathcal N(0,I)\}_{m=1}^{N_{\mathrm{cand}}}\)
\State Form candidate sets \(\mathcal C_{\mathrm{BCQ}}(s_{H,i}^{\mathrm{adv}})\)
using Eq.~\eqref{eq:bcq-native-candidates}
\State Form and fix each target
\(E(\traj_{\theta,i}^{\mathrm{adv}})\)
using Eq.~\eqref{eq:bcq-robust-hstep-target}
\State \(\phi\gets\phi-\eta_Q\nabla_\phi
\mathcal L_Q^{\mathrm{rob}}(\phi;\mathcal B)\)
\State \(\vartheta_{\mathrm{pert}}\gets\vartheta_{\mathrm{pert}}
-\eta_{\mathrm{pert}}\nabla_{\vartheta_{\mathrm{pert}}}
\mathcal L_{\mathrm{pert}}(\vartheta_{\mathrm{pert}};\mathcal B)\),
with VAE and critic parameters fixed
\State \(\bar\phi\gets(1-\rho)\bar\phi+\rho\phi\)
\State \(\bar\vartheta_{\mathrm{pert}}\gets
(1-\rho)\bar\vartheta_{\mathrm{pert}}+\rho\vartheta_{\mathrm{pert}}\)
\State \Return updated
\(\omega,\vartheta_{\mathrm{pert}},\bar\vartheta_{\mathrm{pert}},\phi,\bar\phi\);
policy \(\pi\) is defined by Eq.~\eqref{eq:bcq-native-policy}
\end{algorithmic}
\end{algorithm}

\clearpage
\section{Details of MuJoCo Experiment}
\label{app:mujoco_details}

\subsection{Datasets}
\label{app:mujoco_dataset}

\begin{wraptable}{r}{0.36\textwidth}
  \vspace{-10pt}
  \centering
  \footnotesize
  \setlength{\abovecaptionskip}{4pt}
  \setlength{\belowcaptionskip}{0pt}
  \setlength{\tabcolsep}{4pt}
  \renewcommand{\arraystretch}{1.08}
  \begin{tabular}{@{}lrr@{}}
    \toprule
    \textbf{Task} & \textbf{Episodes} & \textbf{Transitions} \\
    \midrule
    \textbf{H-SM}  & $1{,}639$ & $992{,}464$ \\
    \textbf{H-ME}  & $1{,}206$ & $1{,}002{,}056$ \\
    \textbf{W-SM}  & $1{,}030$ & $1{,}002{,}965$ \\
    \textbf{W-ME}  & $1{,}022$ & $1{,}003{,}137$ \\
    \textbf{HC-SM} & $1{,}000$ & $1{,}000{,}000$ \\
    \textbf{HC-ME} & $1{,}000$ & $1{,}000{,}000$ \\
    \bottomrule
  \end{tabular}
  \caption{Sizes of the offline mixing datasets.}
  \label{tab:mujoco_dataset_size}
  \vspace{-6pt}
\end{wraptable}

We employ offline \textbf{MuJoCo-V5} datasets from \textbf{Minari} for\textit{ Hopper} (\textbf{H}), \textit{HalfCheetah} (\textbf{HC}), and \textit{Walker2d} (\textbf{W})~\citep{minari}. For each task, we construct \textit{Simple-Medium} (\textbf{SM}) and \textit{Medium-Expert} (\textbf{ME}) mixtures by combining equal fractions of the simple and medium datasets, and of the medium and expert datasets,
respectively. Mixing is performed at the trajectory level, preserving temporal consistency for multi-step targets. Task--dataset settings are abbreviated as, e.g., \textbf{H-SM}. Table~\ref{tab:mujoco_dataset_size} summarizes the sizes of all offline
dataset mixtures used in our experiments.

\subsection{OOD Settings and Shift Measurement}
\label{app:mujoco_tasks}

\paragraph{\textbf{OOD Setting.}}
 We adopt \textbf{Robust Gymnasium}~\citep{gu2025robust} to construct environments with OOD dynamics for the three continuous-control locomotion \textbf{MuJoCo-V5} tasks and evaluate the robustness of each baseline. Specifically, we consider three types of dynamics shifts: \textbf{Morphology}, \textbf{Friction}, and \textbf{Gravity}. As shown in Table~\ref{tab:mujoco_ood_suite}, we modify one parameter family at a time by multiplying its nominal values by a scaling factor, while keeping all other settings fixed. Each shift family uses four scaling factors, $(0.8,0.9,1.1,1.2)$, with a factor of $1$ corresponding to the nominal environment.

\begin{table}[H]
  \centering
  \setlength{\abovecaptionskip}{2pt}
  \setlength{\belowcaptionskip}{4pt}
  \caption{Nominal and OOD settings for the MuJoCo experiments.}
  \label{tab:mujoco_ood_suite}
  \footnotesize
  \setlength{\tabcolsep}{4pt}
  \renewcommand{\arraystretch}{1.06}
  \begin{tabularx}{\linewidth}{@{}lllX@{}}
    \toprule
    \textbf{Scenario} & \textbf{Task} & \textbf{Type} & \textbf{Assigned Values} \\
    \midrule
    Nominal & All tasks & All dynamic parameters & Default \\
    \midrule
    \multirow{3}{*}{Morphology}
    & Hopper & Torso/foot lengths ($\mathbf m_{\mathrm{TF}}$\textsuperscript{*}) & $\mathbf m_{\mathrm{TF}}\times(0.8,0.9,1.1,1.2)$ \\
    & Walker2d & Torso/foot lengths ($\mathbf m_{\mathrm{TF}}$\textsuperscript{*}) & $\mathbf m_{\mathrm{TF}}\times(0.8,0.9,1.1,1.2)$ \\
    & HalfCheetah & Back/front foot lengths ($\mathbf m_{\mathrm{BF}}$\textsuperscript{*}) & $\mathbf m_{\mathrm{BF}}\times(0.8,0.9,1.1,1.2)$ \\
    \midrule
    Friction & All tasks & Contact-friction coefficients ($\mathbf f$\textsuperscript{*}) & $\mathbf f\times(0.8,0.9,1.1,1.2)$ \\
    \midrule
    Gravity & All tasks & Gravity vector ($\mathbf g$\textsuperscript{*}) & $\mathbf g\times(0.8,0.9,1.1,1.2)$ \\
    \bottomrule
  \end{tabularx}
  \par\vspace{3pt}
  \begin{minipage}{\linewidth}
    \footnotesize
    \textsuperscript{*}\,$\mathbf m_{\mathrm{TF}}$, $\mathbf m_{\mathrm{BF}}$, $\mathbf f$, and
    $\mathbf g$ denote task-specific default parameter values.
  \end{minipage}
\end{table}

\paragraph{\textbf{OOD Shift Measurement.}}

\begin{wraptable}{r}{0.43\textwidth}
\vspace{-10pt}
\centering
\footnotesize
\setlength{\abovecaptionskip}{4pt}
\setlength{\belowcaptionskip}{0pt}
\setlength{\tabcolsep}{4pt}
\renewcommand{\arraystretch}{1.08}
\begin{tabular}{@{}l c c c@{}}
\toprule
\textbf{Task} & $\bar{\boldsymbol{D}}$
  & $\bar{\boldsymbol{D}}_{\mathrm{ME}}/\bar{\boldsymbol{D}}_{\mathrm{SM}}$ & \rev{\textbf{Selected} $\boldsymbol{\epsilon}$} \\
\midrule
\textbf{H-SM} & $0.057$ & \multirow{2}{*}{$2.0\times$} & \rev{\(0.35\)} \\
\textbf{H-ME} & $0.115$ & & \rev{\(1.0\)} \\
\cmidrule(lr){1-4}
\textbf{W-SM} & $0.107$ & \multirow{2}{*}{$1.7\times$} & \rev{\(0.05\)} \\
\textbf{W-ME} & $0.178$ & & \rev{\(0.50\)} \\
\cmidrule(lr){1-4}
\textbf{HC-SM} & $1.578$ & \multirow{2}{*}{$1.3\times$} & \rev{\(0.10\)} \\
\textbf{HC-ME} & $2.029$ & & \rev{\(0.50\)} \\
\bottomrule
\end{tabular}
\caption{Average $W_2$ distances between nominal and OOD dynamics \rev{and selected ambiguity budgets}.}
\label{tab:wdist}
\vspace{-6pt}
\end{wraptable}

The OOD settings involve different types of dynamics parameter changes, making it difficult to quantify the resulting shifts directly.
\rev{We compare nominal and OOD state distributions to quantify these shifts and use the measurements to interpret the ambiguity budgets after selection.}

Specifically, for each task and offline dataset mixture (\textbf{SM} or \textbf{ME}), we trained all the baselines on that mixture with different random seeds and recorded their nominal trajectories. We then replay the recorded actions in each OOD environment from the same initial states, ensuring $s_0^{\mathrm{OOD}} = s_0^{\mathrm{nom}}$
and $a_t^{\mathrm{OOD}} = a_t^{\mathrm{nom}}$, while subsequent states may diverge. We collect $20{,}000$ state observations per environment and compare the empirical state distributions using the $W_2$ distance, with squared Euclidean transport cost in the original state space.

Let $\mathcal I$ index all combinations of evaluated methods, training seeds, and OOD settings. For $\iota \in \mathcal I$, let $P_{\iota}^{\mathrm{OOD}}$ and $P_{\iota}^{\mathrm{nom}}$ denote the paired empirical state distributions. The mean shift is defined as
\begin{equation}
    \bar D
    =
    \frac{1}{|\mathcal I|}
    \sum_{\iota \in \mathcal I}
    W_2\!\left(P_{\iota}^{\mathrm{OOD}}, P_{\iota}^{\mathrm{nom}}\right).
    \label{eq:wdist}
\end{equation}

Table~\ref{tab:wdist} reports $\bar D$. \rev{It also lists the selected budgets. Within each robot, the larger measured shift coincides with a larger selected budget. This association provides a post-hoc interpretation of the budget choices.} For a given task, \textbf{SM} and \textbf{ME} share the same OOD perturbations, but their learned policies may generate different action sequences and therefore yield different measured state-distribution shifts. Within every robot the \textbf{ME} regime experiences a larger shift than \textbf{SM}---$2.0\times$ on Hopper, $1.7\times$ on Walker2d, and $1.3\times$ on HalfCheetah. The reason is that a stronger policy operates in a narrower, faster region of transition space, where the same simulator perturbation displaces the visited transitions further.

\subsection{Baselines}
\label{app:baseline_detail}

We compare \ouralg with the following baselines. For a controlled and fair comparison, we adapt the core mechanisms of compatible baselines to a shared backbone.

\textbf{\iql:} \iql~\citep{kostrikov2021offline} learns offline policies through expectile value regression and advantage-weighted behavior cloning. It serves as the model-free reference and provides the shared backbone for \atla, \rsc, \romb, \fwm and \plrpvl.

\textbf{\fwm:} \fwm is our flow-matching adaptation of \dwm~\cite{ding2024diffusion}, replacing its diffusion model with the same pretrained conditional flow model used by \ouralg to generate non-adversarial multi-step rollouts for value learning.

\textbf{\atla:}
\atla~\cite{zhang2021robust} alternates policy and observation-adversary training. Our offline \iql adaptation trains the adversary on offline states with a regularized critic-based objective. With adversarial loss weight $\lambda_{\mathrm{adv}}\in[0,1]$ and $\ell_\infty$ perturbation budget $\varepsilon_{\mathrm{ATLA}}>0$, ATLA actor updates minimize
\begin{equation}
\mathcal L_\pi^{\mathrm{ATLA}}(\pi)
= -\mathbb E_{(s,a)\sim\D}\!\left[
w_{\mathrm{IQL}}(s,a)\left(
(1-\lambda_{\mathrm{adv}})\log\pi(a\mid s)
+\lambda_{\mathrm{adv}}\log\pi(a\mid s+\delta(s))
\right)\right].
\label{eq:atla-policy}
\end{equation}
Here, $w_{\mathrm{IQL}}$ is the clipped clean-sample advantage weight, and $\delta(s)$ is the adversary's deterministically squashed and scaled Gaussian mean, satisfying $\|\delta(s)\|_\infty\leq\varepsilon_{\mathrm{ATLA}}$. Value and critic updates use clean offline data.

\textbf{\rfqi:} \rfqi~\citep{panaganti2022robust} combines behavior-constrained action selection with a total-variation-robust Bellman backup. We train it from scratch on the same offline dataset, independently of \iql.

\textbf{\rsc:} \rsc~\citep{ding2023seeing} is an online, off-policy method that learns a sparse causal dynamics mask from replay data, rewrites low-importance state coordinates, and regenerates next states and rewards with a learned causal transition model. The synthetic transitions are mixed into the buffer for SAC updates. With a fixed offline dataset and no new interactions to refit the mask, we estimate it only once and thus \rsc retains causal identification of spurious coordinates as input augmentation while preserving \iql losses.

\textbf{\romb:} \romb~\cite{chen2025policy} jointly learns a robust policy and an adversarial ensemble of Gaussian one-step dynamics models through KL-constrained Stackelberg optimization. In our \iql adaptation, we pretrain the ensemble on the fixed offline dataset, augment critic regression with model-generated transitions, and add the rollout policy gradient with a Stackelberg correction to the actor update, leaving the value update unchanged.

\textbf{\plrpvl:} \plrpvl~\cite{berdica2024robust} uses positive value loss (PVL) as a regret proxy to prioritize replay across pretrained world models. Our adaptation uses three frozen MLPs pretrained on the same offline dataset with different random initializations and data shuffling orders. At each update, we sample a model from a PVL-based distribution, use its generated trajectory to form the \iql critic's $H$-step target, and update the distribution with the trajectory's PVL score. The \iql value and actor losses remain unchanged.

\rev{\textbf{\rambo:} \rambo~\citep{rigter2022rambo} formulates offline RL as a two-player zero-sum game between the policy and an adversarial dynamics model. The adversary selects a one-step transition kernel within a dataset-averaged squared total variation (TV) budget around a maximum-likelihood model. The TV budget measures how much probability mass is redistributed, regardless of how far it moves. In practice, \rambo{} trains an ensemble of Gaussian one-step dynamics models with a fixed-weight objective that balances fitting the logged transitions and lowering the current policy's value. It trains the policy with SAC on a mixture of logged transitions and synthetic rollouts.}

\subsection{Experimental Setup}
\label{app:train_detail}

\subsubsection{Training Setup}
\label{app:mujoco-training-setup}

\textbf{Flow Model Setup.}
Our flow model uses a conditional 2D U-Net with encoder widths of $128$ and $256$ and skip connections. Its main convolutional blocks use $3\times3$ kernels, batch normalization, and GELU activations. Separate two-layer MLPs encode the initial state--action pair and flow time. Let $\Twin$ denote the trajectory window length. \rev{The flow generators in \fwm{}, \ouralg{} and its sequential variants condition on the logged initial state--action pair and the return-to-go (RTG) label $g_t=\sum_{h=0}^{\Twin-1}\gamma^h r_{t+h}$ computed from the same logged episode.}

During pretraining, we extract complete within-episode windows for each task and offline dataset mixture (\textbf{SM}/\textbf{ME}),
using $\Twin=12$ for Hopper and $\Twin=18$ for Walker2d and HalfCheetah. We normalize states using empirical marginal CDFs and min--max scale rewards and \rev{the shared RTG labels} to $[-1,1]$. We pretrain the model for $5{,}000$ training epochs using Adam
with a learning rate of $10^{-4}$ and a batch size of $256$. Conditioning inputs are dropped with probability $0.2$. Generation uses $5$ midpoint ODE steps with a classifier-free guidance weight of $2$.

\textbf{Baselines Setup.} Backbone symbols follow Appendix~\ref{app:additional_backbones}; the settings below use the same learning-rate and coefficient notation.

\textbf{\iql:} For \iql and the baselines using it as a backbone, we use a Gaussian actor, two independent Q-networks, and a state-value network, each implemented as an MLP with two hidden layers of $256$ units and ReLU activations. For \iql, we use a discount factor $\gamma=0.99$, batch size $B=256$, and Adam learning rates $\eta_\pi=\eta_Q=\eta_V=3\times10^{-4}$. The target-network update rate is $\rho=0.005$, the expectile parameter is $\alpha_{\mathrm{IQL}}=0.7$, and the advantage-weight inverse temperature is $\beta_{\mathrm{IQL}}=3$.

\textbf{\ouralg{}:}
\begin{itemize}
    \item \textbf{\iql based \ouralg.}
    As our default setting, we use an \iql backbone in \ouralg and fine-tune the pretrained flow model. For \textbf{H-SM}, \textbf{H-ME}, \textbf{W-SM}, \textbf{W-ME}, \textbf{HC-SM}, and \textbf{HC-ME}, respectively, the DRO budgets $\epsilon$ are \rev{$(0.35,1.0,0.05,0.50,0.10,0.50)$}, the Lagrange multipliers $\mu$ are $(0.5,0.1,0.7,0.03,0.3,0.05)$, and the PPO clipping parameters $\epsilon_{\mathrm{ppo}}$ are $(0.2,0.4,0.2,0.4,0.4,0.8)$. The flow fine-tuning learning rate and decay factor are $(10^{-5},0.99)$ for \textbf{H-SM}, $(5\times10^{-5},0.995)$ for \textbf{H-ME}, \textbf{W-SM}, and \textbf{W-ME}, and $(10^{-4},0.999)$ for \textbf{HC-SM} and \textbf{HC-ME}. Each inner optimization runs for $2$ rounds, except for \textbf{HC-ME}, which uses $4$. All settings use a dual step size of $\eta_\mu=5\times10^{-3}$, a rollout horizon of $H=5$, and $\beta_Q=0.1$.

    \rev{\textbf{Ambiguity budget selection.}
    We tuned each algorithm separately for each task using the same validation sets and settings. For \ouralg{}, we swept \(\epsilon\in\{0.05, 0.1, 0.2, 0.35, 0.5, 0.7, 1.0\}\) for each of the six MuJoCo task--dataset settings and selected the budget that achieved the highest validation Avg for that setting. Avg assigns equal weight to the nominal score and to each of the OOD family means. After selecting the budgets, we used the Wasserstein distance measurements in Table~\ref{tab:wdist} to interpret the selected values. When only nominal offline data are available, selecting a deployment-relevant budget requires an additional uncertainty-quantification procedure and assumptions about potential shifts. }

    \item \textbf{\cql based \ouralg.}
    In the backbone ablation, we instantiate \ouralg with a \cql backbone. For \textbf{H-SM}, \textbf{W-SM}, and \textbf{HC-SM}, respectively, batch sizes $B$ are $(256,256,1024)$ and conservative weights $\alpha_{\mathrm{CQL}}$ are $(1,1,5)$. All settings use a conservative-regularizer temperature of $1$, Adam learning rates $\eta_Q=\eta_\pi=3\times10^{-4}$, and a learning rate of $3\times10^{-4}$ for the entropy coefficient $\alpha_{\mathrm{ent}}$; \textbf{HC-SM} also uses a max-Q backup over $10$ actions. In the same order, we set DRO budgets $\epsilon$ to $(0.35,0.05,0.01)$, initialize multipliers $\mu$ to $(0.5,0.7,0.3)$, and use PPO clipping parameters $\epsilon_{\mathrm{ppo}}$ of $(0.2,0.2,0.4)$, flow fine-tuning learning rates of $(10^{-5},5\times10^{-5},10^{-4})$, and decay factors of $(0.99,0.995,0.999)$. The dual step size is $\eta_\mu=5\times10^{-3}$ throughout.

    \item \textbf{\bcq based \ouralg} In the backbone ablation, we also instantiate \ouralg with a \bcq backbone. All settings use normalized states, batch size $B=256$, and Adam learning rates $\eta_{\mathrm{VAE}}=\eta_Q=\eta_{\mathrm{pert}}=3\times10^{-4}$. The behavior VAE $G_{\mathrm{VAE}}$ has a hidden width of $750$ and latent dimension $d_z=2\dim(\Aset)$. We set the action perturbation limit $\Phi_{\mathrm{BCQ}}=0.05$ and clipped-double-Q mixture weight $\lambda_{\mathrm{BCQ}}=0.75$, using $N_{\mathrm{cand}}=10$ during training and $N_{\mathrm{cand}}=100$ during evaluation. For \textbf{H-SM}, \textbf{W-SM}, and \textbf{HC-SM}, respectively, DRO budgets $\epsilon$ are $(0.35,0.05,1.0)$, multipliers $\mu$ are $(0.5,0.7,0.3)$, and dual step sizes $\eta_\mu$ are $(5\times10^{-3},5\times10^{-3},5\times10^{-2})$. Flow fine-tuning uses learning rates of $(10^{-5},5\times10^{-5},10^{-3})$, decay factors of $(0.99,0.995,0.999)$, and PPO clipping parameters $\epsilon_{\mathrm{ppo}}$ of $(0.2,0.2,0.4)$.
\end{itemize}

\textbf{\fwm:} For \fwm, we use \iql as the backbone with hyperparameter
settings, while keeping the pretrained flow model frozen. We set the rollout horizon to $H=5$ and compute
$g_t$ from each real $\Twin$-step trajectory in the minibatch. Together with the state-action pair, $g_t$ conditions the generation of state-reward trajectories used to construct $H$-step targets for the \iql critic.

\textbf{\atla:} For \atla, we use \iql as the backbone with its hyperparameter settings. We set $\varepsilon_{\mathrm{ATLA}}=0.025$ and $\lambda_{\mathrm{adv}}=0.1$, and train the adversary that generates $\delta(s)$ with a learning rate of $3\times10^{-4}$.

\textbf{\rfqi:}  We train \rfqi from scratch using its native procedure, without an \iql backbone or initialization. The ambiguity radius, actor and critic learning rates are $0.5$, $3\times10^{-4}$, and $6\times10^{-4}$, respectively ($0.6$, $10^{-4}$, and $8\times10^{-4}$ for W-ME). All settings use a batch size of $1{,}000$, with dual-network and behavior-VAE learning rates of $3\times10^{-4}$ and $10^{-3}$. The action perturbation limit is $0.05$, and the clipped-double-Q mixture weight is $0.75$. Per state, the VAE generates $10$ candidate actions during training and $30$ during evaluation.

\textbf{\rsc:}  For \rsc, we use an \iql backbone with hyperparameter
settings and pretrain a causal model (four $256$-unit hidden layers, Gumbel--Bernoulli coordinate mask) on each offline mixture for $50$ epochs at a learning rate of $10^{-4}$, then freeze it. The model predicts next states and rewards and learns a sparse mask to select low-importance state coordinates. Training applies causal permutation within minibatches with a rewrite ratio of $0.75$ and importance threshold of $0.50$, followed by unchanged \iql updates on the rewritten batch.

\textbf{\romb:} For \romb, we use an \iql backbone with its hyperparameter
settings and generate rollouts with $5$ Gaussian dynamics models, each with four hidden layers of $200$ units, pretrained on the offline datasets for $30$ epochs at a learning rate of $10^{-3}$. We set the rollout horizon to $H=5$, the rollout batch size to $256$, the Generalized Advantage Estimation (GAE) coefficient to $0.95$, the PPO clip range to $0.2$ and the Stackelberg correction coefficient to $10^{-8}$. The second-order horizon cap and model constraint threshold are both $10$.

\textbf{\plrpvl:} For \plrpvl, we use an \iql backbone with its hyperparameter settings and an ensemble of $3$ pretrained, frozen MLPs. We score their generated trajectories over $H=5$ steps using GAE-based positive value loss with a GAE coefficient of $0.95$.

\rev{\textbf{\rambo:} We train \rambo from scratch using its native procedure, without an \iql backbone or initialization. It uses an ensemble of $7$ Gaussian dynamics models ($5$ elites), each with four hidden layers of $200$ units, and a SAC policy with two hidden layers of $256$ units. The model and adversary learning rates are $3\times10^{-4}$, the actor and critic learning rates are $10^{-4}$ and $3\times10^{-4}$, and each batch of $256$ mixes real and model-generated transitions equally. The rollout length and adversarial weight $(k,\lambda)$ are $(5,\,3\times10^{-4})$ for H-SM, HC-SM and HC-ME, $(2,\,3\times10^{-4})$ for H-ME and W-ME, and $(5,\,0)$ for W-SM. Training runs for $2\times10^{6}$ updates.

}

\paragraph{Training Protocol.}
\begin{wraptable}{r}{0.48\textwidth}
  \centering
  \footnotesize
  \setlength{\tabcolsep}{4pt}
  \renewcommand{\arraystretch}{1.08}
  \begin{tabular}{@{}lrr@{}}
    \toprule
    \textbf{Task} & \textbf{Stage-1 Epochs} & \textbf{Stage-2 Epochs} \\
    \midrule
    \textbf{H-SM}  & $200$      & $50$      \\
    \textbf{H-ME}  & $1{,}500$  & $375$     \\
    \textbf{W-SM}  & $200$      & $50$      \\
    \textbf{W-ME}  & $400$      & $100$     \\
    \textbf{HC-SM} & $3{,}000$  & $750$     \\
    \textbf{HC-ME} & $10{,}000$ & $2{,}500$ \\
    \bottomrule
  \end{tabular}
  \caption{Training epochs for each task.}
  \label{tab:training_epochs}
\end{wraptable}

We first pretrain the flow models on each fixed offline dataset as described above. For each task and training seed (0,42,3047), Stage-1 pretrains the offline RL backbone, providing a shared initialization for compatible methods. To improve training efficiency, Stage-2 continues training on the same dataset with one method-specific update every $10$ training iterations and standard backbone updates otherwise. Early stopping is applied during Stage~2\rev{, in which we evaluate each epoch's checkpoint over three episodes in the nominal environment and
stop training when the epoch cap is reached or when the best mean nominal return has not improved for five consecutive epochs}. Table~\ref{tab:training_epochs} lists the training epochs for both stages. \rev{ For each task, we construct \(12\) OOD validation environments by scaling morphology, friction, or gravity one family at a time by \(0.1\), \(0.7\), \(1.3\), or \(1.9\), with all other simulator settings fixed. All methods use the same validation suite for hyperparameter selection, including the choice of uncertainty budget \(\epsilon\) for each task  of \ouralg{}.}

\paragraph{Evaluation Protocol.}
\begin{wraptable}{r}{0.46\textwidth}
  \centering
  \small
  \setlength{\tabcolsep}{4pt}
  \renewcommand{\arraystretch}{1.08}
  \begin{tabular}{@{}lrr@{}}
    \toprule
    \textbf{Task} & $\boldsymbol{R_{\min}}$ & $\boldsymbol{R_{\max}}$ \\
    \midrule
    \textbf{Hopper}      & $-20.272$  & $3{,}857.80$  \\
   \textbf{ Walker2d }   & $1.629$    & $6{,}847.79$  \\
   \textbf{ HalfCheetah} & $-280.179$ & $16{,}242.92$ \\
    \bottomrule
  \end{tabular}
  \caption{Reference returns for score normalization.}
  \label{tab:normalization_anchors}
\end{wraptable}

We measure performance using the normalized score defined as
$\mathrm{Score}(\bar R)=100\,(\bar R-R_{\min})/(R_{\max}-R_{\min})$.
Here, $\bar R$ is the mean episodic return,
$R_{\min}$ is the D4RL random-policy reference return~\citep{fu2020d4rl},
and $R_{\max}$ is the mean undiscounted episodic return in the
corresponding Minari \texttt{expert-v0} dataset~\citep{minari}.
Table~\ref{tab:normalization_anchors} lists the reference values.

For each of three independent training seeds, we evaluate the
final five checkpoints for $10$ episodes per environment,
each capped at $1{,}000$ steps. Within each seed, we average
normalized scores over checkpoints and episodes for each
environment, then across environments within each OOD family.
We report the mean and sample standard deviation of these
seed-level scores across the three seeds.

\section{Additional results}
\label{sec:supp_res}

\subsection{Main results}
\label{sec:supp_main}
\definecolor{bestcell}{RGB}{214,234,248}
\definecolor{ourred}{RGB}{192,0,0}
\definecolor{stdgray}{gray}{0.45}
\providecommand{\best}[1]{{\setlength{\fboxsep}{1.6pt}\colorbox{bestcell}{$#1$}}}
\providecommand{\std}[1]{{\color{stdgray}\scriptsize$\pm#1$}}
\providecommand{\iql}{IQL}\providecommand{\atla}{ATLA}\providecommand{\rfqi}{RFQI}\providecommand{\rsc}{RSC}\providecommand{\romb}{ROMB}\providecommand{\fwm}{FWM}\providecommand{\plrpvl}{PLR-PVL}

\begin{table*}[h]
\centering
\setlength{\tabcolsep}{4pt}
\renewcommand{\arraystretch}{1.06}
\newcommand{\oodscenario}[1]{\cellcolor{black!6}#1}
\resizebox{\textwidth}{!}{
\begin{tabular}{@{}c@{\hspace{6pt}}l@{\hspace{6pt}}c c ccc ccc c@{}}
\toprule
\multirow{2}{*}[-2.5pt]{\textbf{Task}} & \multirow{2}{*}[-2.5pt]{\textbf{Scenario}} & \multicolumn{1}{c}{\textbf{Offline RL}} & \multicolumn{1}{c}{\textbf{World Model}} & \multicolumn{3}{c}{\textbf{Robust RL}} & \multicolumn{4}{c}{\textbf{Robust RL with Generative Model}} \\
\cmidrule(lr){3-3}\cmidrule(lr){4-4}\cmidrule(lr){5-7}\cmidrule(lr){8-11}
 & & \textbf{\iql{}} & \textbf{\fwm{}} & \textbf{\atla{}} & \textbf{\rfqi{}} & \textbf{\rsc{}} & \textbf{\romb{}} & \textbf{\plrpvl{}} & \textbf{\rambo} & \textcolor{ourred}{\textbf{GURO-RL}} \\
\midrule
\multirow{5}{*}[-2pt]{\textbf{H-SM}}
 & Nominal & $84.3$\,\std{4.8} & $87.7$\,\std{5.0} & $82.2$\,\std{7.7} & $83.6$\,\std{3.4} & $89.1$\,\std{2.4} & $87.6$\,\std{5.8} & $87.2$\,\std{4.4} & $76.0$\,\std{3.4} & \best{89.9}\,\std{2.4} \\
 & \oodscenario{Morphology} & $49.2$\,\std{0.8} & $48.4$\,\std{4.6} & $49.8$\,\std{4.5} & \best{52.5}\,\std{1.0} & $49.8$\,\std{2.7} & $51.6$\,\std{2.2} & $48.3$\,\std{8.3} & $26.6$\,\std{3.1} & $48.1$\,\std{7.9} \\
 & \oodscenario{Friction} & $42.7$\,\std{11.3} & $43.8$\,\std{5.3} & $52.8$\,\std{4.9} & $35.0$\,\std{3.7} & $49.2$\,\std{13.0} & $47.8$\,\std{7.0} & $46.3$\,\std{6.6} & $45.9$\,\std{2.9} & \best{53.1}\,\std{8.5} \\
 & \oodscenario{Gravity} & $60.0$\,\std{17.5} & $64.7$\,\std{7.7} & $68.2$\,\std{11.2} & $45.7$\,\std{3.2} & $67.2$\,\std{13.4} & $64.2$\,\std{14.4} & $65.9$\,\std{13.5} & $53.7$\,\std{1.5} & \best{72.0}\,\std{13.0} \\
\cmidrule(lr){2-11}
 & \textbf{Average} & $59.1$ & $61.2$ & $63.3$ & $54.2$ & $63.8$ & $62.8$ & $61.9$ & $50.6$ & \best{65.8} \\
\midrule
\multirow{5}{*}[-2pt]{\textbf{H-ME}}
 & Nominal & $92.9$\,\std{9.5} & $95.9$\,\std{2.4} & $92.5$\,\std{11.3} & $63.3$\,\std{23.9} & $94.1$\,\std{11.2} & $92.1$\,\std{4.3} & $93.8$\,\std{6.0} & \best{96.5}\,\std{0.6} & $93.3$\,\std{8.5} \\
 & \oodscenario{Morphology} & $38.8$\,\std{3.4} & $37.6$\,\std{5.7} & $41.0$\,\std{1.6} & \best{55.2}\,\std{1.2} & $41.2$\,\std{1.7} & $39.2$\,\std{2.4} & $43.1$\,\std{2.3} & $35.8$\,\std{3.1} & $46.7$\,\std{5.0} \\
 & \oodscenario{Friction} & $22.8$\,\std{2.8} & $22.9$\,\std{2.9} & $26.9$\,\std{1.4} & $33.8$\,\std{3.3} & $24.6$\,\std{3.3} & $26.2$\,\std{2.2} & $25.6$\,\std{2.6} & $25.0$\,\std{4.1} & \best{37.8}\,\std{14.3} \\
 & \oodscenario{Gravity} & $35.7$\,\std{6.2} & $38.7$\,\std{3.2} & $35.9$\,\std{5.7} & \best{47.8}\,\std{7.4} & $37.5$\,\std{5.0} & $37.6$\,\std{3.3} & $39.0$\,\std{5.0} & $40.0$\,\std{5.9} & $45.0$\,\std{8.6} \\
\cmidrule(lr){2-11}
 & \textbf{Average} & $47.5$ & $48.8$ & $49.1$ & $50.0$ & $49.3$ & $48.8$ & $50.4$ & $49.4$ & \best{55.7} \\
\midrule
\multirow{5}{*}[-2pt]{\textbf{W-SM}}
 & Nominal & $55.4$\,\std{6.2} & $68.7$\,\std{9.2} & $61.6$\,\std{13.6} & $56.0$\,\std{1.4} & $71.8$\,\std{2.9} & $57.8$\,\std{5.5} & $60.6$\,\std{9.7} & $39.6$\,\std{26.2} & \best{75.4}\,\std{5.2} \\
 & \oodscenario{Morphology} & $55.7$\,\std{5.1} & $58.5$\,\std{6.6} & $56.8$\,\std{1.2} & $51.6$\,\std{0.4} & $56.6$\,\std{2.6} & $59.1$\,\std{4.8} & $55.5$\,\std{7.6} & $32.4$\,\std{22.2} & \best{61.4}\,\std{9.5} \\
 & \oodscenario{Friction} & $57.5$\,\std{5.7} & $64.0$\,\std{6.6} & $61.6$\,\std{9.8} & $56.8$\,\std{0.9} & \best{67.0}\,\std{4.6} & $60.9$\,\std{5.7} & $60.9$\,\std{9.5} & $37.5$\,\std{25.3} & $65.0$\,\std{8.9} \\
 & \oodscenario{Gravity} & $45.0$\,\std{1.2} & $45.5$\,\std{3.9} & $44.4$\,\std{0.8} & \best{53.1}\,\std{0.8} & $45.3$\,\std{2.1} & $44.7$\,\std{2.3} & $43.6$\,\std{1.8} & $35.8$\,\std{24.3} & $50.1$\,\std{1.8} \\
\cmidrule(lr){2-11}
 & \textbf{Average} & $53.4$ & $59.2$ & $56.1$ & $54.4$ & $60.2$ & $55.6$ & $55.1$ & $36.3$ & \best{63.0} \\
\midrule
\multirow{5}{*}[-2pt]{\textbf{W-ME}}
 & Nominal & $87.4$\,\std{7.6} & $89.6$\,\std{3.5} & $85.4$\,\std{9.8} & $79.7$\,\std{3.5} & $89.2$\,\std{4.1} & \best{95.1}\,\std{4.6} & $87.2$\,\std{8.3} & $72.1$\,\std{21.9} & $92.3$\,\std{3.1} \\
 & \oodscenario{Morphology} & $54.4$\,\std{5.4} & $53.7$\,\std{4.9} & $56.6$\,\std{4.5} & $51.9$\,\std{2.4} & $53.7$\,\std{0.9} & $54.4$\,\std{4.1} & $55.3$\,\std{8.5} & $59.3$\,\std{16.0} & \best{67.3}\,\std{1.8} \\
 & \oodscenario{Friction} & $68.4$\,\std{4.2} & $69.1$\,\std{3.3} & $69.6$\,\std{6.3} & $76.3$\,\std{1.3} & $68.4$\,\std{3.7} & $72.9$\,\std{3.5} & $71.3$\,\std{4.1} & $63.5$\,\std{19.2} & \best{77.7}\,\std{4.0} \\
 & \oodscenario{Gravity} & $27.7$\,\std{3.2} & $27.4$\,\std{3.9} & $31.9$\,\std{4.8} & \best{52.4}\,\std{2.5} & $29.7$\,\std{2.0} & $29.6$\,\std{2.2} & $27.3$\,\std{1.9} & $49.4$\,\std{12.9} & $38.0$\,\std{4.8} \\
\cmidrule(lr){2-11}
 & \textbf{Average} & $59.5$ & $59.9$ & $60.9$ & $65.1$ & $60.3$ & $63.0$ & $60.3$ & $61.1$ & \best{68.8} \\
\midrule
\multirow{5}{*}[-2pt]{\textbf{HC-SM}}
 & Nominal & $62.7$\,\std{4.2} & $61.8$\,\std{0.7} & $64.9$\,\std{1.6} & $47.6$\,\std{3.4} & $65.3$\,\std{6.0} & $65.0$\,\std{1.3} & $64.3$\,\std{2.6} & \best{92.4}\,\std{0.4} & $74.4$\,\std{3.8} \\
 & \oodscenario{Morphology} & $54.5$\,\std{1.0} & $54.8$\,\std{1.9} & $53.8$\,\std{2.6} & $44.4$\,\std{1.4} & $55.0$\,\std{3.5} & $54.3$\,\std{1.3} & $55.8$\,\std{2.8} & \best{75.1}\,\std{1.0} & $54.2$\,\std{0.3} \\
 & \oodscenario{Friction} & $63.7$\,\std{2.4} & $65.1$\,\std{2.4} & $61.0$\,\std{0.3} & $46.0$\,\std{2.1} & $64.0$\,\std{4.1} & $64.3$\,\std{2.4} & $63.7$\,\std{5.3} & \best{92.3}\,\std{0.3} & $70.2$\,\std{4.3} \\
 & \oodscenario{Gravity} & $43.9$\,\std{2.6} & $44.6$\,\std{2.8} & $43.4$\,\std{2.0} & $43.0$\,\std{0.7} & $46.7$\,\std{3.4} & $44.8$\,\std{3.6} & $45.7$\,\std{1.7} & \best{79.4}\,\std{1.2} & $47.7$\,\std{1.3} \\
\cmidrule(lr){2-11}
 & \textbf{Average} & $56.2$ & $56.6$ & $55.8$ & $45.2$ & $57.8$ & $57.1$ & $57.4$ & \best{84.8} & $61.6$ \\
\midrule
\multirow{5}{*}[-2pt]{\textbf{HC-ME}}
 & Nominal & $72.6$\,\std{5.0} & $71.0$\,\std{10.7} & $79.2$\,\std{7.3} & $74.3$\,\std{3.0} & $67.7$\,\std{5.7} & $77.6$\,\std{5.3} & $85.0$\,\std{6.9} & $87.9$\,\std{2.2} & \best{95.6}\,\std{0.7} \\
 & \oodscenario{Morphology} & $37.6$\,\std{5.1} & $38.1$\,\std{6.4} & $36.5$\,\std{2.0} & $45.9$\,\std{3.5} & $37.4$\,\std{2.0} & $39.4$\,\std{2.0} & $37.6$\,\std{2.2} & \best{52.4}\,\std{1.9} & $52.0$\,\std{7.2} \\
 & \oodscenario{Friction} & $73.8$\,\std{5.3} & $70.3$\,\std{10.9} & $75.6$\,\std{10.6} & $70.8$\,\std{2.8} & $69.9$\,\std{2.9} & $76.5$\,\std{6.0} & $74.7$\,\std{4.7} & $85.0$\,\std{3.0} & \best{93.1}\,\std{2.0} \\
 & \oodscenario{Gravity} & $33.5$\,\std{1.2} & $31.0$\,\std{4.1} & $32.0$\,\std{5.1} & $45.7$\,\std{4.8} & $33.7$\,\std{3.9} & $31.9$\,\std{1.7} & $32.3$\,\std{2.7} & $39.8$\,\std{4.2} & \best{48.0}\,\std{0.6} \\
\cmidrule(lr){2-11}
 & \textbf{Average} & $54.4$ & $52.6$ & $55.9$ & $59.2$ & $52.2$ & $56.3$ & $57.4$ & $66.3$ & \best{72.2} \\
\midrule[\heavyrulewidth]
\multirow{2}{*}{\textbf{Average}} & \oodscenario{OOD} & $48.0$ & $48.8$ & $49.9$ & $50.4$ & $49.8$ & $50.0$ & $49.5$ & $51.6$ & \best{57.1} \\
 & ALL & $55.0$ & $56.4$ & $56.8$ & $54.7$ & $57.3$ & $57.3$ & $57.1$ & $58.1$ & \best{64.5} \\
\bottomrule
\end{tabular}}
\caption{\rev{Full MuJoCo main comparison performance.}
}
\label{tab:main_results_full}
\end{table*}

Our MuJoCo experiments compare the robustness of \ouralg and the baselines under nominal dynamics and several types of OOD dynamics shifts across both \textbf{SM} and \textbf{ME} datasets. \rev{In Table~\ref{tab:main_results_full}, \ouralg achieves the highest task-level Avg in five of the six settings. Across all six settings, \ouralg scores $64.5$ on All and $57.1$ on OOD, exceeding the strongest baseline, \rambo ($58.1$ and $51.6$), by $6.4$ and $5.5$ points, respectively. In HC-SM, \rambo leads under nominal dynamics and all three OOD shift families, reaching a task-level Avg of $84.8$ versus $61.6$ for \ouralg.} \ouralg improves over \iql by $9.5$ points on All and $9.1$ on OOD. \rev{It also improves over \iql under nominal dynamics in all six settings and achieves the highest nominal scores in H-SM, W-SM, and HC-ME.} The OOD improvement over \iql is larger in \textbf{ME}: while \iql's OOD average decreases from $52.5$ in \textbf{SM} to $43.6$ in \textbf{ME}, \ouralg maintains averages of $58.0$ and $56.2$, respectively. This comparison suggests that expert trajectories alone do not ensure robustness to dynamics shifts and that explicit uncertainty modeling remains beneficial across dataset mixtures.

Across all six task--dataset settings, \ouralg exceeds \fwm by $8.3$ points in mean OOD score, with the gap increasing from $3.6$ in \textbf{SM} to approximately $13.0$ in \textbf{ME}. This pattern suggests that frozen multi-step generation alone does not necessarily translate stronger offline demonstrations into robustness against dynamics shifts. By adapting the generator against the current policy, \ouralg searches for adverse continuations that challenge its value estimates; IPW directs this search toward policy-relevant observed actions, while the flow-matching constraint limits departure from the offline distribution. Compared with \romb and \plrpvl, \ouralg achieves OOD improvements of $7.1$ and $7.6$ points, respectively.
The gain over \romb may reflect the greater flexibility of our flow-based uncertainty set in representing high-dimensional state--reward distributions compared with its explicit Gaussian transition models. Unlike \plrpvl's reweighting of a fixed pretrained ensemble, adversarial fine-tuning updates the generator itself, allowing exploration beyond the variations already represented by the frozen candidates.
\rev{\ouralg outperforms \rambo in both OOD and average performance, highlighting the advantages of the flow-model-based uncertainty set in capturing diverse, plausible high-dimensional distributions while anchoring adversarial adaptation to nominal data. In contrast, the TV-based uncertainty set employed by \rambo does not explicitly account for the geometry of the underlying support space and may therefore admit implausible distribution shifts.}
It also outperforms \rsc and \atla by $7.3$ and $7.2$ OOD points, with the advantage over \rsc widening from $2.4$ in \textbf{SM} to approximately $12.2$ in \textbf{ME}. The additional gains may arise because \ouralg trains on generated multi-step trajectories designed to expose weaknesses of the current policy, whereas \rsc and \atla mainly perturb input states. The larger gaps in \textbf{ME} are consistent with the benefit of directly addressing dynamics uncertainty rather than relying on input augmentation alone. Relative to \rfqi, \ouralg improves the mean OOD score by $6.7$ points. Independent worst-case backups may be overly pessimistic under coupled physical changes, whereas shared flow parameters restrict arbitrary combinations of local perturbations. Nevertheless, \rfqi leads under \textbf{H-ME} morphology and gravity shifts and \textbf{W-ME} gravity shifts, showing that its robustness mechanism remains effective in particular settings. Thus, the aggregate gains support the usefulness of policy-dependent generative uncertainty, but do not establish uniform superiority or isolate any single mechanism as their cause.

\subsection{Ablation study}
\label{sec:abl_res}

\paragraph{Backbone Ablation.}
\definecolor{bestcell}{RGB}{214,234,248}
\definecolor{ourred}{RGB}{192,0,0}
\definecolor{stdgray}{gray}{0.45}
\providecommand{\best}[1]{{\setlength{\fboxsep}{1.6pt}\colorbox{bestcell}{$#1$}}}
\providecommand{\std}[1]{{\color{stdgray}\scriptsize$\pm#1$}}
\providecommand{\iql}{IQL}\providecommand{\cql}{CQL}\providecommand{\bcq}{BCQ}
\begin{table*}[t]
\centering
\setlength{\tabcolsep}{4pt}
\renewcommand{\arraystretch}{1.06}
\providecommand{\oodscenario}[1]{\cellcolor{black!6}#1}
\resizebox{\textwidth}{!}{
\begin{tabular}{@{}c@{\hspace{6pt}}l@{\hspace{6pt}}cc cc cc@{}}
\toprule
\multirow{2}{*}[-2.5pt]{\textbf{Task}} & \multirow{2}{*}[-2.5pt]{\textbf{Scenario}} & \multicolumn{2}{c}{\textbf{\iql{} Backbone}}
  & \multicolumn{2}{c}{\textbf{\cql{} Backbone}}
  & \multicolumn{2}{c}{\textbf{\bcq{} Backbone}} \\
\cmidrule(lr){3-4}\cmidrule(lr){5-6}\cmidrule(lr){7-8}
 &
& \textbf{\iql{}} & \textcolor{ourred}{\textbf{\ouralg}}
& \textbf{\cql{}} & \textcolor{ourred}{\textbf{\ouralg}}
& \textbf{\bcq{}} & \textcolor{ourred}{\textbf{\ouralg}} \\
\midrule
\multirow{5}{*}[-2pt]{\textbf{H-SM}}
& Nominal & $84.3$\,\std{4.8} & $89.9$\,\std{2.4} & \best{91.7}\,\std{0.3} & \best{91.7}\,\std{0.3} & $84.6$\,\std{2.8} & $86.8$\,\std{6.0} \\
& \oodscenario{Morphology} & $49.2$\,\std{0.8} & $48.1$\,\std{7.9} & $54.8$\,\std{0.3} & \best{55.1}\,\std{0.8} & $29.0$\,\std{7.7} & $32.1$\,\std{1.0} \\
& \oodscenario{Friction} & $42.7$\,\std{11.3} & $53.1$\,\std{8.5} & $74.7$\,\std{1.1} & \best{75.4}\,\std{0.6} & $42.2$\,\std{5.8} & $47.5$\,\std{2.4} \\
& \oodscenario{Gravity} & $60.0$\,\std{17.5} & \best{72.0}\,\std{13.0} & $66.3$\,\std{5.7} & $67.6$\,\std{8.3} & $56.0$\,\std{2.3} & $60.3$\,\std{1.1} \\
\cmidrule(lr){2-8}
& \textbf{Average} & $59.1$ & $65.8$ & $71.9$ & \best{72.4} & $52.9$ & $56.7$ \\
\midrule
\multirow{5}{*}[-2pt]{\textbf{W-SM}}
& Nominal & $55.4$\,\std{6.2} & \best{75.4}\,\std{5.2} & $33.6$\,\std{16.0} & $44.5$\,\std{11.8} & $65.3$\,\std{5.0} & $66.0$\,\std{2.3} \\
& \oodscenario{Morphology} & $55.7$\,\std{5.1} & \best{61.4}\,\std{9.5} & $18.3$\,\std{4.9} & $20.3$\,\std{2.6} & $56.7$\,\std{3.7} & $59.9$\,\std{3.6} \\
& \oodscenario{Friction} & $57.5$\,\std{5.7} & \best{65.0}\,\std{8.9} & $33.5$\,\std{10.5} & $40.4$\,\std{11.6} & $62.3$\,\std{3.1} & $62.6$\,\std{2.4} \\
& \oodscenario{Gravity} & $45.0$\,\std{1.2} & $50.1$\,\std{1.8} & $32.6$\,\std{6.0} & $36.9$\,\std{13.2} & $56.5$\,\std{3.4} & \best{60.2}\,\std{2.7} \\
\cmidrule(lr){2-8}
& \textbf{Average} & $53.4$ & \best{63.0} & $29.5$ & $35.5$ & $60.2$ & $62.2$ \\
\midrule
\multirow{5}{*}[-2pt]{\textbf{HC-SM}}
& Nominal & $62.7$\,\std{4.2} & \best{74.4}\,\std{3.8} & $64.0$\,\std{11.5} & $53.6$\,\std{10.0} & $51.9$\,\std{3.4} & $58.1$\,\std{9.5} \\
& \oodscenario{Morphology} & \best{54.5}\,\std{1.0} & $54.2$\,\std{0.3} & $36.5$\,\std{2.3} & $40.9$\,\std{0.2} & $49.4$\,\std{1.9} & $49.4$\,\std{2.8} \\
& \oodscenario{Friction} & $63.7$\,\std{2.4} & \best{70.2}\,\std{4.3} & $56.9$\,\std{0.9} & $48.9$\,\std{1.7} & $52.8$\,\std{4.4} & $54.4$\,\std{4.7} \\
& \oodscenario{Gravity} & $43.9$\,\std{2.6} & \best{47.7}\,\std{1.3} & $33.8$\,\std{1.3} & $40.8$\,\std{0.6} & $43.3$\,\std{2.2} & $46.5$\,\std{1.6} \\
\cmidrule(lr){2-8}
& \textbf{Average} & $56.2$ & \best{61.6} & $47.8$ & $46.1$ & $49.3$ & $52.1$ \\
\midrule[\heavyrulewidth]
\multirow{2}{*}{\textbf{Average}} & \oodscenario{OOD} & $52.5$ & \best{58.0} & $45.3$ & $47.4$ & $49.8$ & $52.5$ \\
& ALL & $56.2$ & \best{63.5} & $49.7$ & $51.3$ & $54.2$ & $57.0$ \\
\bottomrule
\end{tabular}}
\caption{Backbone generality of \ouralg on Simple-Medium tasks.}
\label{tab:backbone_generality}
\end{table*}

Table~\ref{tab:backbone_generality} demonstrates that \ouralg can improve robustness across backbones with different value estimation and policy learning mechanisms. It increases the OOD average from $52.5$ to $58.0$ for \iql, from $45.3$ to $47.4$ for \cql, and from $49.8$ to $52.5$
for \bcq, while improving the all-scenario average in most of the nine task--backbone combinations. This generality follows from how generative uncertainty enters the learning process: adversarial multi-step trajectories supply critic regression targets, while each backbone retains its
native mechanisms for controlling offline extrapolation. Specifically, \iql retains expectile value regression and advantage-weighted behavior cloning, \cql retains its conservative Q-regularizer, and \bcq retains its behavior-constrained action selection. The terminal value estimator connects each backbone to the adversarial search, allowing the same generative uncertainty framework to account for their different value estimates. Thus, robustness to dynamics shifts can complement distinct approaches to handling limited data coverage. The benefits nevertheless depend on the backbone and task: on \textbf{HC-SM}, the \cql-based all-scenario average decreases from $47.8$ to $46.1$, despite improvements under morphology and gravity shifts. One possible explanation is that adverse value targets compound \cql's existing pessimism, suggesting that the uncertainty budget should account for the backbone's degree of conservatism.

\begin{wrapfigure}{r}{0.5\textwidth}
  \centering
  \includegraphics[width=\linewidth]{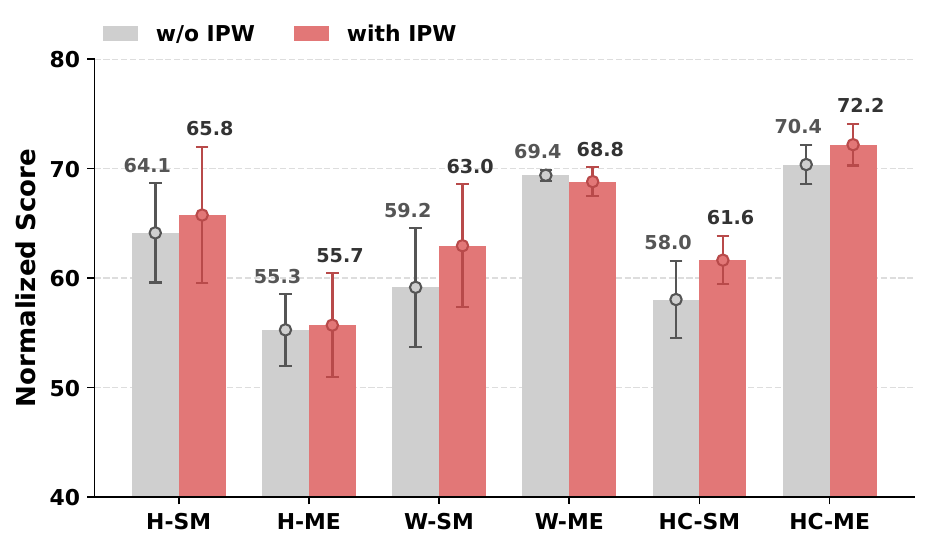}
  \caption{Result of IPW ablation.}
  \label{fig:qweight_ablation}
\end{wrapfigure}

\paragraph{Inverse Propensity Weighting Ablation.}
Figure~\ref{fig:qweight_ablation} shows that IPW improves the average score in five of six settings, with the largest gains
on \textbf{W-SM} and \textbf{HC-SM} ($3.8$ and $3.6$ points).
Without IPW, the adversarial objective weights initial actions according to their frequency in the offline dataset, which may differ from their relevance to the current policy. Using $w_\pi=\pi(a\mid s)/\pi_0(a\mid s)$, with $\pi_0$ approximating the behavior policy, approximately corrects this mismatch at observed states.
Actions favored by the current policy relative to the behavior policy receive greater weight, directing adversarial updates toward dynamics variations that threaten the policy's own decisions.
This prioritization matters because the flow model shares parameters across contexts: its updates must balance competing directions of value degradation under a common consistency constraint. IPW therefore helps allocate adversarial search toward relevant vulnerabilities, producing critic targets that better expose optimistic estimates on actions the policy is likely to select, while retaining generation from observed state--action pairs. The larger gains in \textbf{SM} are consistent with a greater need to distinguish policy-relevant actions within heterogeneous behavior data. The smaller gains in \textbf{ME}, including a $0.6$-point decrease on \textbf{W-ME}, suggest that the benefit depends on the policy--data mismatch and the accuracy of the estimated weights.

\paragraph{Ambiguity Budget Ablation}

\label{app:eps_ablation}

\begin{figure}
    \centering
    \setlength{\abovecaptionskip}{5pt}
    \includegraphics[width=.92\linewidth]{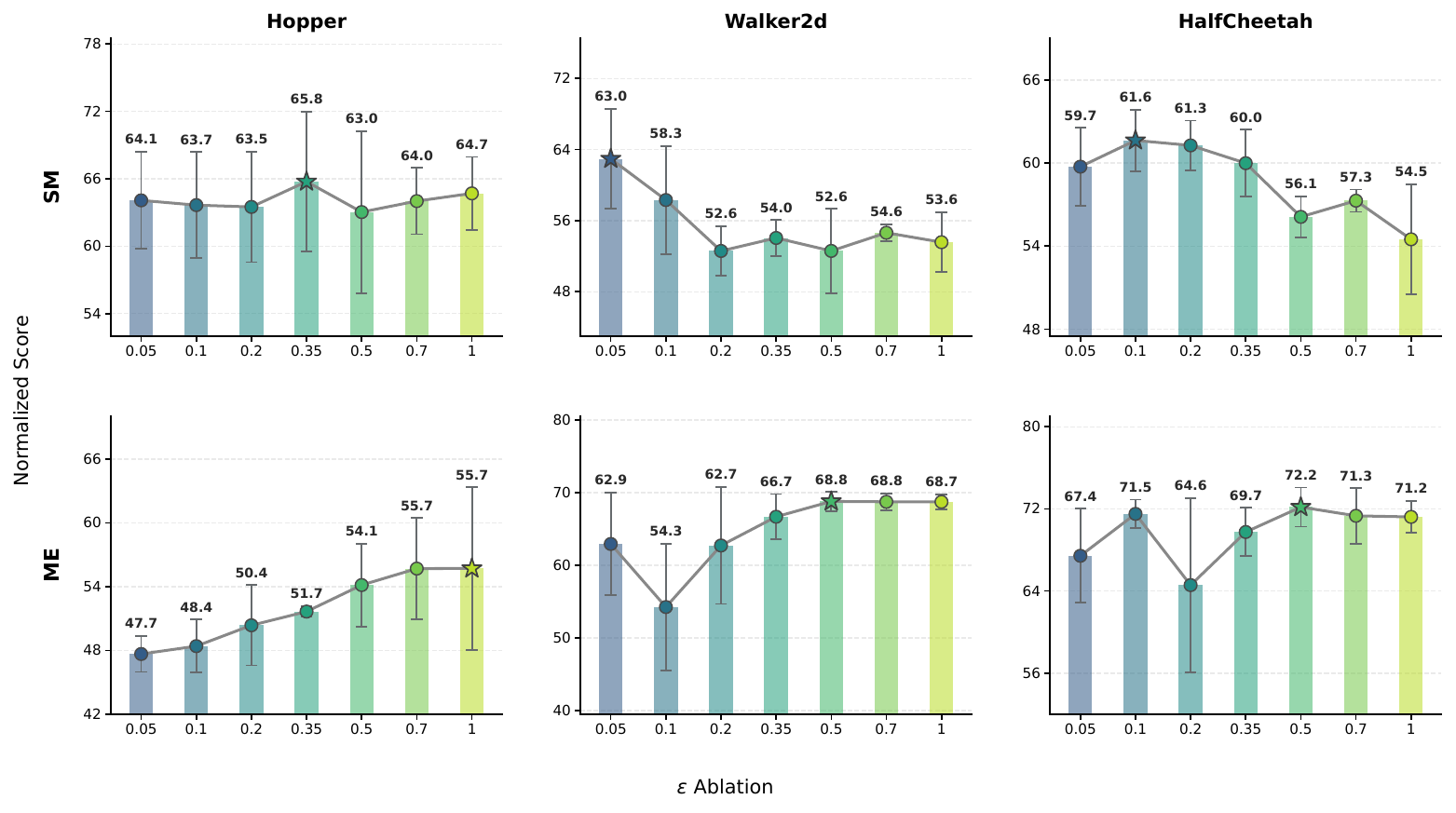}
    \caption{Results ambiguity budget $\epsilon$ ablation.}
    \label{fig:eps_abl}
\end{figure}

We examine the sensitivity of \ouralg to the ambiguity budget $\epsilon$, which controls the allowable deviation of the adversarial model from the offline data distribution. Figure~\ref{fig:eps_abl} reveals that the preferred budget varies across tasks and datasets. The highest mean scores are obtained at $\epsilon=0.35$ for \textbf{H-SM}, $0.05$ for \textbf{W-SM}, and $0.1$ for \textbf{HC-SM}. For \textbf{ME}, the selected budgets are $1.0$ for Hopper, $0.50$ for Walker2d, and $0.50$ for HalfCheetah. At the precision shown in Figure~\ref{fig:eps_abl}, $0.70$ ties with the selected budget on both H-ME and W-ME. A budget that is too small restricts adversarial adaptation, potentially leaving harmful dynamics variations unexplored. Conversely, an overly large budget permits substantial departure from the offline distribution and may produce excessively pessimistic value targets. The budget therefore balances the scope of adversarial search against consistency with the data, with the preferred value depending on the task and dataset.

\begin{figure}[H]
    \centering
    \setlength{\abovecaptionskip}{5pt}
    \includegraphics[width=.92\linewidth]{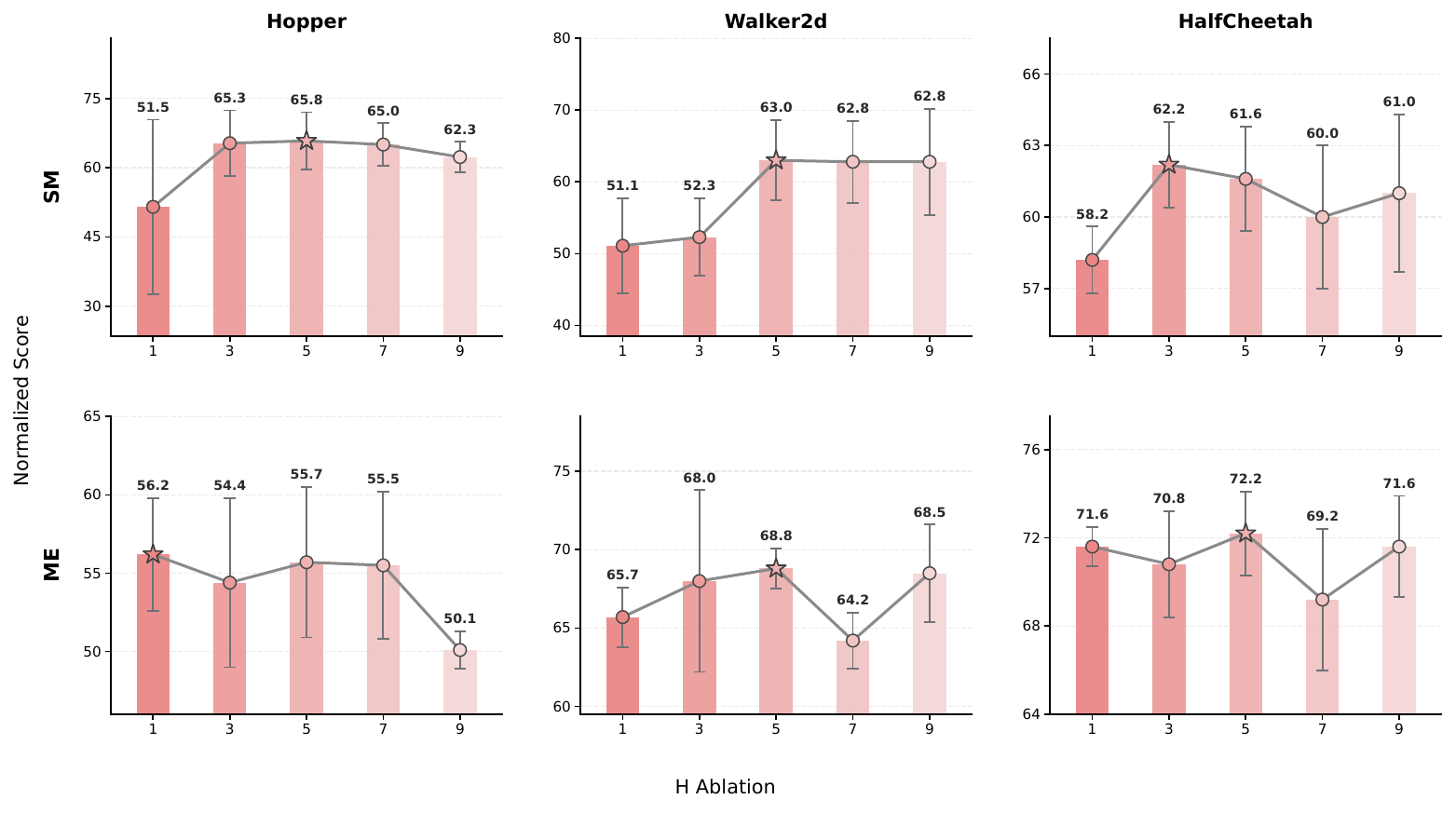}
    \caption{Result of rollout horizon ablation.}
    \label{fig:h_abl}
\end{figure}

\paragraph{Rollout Horizon Ablation.}
We examine the effect of the rollout horizon $H$, which determines how many generated steps contribute to adversarial value estimation.
Figure~\ref{fig:h_abl} shows that performance depends on the horizon, with moderate values generally providing a favorable balance between multi-step information and model reliability. $H=5$ achieves the highest mean score on most tasks. Increasing $H$ allows adversarial evaluation to capture longer-term consequences of dynamics variations and reduces the weight $\gamma^H$ on the terminal bootstrap estimate. However, longer horizons also increase reliance on generated rewards and distant states, making value targets more sensitive to model inaccuracies. The horizon therefore balances multi-step information against model reliability, with $H=5$ providing a practical default across the evaluated settings.

\rev{
\subsection{Variants Comparison study}
\label{app:mujoco-variants}
In MuJoCo, we compare \ouralg{} with two sequential variants, \ouralgseq{} and \ouralgrec{}, which generate the continuation one
transition at a time under diagonal and stagewise rectangular uncertainty sets, respectively. We use this comparison to discuss
three factors that may contribute to the robustness of \ouralg{}, namely adversarial fine-tuning of the generator, joint multistep
generation, and the structure of the uncertainty set along the rollout.

\subsubsection{Implementation}
\label{app:variants-implementation}

\paragraph{Shared setting.} Within each task--dataset setting, \ouralg and the two variants use the same generator conditioning and generation window length. Each rollout starts with the offline window's logged initial state--action pair $(s,a)$ and the RTG label computed from that window. All generators start from the same pretrained flow-matching checkpoint. On subsequent calls, \ouralgseq{} and \ouralgrec{} keep that RTG label fixed and condition on the predicted state and an action sampled from the current policy. For each training seed, all methods start Stage 2 from the same Stage-1 \iql checkpoint and use the same critic target horizon $H=5$ (Eq.~\eqref{eqn:V-target}) and policy-training budget. We evaluate the final five Stage-2 checkpoints of each method with the same protocol. Table~\ref{tab:app-variants-design} summarizes how the methods differ.

\begin{table}[h]
\color{black}
\centering
\small
\resizebox{\linewidth}{!}{
\begin{tabular}{@{}lccc@{}}
\toprule
\textbf{Method} & \textbf{Generator Finetuning} & \textbf{Generation} &
\textbf{Uncertainty Set} \\
\midrule
\ouralg & Finetuned after $H$-step & Joint $H$-step window &
non-rectangular \\
\ouralgseq & Finetuned after $H$-step & $H$ one-step calls &
diagonal $\{(\nu,\ldots,\nu):\nu\in\mathcal U_\epsilon\}$ \\
\ouralgrec & Finetuned at every step & $H$ one-step calls &
stagewise rectangular $\mathcal U_\epsilon^H$ \\
\bottomrule
\end{tabular}}
\caption{Comparison of \ouralg and its variants.}
\label{tab:app-variants-design}
\end{table}

\paragraph{\ouralgseq.} Let $\widehat\nu_\theta(\cdot\mid s,a)$ be the law of the first reward and successor state in a window generated at $(s,a)$. Starting from $(\hat s_0,\hat a_0)=(s,a)$, \ouralgseq draws $\hat a_h\sim\pi(\cdot\mid\hat s_h)$ for $h\ge1$ and obtains $(\hat r_h,\hat s_{h+1})$ from a fresh flow-model call at $(\hat s_h,\hat a_h)$, so the continuation follows the current policy explicitly. The initial weight $w_\pi$ is kept, and the adversarial update uses the score of the full five-step rollout. With $K$ vector-field evaluations per call, a rollout costs $HK$ evaluations and $H-1$ policy draws, compared with $K$ evaluations for joint generation. Since one kernel generates every step, the uncertainty set is the diagonal $\{(\nu,\ldots,\nu):\nu\in\mathcal U_\epsilon\}$, where $\mathcal U_\epsilon=\{\widehat\nu_\theta:J_{\mathrm{GFM}}(\theta)\le\epsilon\}$ is the family of one-step reward--successor-state kernels induced by flow models under the budget.

\paragraph{\ouralgrec.} The stagewise rectangular relaxation of this set is the Cartesian product $\mathcal U_\epsilon^H$, in which every step has the same admissible family and selects its kernel separately. \ouralgrec approximates this adversary by warm-starting the flow model from the preceding step, scoring candidate transitions by $r_h+\gamma V_\psi(s_{h+1})$, and re-optimizing under the same budget $\epsilon$ before drawing the transition. It shares one flow model across all state--action pairs of the minibatch at each step; full state--action rectangularity would additionally allow the conditional law to be selected independently for each pair. Both sequential variants use the same five-step critic target construction. Each inner loop takes two flow-model optimizer steps, for a total of two per rollout in \ouralgseq and ten in \ouralgrec.

\paragraph{Hyperparameters.} On MuJoCo, both sequential variants use the \ouralg hyperparameters of each task.

\subsubsection{Results}
\begin{table}[H]
\color{black}
\centering
\setlength{\tabcolsep}{4pt}
\renewcommand{\arraystretch}{1.06}
\newcommand{\oodcell}[1]{\cellcolor{black!6}#1}
\resizebox{\textwidth}{!}{
\begin{tabular}{@{}l@{\hspace{6pt}}l@{\hspace{6pt}}ccc@{}}
\toprule
\multirow{2}{*}[-2.5pt]{\textbf{Task}} &
\multirow{2}{*}[-2.5pt]{\textbf{Scenario}} &
\multicolumn{3}{c}{\textbf{Robust RL with Generative Model}} \\
\cmidrule(lr){3-5}
 & & \textbf{\ouralg{}} &
 \textbf{\ouralgseq{}} &
 \textbf{\ouralgrec{}} \\
\midrule
\multirow{5}{*}[-2pt]{\textbf{H-SM}}
 & Nominal & \best{89.9}\,\std{2.4} & $83.7$\,\std{12.2} & $86.7$\,\std{4.3} \\
 & \oodcell{Morphology} & \best{48.1}\,\std{7.9} & $32.3$\,\std{4.9} & $32.0$\,\std{2.5} \\
 & \oodcell{Friction} & \best{53.1}\,\std{8.5} & $52.5$\,\std{13.6} & $53.0$\,\std{6.9} \\
 & \oodcell{Gravity} & \best{72.0}\,\std{13.0} & $51.3$\,\std{13.6} & $55.6$\,\std{2.4} \\
\cmidrule(lr){2-5}
 & \textbf{Average} & \best{65.8} & $54.9$ & $56.8$ \\
\midrule
\multirow{5}{*}[-2pt]{\textbf{W-SM}}
 & Nominal & \best{75.4}\,\std{5.2} & $69.8$\,\std{4.6} & $69.1$\,\std{18.7} \\
 & \oodcell{Morphology} & $61.4$\,\std{9.5} & \best{61.8}\,\std{4.8} & $61.6$\,\std{9.3} \\
 & \oodcell{Friction} & $65.0$\,\std{8.9} & $64.0$\,\std{7.3} & \best{69.1}\,\std{8.0} \\
 & \oodcell{Gravity} & $50.1$\,\std{1.8} & \best{52.3}\,\std{3.3} & $49.4$\,\std{2.0} \\
\cmidrule(lr){2-5}
 & \textbf{Average} & \best{63.0} & $62.0$ & $62.3$ \\
\midrule
\multirow{2}{*}{\textbf{Average}}
 & \oodcell{OOD} & \best{58.3} & $52.4$ & $53.5$ \\
 & All & \best{64.4} & $58.5$ & $59.6$ \\
\bottomrule
\end{tabular}}
\caption{Comparison of \ouralg{} and its sequential variants on H-SM and
W-SM in MuJoCo (normalized scores).}
\label{tab:app-variants-results}
\end{table}

 On H-SM and W-SM, \ouralg achieves the highest aggregate OOD and All scores ($58.3$ and $64.4$), followed among its variants by \ouralgrec ($53.5$ and $59.6$) and \ouralgseq ($52.4$ and $58.5$). Per-step re-optimization improves both aggregates by $1.1$ points over \ouralgseq. \ouralg has the highest Average on each task, and its aggregate OOD advantage over the sequential variants comes from H-SM, particularly under the morphology and gravity shifts. On W-SM, both sequential variants exceed every baseline on Average and have slightly higher mean OOD scores than \ouralg, and \ouralgrec achieves the highest friction score ($69.1$).

 Two factors may explain the advantage of joint generation. First, from the second step onward, a sequential rollout conditions the flow model on its own predicted state and an action sampled from the current policy at that state. Such state--action pairs can have limited coverage in the offline data, and feeding each prediction into the next call can propagate and amplify errors over the $H$-step rollout. Second, stepwise re-optimization can favor successive transitions that are individually adverse but difficult to realize together under a single fixed perturbation, and training on such continuations can make the critic overly pessimistic about actions under the evaluated dynamics. Joint sampling preserves the cross-step dependencies learned from offline trajectories, which may better capture how a persistent perturbation affects successive locomotion states in MuJoCo.
}

\clearpage
\begingroup
\raggedbottom
\section{Case Study: Robust Control of an EPANET Water Distribution Network}
\label{app:water_case_study}

\subsection{Environment}

We employ a Water Distribution Network (WDN) as an infrastructure-level robustness evaluation, where policy failures can reduce service quality, violate pressure requirements, or increase pump-energy cost rather than merely lower a benchmark
score. The controller must maintain pressure and demand satisfaction under uncertain hydraulic conditions while limiting energy use. We implement \texttt{EPAGym}, a Gym-style interface to the EPANET hydraulic simulator through EPYT. Figure~\ref{fig:app-wdn-map} shows the network topology.

\paragraph{Dynamics.}
\begin{wrapfigure}{r}{0.5\textwidth}
    \vspace{-6pt}
    \centering
    \includegraphics[width=\linewidth]{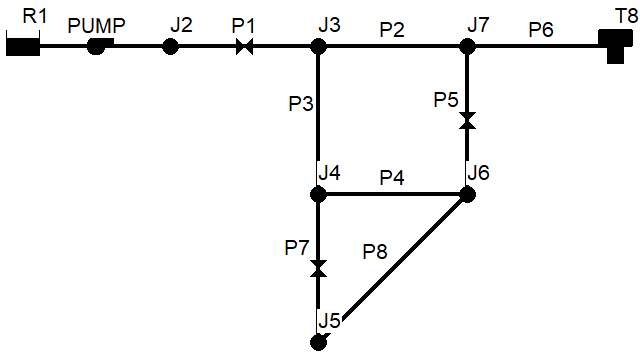}
    \caption{Topology of the water distribution network used in the case study.}
    \label{fig:app-wdn-map}
\end{wrapfigure}
The network follows the standard EPANET tutorial topology. It contains six demand junctions \(\mathrm{J2}\)--\(\mathrm{J7}\), one reservoir \(\mathrm{R1}\), one tank \(\mathrm{T8}\), five ordinary pipes \(\mathrm{P2},\mathrm{P3},\mathrm{P4},\mathrm{P6},\mathrm{P8}\), one head-curve pump \(\mathrm{PUMP}\), and three pressure-breaking-valve (PBV) links \(\mathrm{P1}\), \(\mathrm{P5}\), and \(\mathrm{P7}\). Junction elevations are \(700\) ft except for \(\mathrm{J3}=710\) ft and \(\mathrm{J5}=650\) ft; \(\mathrm{R1}\) has head \(700\) ft, and \(\mathrm{T8}\) has elevation \(830\) ft with initial, minimum, and maximum levels \(4/0/20\) ft. The nominal demands at \(\mathrm{J2}\)--\(\mathrm{J7}\) are \((0,150,150,200,150,120)\) GPM and are modulated by hourly demand patterns. Ordinary pipes use Hazen--Williams roughness \(100\), lengths \(5000\)--\(7000\) ft, and diameters \(6\)--\(12\) inches. The PBVs have
diameters \((12,12,6)\) inches and initial pressure-drop settings \((50,80,100)\) PSI, while the pump uses head curve \(\mathrm{C1}\) with point \((600,350)\). The control environment uses pressure-driven analysis with a \(60\)-PSI required pressure. At each control step, the agent sets the pump and three PBV actuators; EPANET then solves the coupled hydraulic state under the current nodal demands. The resulting pressures, delivered demands, and pump energy determine the next state and raw environment reward.

\paragraph{Action Space.}
The WDN action space is
\begin{equation}
    a_t^{\mathrm{WDN}}
    =
    \left(
        a_t^{\mathrm{PUMP}},
        a_t^{\mathrm{P}_1},
        a_t^{\mathrm{P}_5},
        a_t^{\mathrm{P}_7}
    \right)
    \in \Aset_{\mathrm{WDN}}=[-1,1]^4.
    \label{eq:app-water-action-space}
\end{equation}
Each action dimension controls one hydraulic actuator: the pump action controls
pump speed or effective capacity, and each PBV action controls its imposed
pressure drop.

\paragraph{State Space.}
Let \(\mathcal V_{\mathrm{WDN}}\) be the monitored-node set. At environment
step \(\rltime\), let \(p^{\mathrm{hyd}}_{j,\rltime}\) be the pressure at node \(j\) and
let \(d^{\mathrm{dem}}_{j,\rltime-1}\) be its demand in the preceding step.
{We use \(t\) for the environment clock and reserve \(k\) for FM continuous time.} The policy
state is
\begin{equation}
    s_t^{\mathrm{WDN}}
    =
    \left[
        \left(
            p^{\mathrm{hyd}}_{j,t},
            d^{\mathrm{dem}}_{j,t-1}
        \right)_{j\in\mathcal V_{\mathrm{WDN}}},
        a_{t-1}^{\mathrm{WDN}}
    \right].
    \label{eq:app-water-flat-observation}
\end{equation}

\paragraph{Reward.}
The reward balances pump energy, pressure regulation, demand satisfaction, and action smoothness. Let $e_t^{\mathrm{pump}}$ denote mean pump energy and $\Delta_t^a=d_a^{-1}\|a_t^{\mathrm{WDN}}-a_{t-1}^{\mathrm{WDN}}\|_1$ the mean absolute action change, where $d_a$ is the action dimension. We use $[x]_+=\max(x,0)$. We define
\begin{subequations}
\label{eq:app-water-reward-components}
\begin{equation}
\ell_t^{\mathrm{press}}
=
\frac{1}{|\mathcal V_{\mathrm{WDN}}|}
\sum_{j\in\mathcal V_{\mathrm{WDN}}}
\left[
\left(
\frac{p^{\mathrm{hyd}}_{j,t}-p^{\mathrm{tgt}}}{p^{\mathrm{tgt}}}
\right)^2
+
\left(
\frac{[p^{\min}-p^{\mathrm{hyd}}_{j,t}]_+}{p^{\min}}
\right)^2
+
\left(
\frac{[p^{\mathrm{hyd}}_{j,t}-p^{\max}]_+}{p^{\max}}
\right)^2
\right].
\label{eq:app-water-pressure-penalty}
\end{equation}
\begin{equation}
\ell_t^{\mathrm{sat}}
=
\frac{1}{|\mathcal V_{\mathrm{WDN}}|}
\sum_{j\in\mathcal V_{\mathrm{WDN}}}
\frac{[d_{j,t}^{\mathrm{dem}}-d_{j,t}^{\mathrm{del}}]_+}
{d_{j,t}^{\mathrm{dem}}}.
\label{eq:app-water-demand-shortfall}
\end{equation}
\begin{equation}
r_t
=
\exp\left(
-\frac{
\omega_e e_t^{\mathrm{pump}}
+\omega_p\ell_t^{\mathrm{press}}
+\omega_s\ell_t^{\mathrm{sat}}
+\omega_a\Delta_t^a
}{\beta_r}
\right)+b.
\label{eq:app-water-reward}
\end{equation}
\end{subequations}
Here, $p^{\mathrm{tgt}}$, $p^{\min}$, and $p^{\max}$ are the target, minimum, and maximum pressures, respectively; $d_{j,t}^{\mathrm{dem}}$ and $d_{j,t}^{\mathrm{del}}$ denote requested and delivered demands at node $j$. The nonnegative weights balance the four components, $\beta_r>0$ sets the reward scale, and $b$ is an alive bonus. We set $\omega_e=10^{-3}$, $\omega_p=0.85$, $\omega_s=0.5$, $\omega_a=0.02$, $\beta_r=1$, and $b=0.02$. The reward applies at nonterminal steps; pressure, demand-satisfaction, or numerical-safety violations may terminate an episode.

\subsection{Demand-Pattern Datasets}

\textbf{Static Demand.} The static patterns are hourly water-consumption traces from
university-community buildings collected during Fall 2018
\citep{bejarano2019swap}. Each trace is identified by a two-letter building code
and registered as an exogenous EPANET demand pattern for ordinary junctions.

\textbf{Synthetic Demand.} To complement the measured traces, we use \textbf{ChatGPT 5.6 sol} (\textbf{OpenAI}) to generate low-, medium-, and high-demand settings for node $\mathrm{J7}$, denoted $\mathrm{SynLow}$, $\mathrm{SynMed}$, and $\mathrm{SynHigh}$. Each profile follows a smooth bimodal daily pattern with water demand peaks around midday and in the evening. These fixed profiles are used exclusively in the demand-shift OOD scenarios.

\subsection{Experimental Setup}

\paragraph{Offline Data Collection.}
We use a well-trained Soft Actor-Critic (SAC) policy~\citep{haarnoja2018soft} to collect the offline WDN dataset in \texttt{EPAGym}. The dataset contains \(5{,}000\) trajectories, each consisting of \(240\) control steps and yielding a return of approximately \(170\)--\(200\).

\paragraph{Training Protocol.}
\begin{table}[H]
    \centering
    \footnotesize
    \setlength{\tabcolsep}{4pt}
    \renewcommand{\arraystretch}{1.12}
    \begin{tabular}{@{}p{0.14\linewidth}p{0.82\linewidth}@{}}
        \toprule
        \textbf{Method} & \textbf{Hyperparameters} \\
        \midrule
        \iql{} &
        Discount factor $\gamma=0.99$;
        Learning rates $\eta_\pi=\eta_Q=\eta_V=3\times10^{-6}$;
        Target-network update rate $\rho=0.005$;
        Expectile $\alpha_{\mathrm{IQL}}=0.7$;
        Inverse temperature $\beta_{\mathrm{IQL}}=3$. \\
        \midrule
        \fwm &
        Window length $\Twin=12$;
        Context-history length $5$;
        Flow-pretraining learning rate $2\times10^{-4}$;
        Discount factor $0.99$;
        Condition-drop probability $p_{\mathrm{drop}}=0.2$;
        ODE solver: midpoint, $5$ steps;
        Classifier-free guidance weight $\lambda_{\mathrm{cfg}}=2$. \\
        \midrule
        \atla &
        Perturbation radius $\varepsilon_{\mathrm{ATLA}}=0.025$;
        Perturbed-sample fraction $0.5$;
        Actor adversarial weight $\lambda_{\mathrm{adv}}=0.1$;
        Adversary learning rate $3\times10^{-4}$;
        $\ell_2$ regularization coefficient $0.02$. \\
        \midrule
        \rsc &
        Importance threshold $0.5$. \\
        \midrule
        \romb &
        Gaussian dynamics models used for rollouts $5$;
        Dynamics-model learning rate $10^{-3}$;
        Rollout horizon $H=5$;
        GAE coefficient $\lambda_{\mathrm{GAE}}=0.95$;
        PPO clip range $0.2$;
        Stackelberg correction coefficient $10^{-8}$;
        Second-order horizon cap $10$;
        Model constraint threshold $10$. \\
        \midrule
        \ouralg &

        DRO budget $\epsilon=1$;
        Lagrange multiplier $\mu=10^{-6}$;
        Dual step size $\eta_\mu=10^{-4}$;
        PPO clipping parameter $\epsilon_{\mathrm{ppo}}=0.4$;
        Flow fine-tuning learning rate $2.5\times10^{-5}$;
        Generated-future discount factor $\gamma=0.99$;
        Window length $\Twin=12$;
        Rollout horizon $H=5$;
        Inner optimization rounds $M=2$;
        $\beta_Q=0.4$. \\
        \bottomrule
    \end{tabular}
    \caption{Hyperparameter settings for the WDN case study.}
    \label{tab:app-wdn-baseline-setup}
\end{table}

All methods use the same SAC-collected offline WDN dataset and training seeds $\{0,42,3047\}$. Stage~1 pretrains the \iql{} backbone for $200$ epochs with a batch size of $256$, and Stage~2 continues training on the same dataset for up to $50$ epochs using the same early stopping rule as in MuJoCo. All robust and generative variants perform one method-specific update every $F=15$ offline training iterations and standard \iql updates otherwise. Flow models are pretrained for $2{,}000$ epochs, while \romb dynamics models are trained for $30$ epochs. Table~\ref{tab:app-wdn-baseline-setup} summarizes the hyperparameters. \rev{For hyperparameter selection, we construct \(10\) WDN OOD validation configurations across the three shift families in Table~\ref{tab:app-wdn-ood}.
In J3--J7 order, the low-, medium-, and high-demand configurations use(BR, DE, S1, ES, \texttt{SynLow\_val}), (DE, JS, C4, S1, \texttt{SynMed\_val}), and (JS, BR, ES, C4, \texttt{SynHigh\_val}), respectively, with J3--J6 traces
disjoint from the test traces and J7 demand profiles generated independently for validation. The three pipe-property configurations use diameter--roughness multiplier pairs of \((0.55,2.1)\), \((0.75,1.9)\), and \((0.95,1.7)\) relative to nominal values, and the four actuator configurations each apply one shared multiplier (\(0.5\), \(0.9\), \(1.3\), or \(1.7\)) to the upper and lower bounds of the pump and all three PBVs, with both sets of configurations distinct from their test counterparts.}

\setlength{\intextsep}{4pt plus 1pt minus 1pt}
\setlength{\abovecaptionskip}{4pt}
\setlength{\belowcaptionskip}{0pt}

\paragraph{Evaluation Protocol.}
\begin{table}[H]
    \centering
    \setlength{\abovecaptionskip}{2pt}
    \setlength{\belowcaptionskip}{2pt}
    \caption{Nominal and OOD settings for the WDN case study.}
    \label{tab:app-wdn-ood}
    \tiny
    \setlength{\tabcolsep}{2pt}
    \renewcommand{\arraystretch}{0.82}
    \resizebox{0.78\linewidth}{!}{
    \begin{tabular}{@{}lll@{}}
        \toprule
        \textbf{Scenario} & \textbf{Type} & \textbf{Assigned values} \\
        \midrule
        Nominal & Nominal & Nominal demand and parameters \\
        \midrule
        \multirow{3}{*}{\begin{tabular}{@{}c@{}}
            Demand-pattern shift \\
            \((\mathrm{J3,J4,J5,J6,J7})\)
        \end{tabular}} & Synthetic-Low &
        \((\mathrm{BN},\mathrm{RA},\mathrm{GE},\mathrm{S2},\mathrm{SynLow})\) \\
        & Synthetic-Medium &
        \((\mathrm{CE},\mathrm{S3},\mathrm{LH},\mathrm{OO},\mathrm{SynMed})\) \\
        & Synthetic-High &
        \((\mathrm{DG},\mathrm{SN},\mathrm{FA},\mathrm{EB},\mathrm{SynHigh})\) \\
        \midrule
        \multirow{3}{*}{\begin{tabular}{@{}c@{}}
            Pipe-property shift \\
            (Diameter, Roughness)
        \end{tabular}} & D-0.4 R-1.8 & \((0.4,1.8)\) \\
        & D-0.6 R-1.6 & \((0.6,1.6)\) \\
        & D-0.8 R-1.4 & \((0.8,1.4)\) \\
        \midrule
        \multirow{4}{*}{\begin{tabular}{@{}c@{}}
            Actuator-scale shift \\
            \((\mathrm{P1,P5,P7,PUMP})\)
        \end{tabular}} & Scale-0.4 & \((0.4,0.4,0.4,0.4)\) \\
        & Scale-0.8 & \((0.8,0.8,0.8,0.8)\) \\
        & Scale-1.2 & \((1.2,1.2,1.2,1.2)\) \\
        & Scale-1.6 & \((1.6,1.6,1.6,1.6)\) \\
        \bottomrule
    \end{tabular}}
\end{table}

This case study uses a separate domain-specific evaluation protocol. For every method, we evaluate its last five checkpoints for \(10\) episodes each, using
an episode horizon of \(240\) control steps, and report episodic return. The nominal environment and three OOD shift families are summarized in
Table~\ref{tab:app-wdn-ood}. The nominal WDN uses static traces \((\mathrm{EB},\mathrm{C4},\mathrm{JS},\mathrm{S3},\mathrm{BR})\) for \((\mathrm{J3},\mathrm{J4},\mathrm{J5},\mathrm{J6},\mathrm{J7})\). Demand shifts replace these traces as specified in the table, with \(\mathrm{J7}\)
using synthetic profiles of different scales. Pipe-property shifts scale pipe diameters and roughness relative to their nominal values. Actuator-scale shifts
change the feasible PBV and pump-control ranges. We report mean unnormalized episodic returns as the performance metric.

\subsection{Results}
\subsubsection{Main Results}
\begin{table}[H]
    \centering
    \setlength{\tabcolsep}{4pt}
    \renewcommand{\arraystretch}{1.06}
    \newcommand{\wdnood}[1]{\cellcolor{black!6}#1}
    \resizebox{\linewidth}{!}{
    \begin{tabular}{@{}l@{\hspace{6pt}}l@{\hspace{6pt}}c c cc cc@{}}
        \toprule
        \multirow{2}{*}[-2.5pt]{\textbf{Scenario}} & \multirow{2}{*}[-2.5pt]{\textbf{Type}} & \textbf{Standard} & \textbf{Generative} & \multicolumn{2}{c}{\textbf{Robust}} & \multicolumn{2}{c}{\textbf{Generative Robust}} \\
        \cmidrule(lr){3-3}\cmidrule(lr){4-4}\cmidrule(lr){5-6}\cmidrule(lr){7-8}
         & & \textbf{\iql{}} & \textbf{\fwm{}} & \textbf{\atla{}} & \textbf{\rsc{}} & \textbf{\romb{}} & \textcolor{ourred}{\textbf{\ouralg{}}} \\
        \midrule
        Nominal & Nominal & $198.8$\,\std{1.4} & $204.4$\,\std{2.1} & $199.7$\,\std{1.4} & $200.6$\,\std{2.1} & $201.8$\,\std{1.7} & \best{205.7}\,\std{0.5} \\
        \midrule
        \multirow{4}{*}[-2pt]{\shortstack[l]{\textbf{Demand-pattern}\\\textbf{shift}}} & \wdnood{Synthetic-Low} & $175.0$\,\std{3.5} & $179.4$\,\std{3.4} & $176.1$\,\std{3.9} & $178.3$\,\std{3.0} & $177.3$\,\std{4.5} & \best{182.3}\,\std{1.6} \\
         & \wdnood{Synthetic-Medium} & $130.2$\,\std{2.5} & \best{134.4}\,\std{3.7} & $129.6$\,\std{1.9} & $131.2$\,\std{2.8} & $133.3$\,\std{5.7} & $133.7$\,\std{0.8} \\
         & \wdnood{Synthetic-High} & $87.7$\,\std{6.3} & $89.8$\,\std{6.7} & $88.6$\,\std{5.1} & $88.3$\,\std{5.4} & $83.4$\,\std{3.9} & \best{92.1}\,\std{1.1} \\
        \cmidrule(lr){2-8}
         & \textbf{Average} & $131.0$ & $134.5$ & $131.4$ & $132.6$ & $131.3$ & \best{136.0} \\
        \midrule
        \multirow{4}{*}[-2pt]{\shortstack[l]{\textbf{Pipe-property}\\\textbf{shift}}} & \wdnood{D-0.4 R-1.8} & $174.3$\,\std{5.3} & $175.1$\,\std{3.5} & $175.4$\,\std{4.2} & $173.3$\,\std{4.4} & $173.6$\,\std{3.0} & \best{176.6}\,\std{0.4} \\
         & \wdnood{D-0.6 R-1.6} & $193.8$\,\std{2.0} & $199.0$\,\std{2.9} & $195.0$\,\std{1.6} & $195.2$\,\std{2.8} & $196.1$\,\std{1.6} & \best{200.6}\,\std{0.5} \\
         & \wdnood{D-0.8 R-1.4} & $197.7$\,\std{1.5} & $203.5$\,\std{2.2} & $198.8$\,\std{1.4} & $199.5$\,\std{2.1} & $200.8$\,\std{1.8} & \best{204.8}\,\std{0.5} \\
        \cmidrule(lr){2-8}
         & \textbf{Average} & $188.6$ & $192.5$ & $189.7$ & $189.3$ & $190.2$ & \best{194.0} \\
        \midrule
        \multirow{5}{*}[-2pt]{\shortstack[l]{\textbf{Actuator-scale}\\\textbf{shift}}} & \wdnood{Scale-0.4} & $97.3$\,\std{3.5} & $105.5$\,\std{3.4} & $99.3$\,\std{4.8} & $97.7$\,\std{5.7} & $91.0$\,\std{4.2} & \best{109.3}\,\std{2.9} \\
         & \wdnood{Scale-0.8} & $167.4$\,\std{1.3} & $173.0$\,\std{2.1} & $167.7$\,\std{1.4} & $169.1$\,\std{1.3} & $168.8$\,\std{2.0} & \best{174.0}\,\std{0.5} \\
         & \wdnood{Scale-1.2} & $178.2$\,\std{3.9} & $199.0$\,\std{3.0} & $178.8$\,\std{2.5} & $182.6$\,\std{4.2} & $174.1$\,\std{2.3} & \best{208.4}\,\std{2.0} \\
         & \wdnood{Scale-1.6} & $90.9$\,\std{3.2} & $95.8$\,\std{3.6} & $98.3$\,\std{2.6} & \best{119.5}\,\std{3.9} & $118.9$\,\std{2.7} & $111.9$\,\std{3.1} \\
        \cmidrule(lr){2-8}
         & \textbf{Average} & $133.5$ & $143.3$ & $136.0$ & $142.2$ & $138.2$ & \best{150.9} \\
        \midrule[\heavyrulewidth]
        \multirow{2}{*}{\textbf{Average}} & \wdnood{OOD} & $151.0$ & $156.8$ & $152.4$ & $154.7$ & $153.2$ & \best{160.3} \\
         & All & $163.0$ & $168.7$ & $164.2$ & $166.2$ & $165.4$ & \best{171.7} \\
        \bottomrule
    \end{tabular}}
    \caption{\rev{WDN returns under nominal and OOD dynamics.}}
    \label{tab:app-wdn-results}
\end{table}

Table~\ref{tab:app-wdn-results} shows that \ouralg achieves the highest OOD and all-scenario mean returns of $160.3$ and $171.7$, respectively, as well as the highest nominal return. Among the ten OOD settings, \fwm performs best in the demand-shift setting using Synthetic-Medium, and \rsc performs best in Scale-1.6; \ouralg achieves the highest mean return in the remaining eight settings. Its aggregate improvement therefore comes without an observed
reduction in nominal performance.

WDN control involves coupled dynamics uncertainty: persistent changes in demand, pipe properties, and actuator capacity jointly affect successive hydraulic states, energy consumption, and rewards, motivating the non-rectangular ambiguity set used by \ouralg. Relative to \iql, \ouralg improves the all-scenario mean return by $8.7$, accompanied by gains of $6.9$ under nominal dynamics and $9.3$ under OOD shifts. These improvements suggest that training on adverse multi-step continuations can strengthen robustness while preserving effective control under nominal conditions. Compared with \fwm, \ouralg increases the all-scenario mean return by $3.0$, with improvements in both nominal and OOD returns. Since both methods use flow-based multi-step generation, this comparison is consistent with the benefit of adapting the generator to expose weaknesses of the current policy rather than keeping it frozen. The all-scenario gains over \rsc and \atla are $5.5$ and $7.5$, respectively. Their state or observation augmentation can reduce sensitivity to perturbed inputs, whereas \ouralg explicitly searches for adverse multi-step state--reward continuations, which may better prepare the policy for persistent hydraulic changes.
The $6.3$ improvement in all-scenario mean return over \romb may reflect the greater flexibility of our flow-based uncertainty set in representing high-dimensional state--reward distributions compared with explicit Gaussian transition models. Across these comparisons, the higher nominal returns indicate that the aggregate gains are not obtained at the expense of nominal performance. The flow-matching constraint limits departure from the offline distribution, while IPW and the relative value objective guide adversarial search toward policy-relevant actions and context-specific value degradation. Together, these components support the search for adverse futures while discouraging excessive deviations from the learned offline dynamics. The experimental results demonstrate that, beyond locomotion benchmarks, \ouralg is also applicable to infrastructure-control simulations modeled on real-world environments.

\subsubsection{Sensitivity to the horizon}
\label{app:wdn-horizon-ablation}
\begin{table}[H]
    \centering
    \setlength{\tabcolsep}{4pt}
    \renewcommand{\arraystretch}{0.93}
    \resizebox{0.92\linewidth}{!}{
    \begin{tabular}{@{}l@{\hspace{6pt}}l@{\hspace{6pt}}ccccc@{}}
        \toprule
        \textbf{Scenario} & \textbf{Type} & \(\boldsymbol{H=1}\) &
        \(\boldsymbol{H=3}\) & \(\boldsymbol{H=5}\) &
        \(\boldsymbol{H=7}\) & \(\boldsymbol{H=9}\) \\
        \midrule
        Nominal & Nominal &
        $201.1$\,\std{0.6} & $203.8$\,\std{0.7} &
        \best{205.7}\,\std{0.5} & $204.5$\,\std{0.7} &
        $204.1$\,\std{0.8} \\
        \midrule
        \multirow{4}{*}[-2pt]{\shortstack[l]{\textbf{Demand-pattern}\\\textbf{shift}}}
        & \cellcolor{black!6}Synthetic-Low &
        $174.5$\,\std{2.9} & $169.8$\,\std{1.9} &
        \best{182.3}\,\std{1.6} & $179.5$\,\std{1.4} &
        $181.5$\,\std{1.6} \\
        & \cellcolor{black!6}Synthetic-Medium &
        $127.5$\,\std{2.4} & $126.8$\,\std{0.4} &
        \best{133.7}\,\std{0.8} & $132.6$\,\std{0.7} &
        $133.1$\,\std{0.8} \\
        & \cellcolor{black!6}Synthetic-High &
        $85.6$\,\std{4.1} & $87.5$\,\std{0.8} &
        \best{92.1}\,\std{1.1} & $90.4$\,\std{1.3} &
        $90.1$\,\std{0.9} \\
        \cmidrule(lr){2-7}
        & \textbf{Average} &
        $129.2$ & $128.0$ &
        \best{136.0} & $134.2$ &
        $134.9$ \\
        \midrule
        \multirow{4}{*}[-2pt]{\shortstack[l]{\textbf{Pipe-property}\\\textbf{shift}}}
        & \cellcolor{black!6}D-0.4 R-1.8 &
        $176.6$\,\std{2.5} & $176.3$\,\std{0.6} &
        \best{176.6}\,\std{0.4} & $175.4$\,\std{0.5} &
        $174.1$\,\std{0.5} \\
        & \cellcolor{black!6}D-0.6 R-1.6 &
        $196.0$\,\std{0.5} & $198.7$\,\std{0.6} &
        \best{200.6}\,\std{0.5} & $200.3$\,\std{0.7} &
        $199.0$\,\std{0.7} \\
        & \cellcolor{black!6}D-0.8 R-1.4 &
        $199.8$\,\std{0.7} & $202.7$\,\std{0.7} &
        $204.8$\,\std{0.5} & $205.5$\,\std{0.7} &
        \best{206.3}\,\std{0.7} \\
        \cmidrule(lr){2-7}
        & \textbf{Average} &
        $190.8$ & $192.6$ &
        \best{194.0} & $193.7$ &
        $193.1$ \\
        \midrule
        \multirow{5}{*}[-2pt]{\shortstack[l]{\textbf{Actuator-scale}\\\textbf{shift}}}
        & \cellcolor{black!6}Scale-0.4 &
        $100.8$\,\std{7.6} & $107.3$\,\std{2.4} &
        $109.3$\,\std{2.9} & $115.4$\,\std{2.6} &
        \best{116.9}\,\std{1.7} \\
        & \cellcolor{black!6}Scale-0.8 &
        $167.8$\,\std{1.2} & $170.1$\,\std{0.7} &
        $174.0$\,\std{0.5} & $175.7$\,\std{0.9} &
        \best{176.5}\,\std{1.0} \\
        & \cellcolor{black!6}Scale-1.2 &
        $165.5$\,\std{4.6} & $177.7$\,\std{7.6} &
        \best{208.4}\,\std{2.0} & $206.0$\,\std{2.1} &
        $205.5$\,\std{2.9} \\
        & \cellcolor{black!6}Scale-1.6 &
        $96.8$\,\std{7.0} & $53.0$\,\std{3.7} &
        \best{111.9}\,\std{3.1} & $41.9$\,\std{2.0} &
        $26.3$\,\std{7.3} \\
        \cmidrule(lr){2-7}
        & \textbf{Average} &
        $132.7$ & $127.0$ &
        \best{150.9} & $134.8$ &
        $131.3$ \\
        \midrule[\heavyrulewidth]
        \multirow{2}{*}{\textbf{Average}}
        & \cellcolor{black!6}OOD &
        $150.9$ & $149.2$ &
        \best{160.3} & $154.2$ &
        $153.1$ \\
        & All &
        $163.5$ & $162.9$ &
        \best{171.7} & $166.8$ &
        $165.9$ \\
        \bottomrule
    \end{tabular}}
    \caption{\rev{Sensitivity of WDN performance to the horizon \(H\).}}
    \label{tab:app-wdn-horizon-ablation}
\end{table}

Table~\ref{tab:app-wdn-horizon-ablation} varies the policy-scoring horizon while holding the remaining WDN settings fixed. The intermediate choice \(H=5\) attains the highest nominal return and the highest Demand, Pipe Property, Actuator Scale, OOD, and all-scenario averages. Longer horizons improve a few individual shifts, but these gains do not persist in aggregate. This pattern may also depend on generative-model capacity: we use the same flow-model architecture for MuJoCo and WDN, whose fixed capacity may limit its ability to accurately capture longer-range dependencies. We therefore use \(H=5\) for the WDN main results.

\rev{
\subsection{Variants Comparison study}
We also compare \ouralg{} with its two sequential variants, \ouralgseq{} and \ouralgrec{} in WDN case study.

\subsubsection{Implementation}
The implementations of \ouralg{}, \ouralgseq{} and \ouralgrec{} are the same as MuJoCo in section~\ref{app:variants-implementation}. And both of the sequential variants use the \ouralg hyperparameters of each scenario in WDN case study.

\subsubsection{Results}
\begin{table}[H]
\color{black}
\centering
\setlength{\tabcolsep}{4pt}
\renewcommand{\arraystretch}{1.06}
\newcommand{\oodcell}[1]{\cellcolor{black!6}#1}
\resizebox{\textwidth}{!}{
\begin{tabular}{@{}l@{\hspace{6pt}}l@{\hspace{6pt}}ccc@{}}
\toprule
\multirow{2}{*}[-2.5pt]{\textbf{Scenario}} &
\multirow{2}{*}[-2.5pt]{\textbf{Type}} &
\multicolumn{3}{c}{\textbf{Robust RL with Generative Model}} \\
\cmidrule(lr){3-5}
 & & \textbf{\ouralg{}} &
 \textbf{\ouralgseq{}} &
 \textbf{\ouralgrec{}} \\
\midrule
Nominal & Nominal & \best{205.7}\,\std{0.5} & $204.9$\,\std{0.5} & $204.9$\,\std{0.4} \\
\midrule
\multirow{4}{*}[-2pt]{\shortstack[l]{\textbf{Demand-pattern}\\\textbf{shift}}}
 & \oodcell{Synthetic-Low} & \best{182.3}\,\std{1.6} & $167.5$\,\std{0.8} & $167.7$\,\std{0.4} \\
 & \oodcell{Synthetic-Medium} & \best{133.7}\,\std{0.8} & $126.8$\,\std{0.2} & $126.8$\,\std{0.2} \\
 & \oodcell{Synthetic-High} & $92.1$\,\std{1.1} & $92.3$\,\std{0.6} & \best{92.7}\,\std{0.6} \\
\cmidrule(lr){2-5}
 & \textbf{Average} & \best{136.0} & $128.9$ & $129.1$ \\
\midrule
\multirow{4}{*}[-2pt]{\shortstack[l]{\textbf{Pipe-property}\\\textbf{shift}}}
 & \oodcell{D-0.4 R-1.8} & $176.6$\,\std{0.4} & \best{177.1}\,\std{0.1} & $176.9$\,\std{0.2} \\
 & \oodcell{D-0.6 R-1.6} & \best{200.6}\,\std{0.5} & $200.3$\,\std{0.5} & $200.0$\,\std{0.4} \\
 & \oodcell{D-0.8 R-1.4} & $204.8$\,\std{0.5} & \best{205.1}\,\std{0.6} & $204.0$\,\std{0.4} \\
\cmidrule(lr){2-5}
 & \textbf{Average} & $194.0$ & \best{194.2} & $193.6$ \\
\midrule
\multirow{5}{*}[-2pt]{\shortstack[l]{\textbf{Actuator-scale}\\\textbf{shift}}}
 & \oodcell{Scale-0.4} & $109.3$\,\std{2.9} & $119.4$\,\std{1.2} & \best{119.8}\,\std{1.3} \\
 & \oodcell{Scale-0.8} & $174.0$\,\std{0.5} & \best{174.1}\,\std{0.4} & $173.8$\,\std{0.6} \\
 & \oodcell{Scale-1.2} & \best{208.4}\,\std{2.0} & $198.2$\,\std{1.2} & $195.5$\,\std{1.7} \\
 & \oodcell{Scale-1.6} & \best{111.9}\,\std{3.1} & $108.6$\,\std{2.2} & $104.7$\,\std{2.5} \\
\cmidrule(lr){2-5}
 & \textbf{Average} & \best{150.9} & $150.1$ & $148.5$ \\
\midrule
\multirow{2}{*}{\textbf{Average}}
 & \oodcell{OOD} & \best{160.3} & $157.7$ & $157.1$ \\
 & All & \best{171.7} & $169.5$ & $169.0$ \\
\bottomrule
\end{tabular}}
\caption{Comparison of \ouralg{} and its sequential variants in the WDN
case study (episodic returns).}
\label{tab:app-variants-results-wdn}
\end{table}

 \ouralg achieves the highest mean OOD and All returns ($160.3$ and $171.7$). \ouralgrec ($157.1$ and $169.0$) trails \ouralgseq ($157.7$ and $169.5$) by $0.6$ and $0.5$, respectively. The effect of per-step adversarial re-optimization is therefore modest and varies across the two benchmarks, while joint generation achieves the highest aggregate scores on both.

These results provide further evidence that joint generation can improve robustness, as prediction errors in sequential rollouts can compound over $H$ steps when, from the second step onward, the flow model is conditioned on its own predictions and actions sampled from the current policy at state--action pairs with limited offline coverage. By preserving cross-step dependencies learned from offline trajectories, joint sampling may also better capture how persistent perturbations affect WDN pressure evolution, since stepwise re-optimization can favor individually adverse transitions that are difficult to realize together under a single fixed perturbation and can make the critic overly pessimistic.
}
\par
\endgroup

\clearpage
\section{Notation}

\begingroup
\small
\setlength{\tabcolsep}{4pt}
\renewcommand{\arraystretch}{1.0}
\begin{longtable}{@{}p{0.35\linewidth}p{0.61\linewidth}@{}}
\caption{Core and backbone notation. Other proof-, baseline-, and WDN-specific symbols are defined locally.}
\label{tab:notation}\\
\toprule
\textbf{Notation} & \textbf{Description} \\
\midrule
\endfirsthead
\multicolumn{2}{@{}l}{\tablename~\thetable{} (continued)}\\
\toprule
\textbf{Notation} & \textbf{Description} \\
\midrule
\endhead
\midrule
\multicolumn{2}{r@{}}{\footnotesize Continued on next page}\\
\endfoot
\bottomrule
\endlastfoot
\multicolumn{2}{@{}l}{\textbf{\textit{Offline RL and distributional robustness}}} \\
\(\mathcal M\) & Discounted Markov decision process \\
\(\Sset,\,\Aset,\,\gamma\) & State space, action space, and discount factor \\
\(s_t,\,a_t,\,r_t\) & State, action, and reward at environment step \(t\) \\
\(\pi,\,\pi_b,\,\pi_0\) & Current policy, data-collection policy, and pretrained policy used as a surrogate for \(\pi_b\) \\
\(\D,\,N\) & Fixed offline trajectory dataset and number of trajectories \\
\(V_\nu^\pi,\,Q_\nu^\pi\) & State and action values under policy \(\pi\) and kernel \(\nu\) \\
\(\mathcal U,\,\mathcal U_{\mathrm G}\) & General uncertainty set and flow-parameterized uncertainty set \\
\(P_\circ,\,\epsilon\) & Nominal conditional trajectory distribution and ambiguity budget \\
\(W_2,\,\epsilon_{\mathrm W}\) & 2-Wasserstein distance and budget on its averaged conditional square \\
\addlinespace[2pt]
\multicolumn{2}{@{}l}{\textbf{\textit{Conditional flow models}}} \\
\(H,\,\Twin\) & Rollout/value-target horizon and flow-pretraining window length \\
\(\tau\) & Joint \(H\)-step reward--state trajectory \\
\(y,\,Y\) & Initial state--action condition and its random-variable form \\
\(g_t\) & Discounted reward sum over the trajectory window; additional condition used only by \fwm{} \\
\(\theta,\,\theta_{\mathrm{old}}\) & Current flow parameters and fixed parameters used to sample trajectories for the surrogate update \\
\(X_\theta,\,P_\theta(\cdot\mid y)\) & Conditional trajectory sampler and its induced distribution \\
\(p_0,\,p_1\) & Flow source distribution (standard Gaussian) and target data distribution \\
\(X_0,\,X_1,\,X_k\) & Source, target, and interpolated samples \\
\(k,\,U\) & Continuous flow time in \([0,1]\) and linear-path target velocity \\
\(\zeta,\,p_{\mathrm{drop}},\,\widetilde Y\) & Bernoulli dropout variable, dropout probability, and retained or empty condition \\
\(u_\theta,\,u_\theta^{\mathrm{gfm}},\,u^\star\) & Learned, classifier-free-guided, and ideal conditional velocity fields \\
\(\lambda_{\mathrm{gfm}},\,L_{\mathrm{gfm}},\,C_{\mathrm{gfm}}\) & Guidance weight, guided-field Lipschitz constant, and residual-bound factor in Proposition~\ref{lem:fm-wasserstein-consistency} \\
\(J_{\mathrm{CFM}},\,J_{\mathrm{GFM}}\) & Conditional and guided flow-matching objectives \\
\addlinespace[2pt]
\multicolumn{2}{@{}l}{\textbf{\textit{IPW and adversarial optimization}}} \\
\(w_\pi\) & Inverse propensity weight at an observed state--action pair \\
\(\beta\) & Softmax inverse temperature in the approximate IPW formula \\
\(\beta_Q\) & Generated-Q weighting strength in the experimental configurations \\
\(E(\tau)\) & Discounted trajectory return with a terminal value bootstrap \\
\(\tau_{\D}(s,a),\,\Delta_E(\tau)\) & Offline reference trajectory and generated value minus the mean reference value for the same \((s,a)\) \\
\(A(\tau)\) & Negative IPW-weighted relative value used in the adversarial surrogate \\
\(\widehat J_{\mathrm{GFM}},\,N_\epsilon\) & Sample-wise flow residual estimate and number of sampled noise--time pairs used to compute it \\
\(r_\theta(\tau)\) & Surrogate ratio derived from the old and current flow residual estimates \\
\(\epsilon_{\mathrm{ppo}},\,L_{\mathrm{ppo}}\) & PPO clipping radius and clipped adversarial objective \\
\(\mu,\,\eta_\mu\) & Nonnegative Lagrange multiplier and projected dual-update step size \\
\pagebreak
\multicolumn{2}{@{}l}{\textbf{\textit{Backbone updates (Appendix~\ref{app:additional_backbones})}}} \\*
\(y_{\D,i}=(s_{0,i},a_{0,i})\) & Real initial state--action pair for batch sample \(i\) \\
\(\tau_{\theta,i}^{\mathrm{adv}}\) & Generated adversarial continuation for batch sample \(i\) \\
\(\mathcal B,\,B\) & Adversarial batch with its real initial contexts, and batch size \\
\(\phi,\,\psi,\,\bar\phi\) & Critic, value-network, and target-critic parameters \\
\(Q_\phi^\pi,\,V_\psi^\pi,\,Q_{\bar\phi}^\pi\) & Learned critic, value network, and target critic \\
\(\phi_j,\,\bar\phi_j\), \(j=1,2\) & Individual BCQ critic parameters and their target copies \\
\(\vartheta_\pi\) & IQL/CQL actor parameters, with \(\pi=\pi_{\vartheta_\pi}\) \\
\(\alpha_{\mathrm{IQL}},\,\beta_{\mathrm{IQL}}\) & IQL expectile level and advantage-weight inverse temperature \\
\(\ell_{\alpha_{\mathrm{IQL}}}\) & Asymmetric squared loss for IQL expectile regression \\
\(\alpha_{\mathrm{CQL}},\,\alpha_{\mathrm{ent}}\) & CQL conservative-penalty and entropy coefficients \\
\(G_{\mathrm{VAE}}(\cdot\mid s)\) & BCQ conditional behavior VAE for dataset actions \\
\(\omega=(\omega_1,\omega_2)\) & BCQ VAE encoder and decoder parameters \\
\(\operatorname{Enc}_{\omega_1},\,\operatorname{Dec}_{\omega_2}\) & BCQ VAE encoder and decoder \\
\(\mu_z,\,\sigma_z\) & Mean and elementwise standard deviation of the encoded latent Gaussian \\
\(z,\,z^{\mathrm{rec}},\,d_z\) & VAE latent variable, reconstruction latent draw, and latent dimension \\
\(\mathcal Z,\,z^{(m)}\) & Cached latent candidate set and its \(m\)-th draw \\
\(\vartheta_{\mathrm{pert}},\,\bar\vartheta_{\mathrm{pert}}\) & BCQ perturbation parameters and their target copy \\
\(g_{\mathrm{pert}},\,\bar g_{\mathrm{pert}}\) & BCQ adjusted-action map and its target copy \\
\(\Delta_{\vartheta_{\mathrm{pert}}}\) & Bounded action residual in the BCQ perturbation model \\
\(\Phi_{\mathrm{BCQ}},\,\lambda_{\mathrm{BCQ}},\,N_{\mathrm{cand}}\) & BCQ perturbation bound, double-Q mixture coefficient, and candidate count \\
\(\mathcal C_{\mathrm{BCQ}}(s)\) & Candidate actions produced by the VAE and target perturbation model \\
\(a^{(m)}\) & Action sampled from the BCQ behavior VAE for policy extraction \\
\(\mathcal L_Q^{\mathrm{rob}},\,\mathcal L_V,\,\mathcal L_\pi\) & Robust critic, IQL value, and IQL/CQL policy losses \\
\(\mathcal L_{\mathrm{VAE}},\,\mathcal L_{\mathrm{pert}}\) & BCQ VAE and perturbation losses \\
\(\eta_Q,\,\eta_V,\,\eta_\pi\) & Critic, value-network, and policy learning rates \\
\(\eta_{\mathrm{VAE}},\,\eta_{\mathrm{pert}}\) & BCQ VAE and perturbation learning rates \\
\(\mathbb E_{\mathcal B},\,\mathbb E_{\mathcal B,\mathcal Z}\) & Batch empirical average, and average also over candidate latent draws \\
\addlinespace[2pt]
\multicolumn{2}{@{}l}{\textbf{\textit{Training protocol and evaluation}}} \\*
\(M,\,F,\,\rho\) & Inner update count, robust-update interval, and target-network update rate \\
\(\bar D,\,\mathcal I\) & Mean paired state-distribution \(W_2\) distance and comparison index set over methods, seeds, and OOD settings \\
\(\bar R,\,R_{\min},\,R_{\max}\) & Mean episodic return and reference returns for score normalization \\
\end{longtable}
\endgroup

\end{document}